%% file: iclr2027_conference.tex
\documentclass{article} 
\usepackage{iclr2027_conference,times}

\input{math_commands.tex}

\usepackage{url}

\usepackage[utf8]{inputenc} 
\usepackage[T1]{fontenc}    
\usepackage{xspace}
\usepackage{placeins}
\usepackage{booktabs}
\usepackage{amssymb}
\usepackage{amsthm}
\usepackage{amsmath}
\usepackage{algorithm}
\usepackage{algpseudocode}
\usepackage{graphicx}
\usepackage{subcaption}
\usepackage{tikz}
\usepackage{wrapfig}
\usepackage{array}
\usepackage[export]{adjustbox}
\usepackage[
  pagebackref=true,
  colorlinks=true,
  linkcolor=Blue,
  citecolor=Blue,
  urlcolor=Blue
]{hyperref}       
\usepackage{xspace}
\usepackage[dvipsnames]{xcolor}

\newlength{\cmpimgw}
\newlength{\cmplabelw}
\newlength{\cmplabelsep}
\newlength{\cmpendptsep}
\newlength{\cmprowsep}
\newcommand{\oursshort}{DNPMorph}
\newcommand{\oursfifty}{\oursshort{}-50}
\newcommand{\oursonefifty}{\oursshort{}-150}

\newcommand{\sbu}[1]{\underline{#1}} 

\newcommand{\mySuppTitle}{
    {\vbox{\hsize\textwidth
    {\LARGE\sc 
    Supplementary Material\par}
    \vskip 0.3in minus 0.1in}}
}

\usepackage{xcolor}
\definecolor{zeroorderblue}{RGB}{185,220,242}
\definecolor{firstorderorange}{RGB}{246,207,190}

\makeatletter
\DeclareRobustCommand\onedot{\futurelet\@let@token\@onedot}
\def\@onedot{\ifx\@let@token.\else.\null\fi\xspace}
\def\eg{\emph{e.g}\onedot, } 
\def\ie{\emph{i.e}\onedot, }

\def\wrt{w.r.t\onedot} 

\makeatother

\newcommand{\beginsupplement}{%
    \renewcommand\thefigure{S\arabic{figure}}    
    \setcounter{figure}{0}
    \renewcommand\thetable{S\arabic{table}}    
    \setcounter{table}{0}  
    \renewcommand\theequation{S\arabic{equation}}    
    \setcounter{equation}{0}
    \renewcommand\thealgorithm{S\arabic{algorithm}}    
    \setcounter{algorithm}{0}  
    \renewcommand\theproposition{S\arabic{proposition}}    
    \setcounter{proposition}{0}  
    \renewcommand\thetheorem{S\arabic{theorem}}    
    \setcounter{theorem}{0}
}

\newtheorem{proposition}{Proposition}

\newtheorem{corollary}{Corollary}

\title{\oursshort{}: Direct Noise-Path Optimization\\for Smooth and Consistent Diffusion\\Morphing}

\author{Harel Mendelman$^{\dagger}$,
Or Ronai$^{\dagger}$,
Ronen Talmon, Tomer Michaeli \\
Viterbi Faculty of Electrical and Computer Engineering, Technion \\
\texttt{\{harel.men, or.ronai\}@campus.technion.ac.il} \\
\texttt{\{ronen, tomer.m\}@ee.technion.ac.il}
}

\newcommand{\myparagraph}[1]{\vspace{-8pt}\paragraph{#1}}

\iclrfinalcopy 
\begin{document}

\maketitle

\begingroup
\renewcommand{\thefootnote}{\ensuremath{\dagger}}
\footnotetext{Equal contribution.}
\endgroup

\begin{abstract}
Text-to-image diffusion models possess vast knowledge of our visual world, however unlocking this prior for the task of image morphing remains a significant challenge. Here, we introduce \emph{\oursshort{}}, a diffusion-based morphing method that utilizes a pretrained diffusion model and, unlike existing methods, directly optimizes the noise latents of a morph path so as to minimize smoothness objectives on the corresponding diffusion-generated frames.
To make path-level optimization practical, we use a type of zero-order optimization strategy which does not require differentiating through the diffusion sampling process, essentially treating it as a black box.
The path is initialized by spherical linear interpolation between the initial noises corresponding to the user-provided endpoint images, and is then refined in a coarse-to-fine manner. We provide a theoretical conditional descent analysis for our method, and empirically compare it to existing diffusion-based morphing methods on four benchmarks. \oursshort{} outperforms competing methods on all datasets in terms of path-smoothness metrics and on three of four in terms of FID, establishing a new state-of-the-art for diffusion-based image morphing, albeit at a higher test-time compute budget. Code is available on the project \href{https://orronai.github.io/DNPMorph/}{website}.
\end{abstract}

\section{Introduction}
Image morphing aims to generate a sequence that changes smoothly and plausibly between two endpoints. Denoising Diffusion Models~\citep{sohl2015deep,ho2020denoising,song2021denoising,song2021scorebased} provide a strong image prior that can be used for downstream tasks~\citep{meng2022sdedit,hertz2023prompttoprompt,huberman2024edit,cohen2024slicedit,theis2022lossy,elata2025psc,ohayon2025compressed,ronai2026h,kawar2022denoising,chung2023diffusion}. However, using diffusion models for image-morphing remains challenging: interpolating in latent noise space does not necessarily decode to a smooth or semantically coherent trajectory in image space. Existing diffusion-based morphing methods therefore improve smoothness only indirectly, \eg by interpolating adapted model parameters~\citep{zhang2024diffmorpher}, modifying attention and denoising dynamics~\citep{cao2025freemorph}, or constructing prior-aware latent paths~\citep{yu2025probability}. While effective, these approaches do not directly optimize decoded-image smoothness.

We instead formulate diffusion morphing as \emph{direct optimization of the noise path}. We introduce \emph{\oursshort{}} (\emph{Direct Noise-Path Morphing}), which keeps the diffusion model fixed and optimizes the interior latent codes of the morph path to improve a smoothness objective evaluated on the decoded frames. Unlike direct decoded-frame optimization, the frames are not free variables: they remain outputs of the fixed generative model, so the diffusion prior continues to constrain the resulting images. To make this practical, we use a surrogate update that applies a zero-order approximation to the diffusion chain, using stop-gradient through the denoising process while still backpropagating through the decoder and the decoded-path objective. In our experiments, we initialize the path from a noise spherical linear interpolation (SLERP) trajectory~\citep{shoemake1985animating}, which provides a prior-aligned reference path in Gaussian noise space.

We also provide a conditional analysis of this surrogate update, identifying sufficient alignment and regularity conditions under which omitting the denoising-chain Jacobian still yields a descent-producing direction for the target objective. To optimize longer morphs more robustly, we further use a two-stage coarse-to-fine schedule that first optimizes a sparse path and then densifies it, reducing mid-path drift and improving consistency with the endpoint-defined transition.

Empirically, \oursshort{} substantially improves smoothness metrics across all datasets and improves FID~\citep{heusel2017gans} on three of four datasets, suggesting that these gains usually preserve distributional compatibility with the endpoint-image domain. Moreover, the optimized latents remain close to the diffusion-prior geometry, supporting the view that the method refines a prior-aligned path rather than freely drifting in latent space.

To summarize, our contributions are as follows. ($i$) We formulate diffusion morphing as direct optimization of the noise path through a fixed diffusion model, under a sequence-level objective on the decoded frames. Since the frames remain generator outputs, the diffusion prior prevents the objective exploitation that occurs when the frames are optimized directly. ($ii$) We make this optimization practical with a straight-through-type surrogate applied to the whole path, together with a coarse-to-fine schedule. ($iii$) We analyze this surrogate in the framework of zero-order optimization through the entire diffusion process, and show that it decreases the objective under a single alignment condition, which we verify at the reported configuration. ($iv$) Across four benchmarks, \oursshort{} improves path smoothness on all datasets and achieves the best FID on three of four, setting a new state-of-the-art for diffusion-based image morphing at the cost of a higher test-time compute budget.

\newcommand{\TeaserFigPairA}{AFHQ_pair011}
\newcommand{\TeaserFigPairB}{cake_burger}

\newlength{\teaserqualimgw}
\newlength{\teaserqualpairsep}
\newlength{\teaserqualheaderspace}

\setlength{\teaserqualimgw}{1.25cm}
\setlength{\teaserqualpairsep}{6pt}
\setlength{\teaserqualheaderspace}{2pt}

\newcommand{\teaserqualheader}{%
    \multicolumn{1}{c}{\textbf{Input A}} &
    \multicolumn{7}{c}{} &
    \multicolumn{1}{c}{\textbf{Input B}}%
}

\newcommand{\teaserqualblock}[1]{%
    \adjustbox{valign=c}{\includegraphics[width=\teaserqualimgw]{figs/morphs_jpeg_only_q85/Ours/#1/frame_000.jpg}} &
    \adjustbox{valign=c}{\includegraphics[width=\teaserqualimgw]{figs/morphs_jpeg_only_q85/Ours/#1/frame_002.jpg}} &
    \adjustbox{valign=c}{\includegraphics[width=\teaserqualimgw]{figs/morphs_jpeg_only_q85/Ours/#1/frame_004.jpg}} &
    \adjustbox{valign=c}{\includegraphics[width=\teaserqualimgw]{figs/morphs_jpeg_only_q85/Ours/#1/frame_006.jpg}} &
    \adjustbox{valign=c}{\includegraphics[width=\teaserqualimgw]{figs/morphs_jpeg_only_q85/Ours/#1/frame_008.jpg}} &
    \adjustbox{valign=c}{\includegraphics[width=\teaserqualimgw]{figs/morphs_jpeg_only_q85/Ours/#1/frame_010.jpg}} &
    \adjustbox{valign=c}{\includegraphics[width=\teaserqualimgw]{figs/morphs_jpeg_only_q85/Ours/#1/frame_012.jpg}} &
    \adjustbox{valign=c}{\includegraphics[width=\teaserqualimgw]{figs/morphs_jpeg_only_q85/Ours/#1/frame_014.jpg}} &
    \adjustbox{valign=c}{\includegraphics[width=\teaserqualimgw]{figs/morphs_jpeg_only_q85/Ours/#1/frame_016.jpg}}%
}

\begin{figure*}[t]
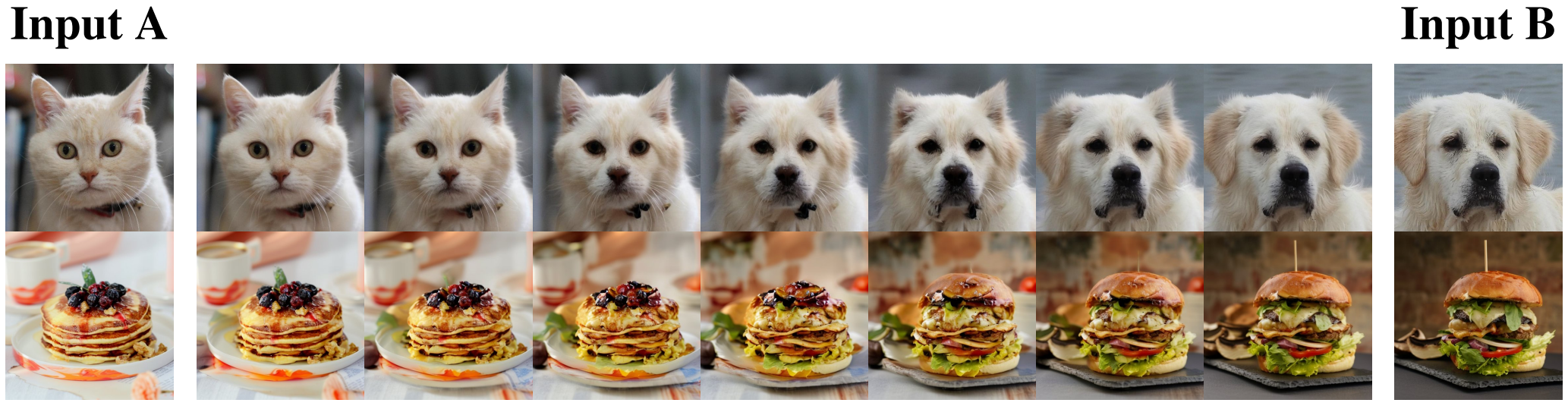

    \centering
    \resizebox{\textwidth}{!}{%
    \begin{tabular}{@{}c@{}c@{}c@{}c@{}c@{}c@{}c@{}c@{}c@{}@{}}

        \teaserqualheader \\[\teaserqualheaderspace]

        \teaserqualblock{\TeaserFigPairA} \\[\teaserqualpairsep]
        \teaserqualblock{\TeaserFigPairB}

    \end{tabular}%
    }
    \vspace{-.5em}
    \caption{\textbf{Qualitative examples from \oursshort{}.}
    We show two representative morph sequences produced by our method, each with seven intermediate frames between the endpoint images.}
    \label{fig:teaser}
    \vspace{-1.4em}
\end{figure*}

\vspace{-5pt}
\section{Related work}
\vspace{-5pt}
\paragraph{Diffusion-based image morphing.}
Generating a seamless transition between two images with diffusion models is challenging, since naive interpolation in latent noise space often produces abrupt semantic changes or unrealistic intermediate frames. Existing diffusion-based morphing methods can be broadly grouped into three categories. The first category adapts or interpolates conditioning and model parameters to induce smoother transitions, for example by interpolating latent or feature representations~\citep{wang2023interpolating}, optimizing text embeddings and LoRA modules~\citep{yang2023impus}, or fitting image-specific LoRAs and interpolating them together with latent noises and attention statistics~\citep{zhang2024diffmorpher}. A second line of works avoids per-instance tuning and instead modifies the inference-time attention or denoising process itself, for example by injecting endpoint guidance into self-attention and shaping the denoising dynamics~\citep{cao2025freemorph}, or by correcting interpolation through modified noising and denoising steps~\citep{zheng2024noisediffusion}. A third, broader category constructs latent trajectories using explicit priors or diffusion-space geometry, including norm-aware interpolation paths~\citep{samuel2023norm}, probability-density geodesics~\citep{yu2025probability}, and diffusion-space geodesics derived from score-based or Riemannian metrics~\citep{saito2025image,saito2025tangential}. Despite their differences, these approaches improve morphing smoothness only indirectly, by manipulating conditioning, internal dynamics, or latent trajectories rather than directly optimizing a decoded-image smoothness objective. In contrast, our method keeps the diffusion model fixed and formulates morphing as direct smoothness optimization on the decoded path.

\myparagraph{Jacobian-free generative optimization.}
Zero-order and Jacobian-free approximations are common in diffusion-based generative optimization.
Score Distillation Sampling (SDS)~\citep{poole2023dreamfusion} and its variants, including Delta Denoising Score (DDS)~\citep{hertz2023delta}, Posterior Distillation Sampling (PDS)~\citep{koo2024posterior}, and inverse Rectified Flow Distillation Sampling (iRFDS)~\citep{yang2025texttoimage}, avoid the diffusion-model Jacobian through timestep-wise score distillation rather than optimization through an entire denoising chain. D-Flow~\citep{ben2024d} optimizes through the whole generative process by differentiating through it, but this requires backpropagation through the full chain and is therefore memory- and compute-intensive making it impractical for high-resolution images. FlowOpt~\citep{ronai2025flowopt} optimizes latent variables through a complete denoising or flow process without backpropagating through the model, primarily for inversion and text-based image editing. In contrast to these works, our setting and objective are different: we study image morphing and jointly optimize a set of path latents under a shared sequence-level smoothness objective over adjacent decoded frames, rather than optimizing a single output under a standalone image-level loss. The fixed endpoint latents and coarse-to-fine refinement schedule further make the optimization a structured trajectory problem rather than an independent single-image control problem. Finally, our method only partially avoids gradients: the denoising chain is not differentiated through, yet gradients still propagate through the decoder and the downstream image-space smoothness objective.

\begin{figure}[t]
    \centering
    \includegraphics[width=\textwidth]{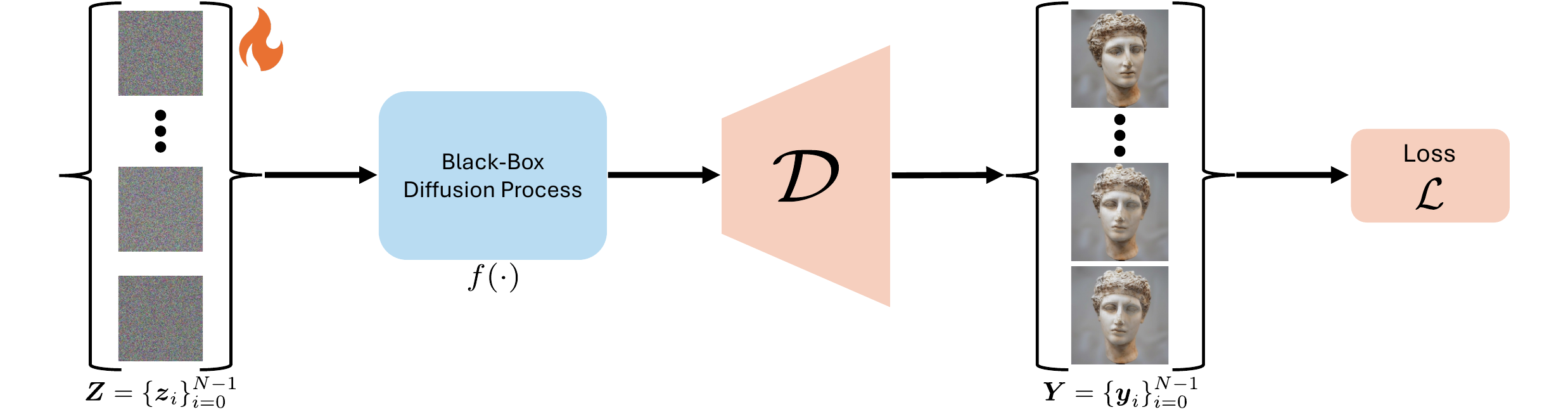}
    \caption{\textbf{\oursshort{} framework.}
    A morph is represented by a noise-latent path, passed through a fixed diffusion-process map and a decoder to obtain a sequence of frames in pixel space. \oursshort{} optimizes the interior latents ($\boldsymbol{z}_1,\dots,\boldsymbol{z}_{N-2}$) under a sequence-level objective on the decoded frames. Gradients flow through the decoder and decoded-path objective, but not through the diffusion process.  \textcolor{firstorderorange}{Orange} and \textcolor{zeroorderblue}{blue} mark the components that are differentiated and not differentiated, respectively. Endpoint latents $\boldsymbol{z}_0,\boldsymbol{z}_{N-1}$ are obtained by inverting the input images and remain fixed.}
    \label{fig:method}
    \vspace{-1.4em}
\end{figure}

\vspace{-5pt}
\section{Problem setup and diffusion mapping}
\vspace{-5pt}
\label{sec:setup}

Given two endpoint images, our goal is to construct an $N$-frame morph sequence indexed by $i=0,\dots,N-1$, where frames $0$ and $N-1$ are the endpoints and the intermediate frames form a smooth, perceptually natural, and endpoint-consistent transition.

We work in the setting of a latent diffusion model, where diffusion is performed in a latent space and a decoder maps denoised latent representations to image space. We use ODE-based samplers, which induce a deterministic mapping from the latent noise space to the latent image space. Specifically, let $C_{\ell},H_{\ell},W_{\ell}$ denote the latent dimensions, and let $H_{\mathrm{im}},W_{\mathrm{im}}$ denote the spatial dimensions of the decoded image.
We denote by $\boldsymbol{z}_i \in \mathbb{R}^{C_{\ell}\times H_{\ell}\times W_{\ell}}$ the initial-noise latent of frame $i$, and by $f_T(\cdot)$ the fixed full $T$-step diffusion-process map in latent space. Applying this map to $\boldsymbol{z}_i$ yields a clean latent
\begin{equation}
    \boldsymbol{x}_i = f_T(\boldsymbol{z}_i),
    \qquad
    \boldsymbol{x}_i \in \mathbb{R}^{C_{\ell}\times H_{\ell}\times W_{\ell}}.
    \label{eq:latent_denoising}
\end{equation}
The decoder $\mathcal{D}$ then maps the clean latent to image space, \ie
$\boldsymbol{y}_i = \mathcal{D}(\boldsymbol{x}_i) \in \mathbb{R}^{3\times H_{\mathrm{im}}\times W_{\mathrm{im}}}$.

We collect the frame-level variables into path-level sequences,
\begin{equation}
    \boldsymbol{Z} = (\boldsymbol{z}_0,\dots,\boldsymbol{z}_{N-1}),\qquad
    \boldsymbol{X} = (\boldsymbol{x}_0,\dots,\boldsymbol{x}_{N-1}),\qquad
    \boldsymbol{Y} = (\boldsymbol{y}_0,\dots,\boldsymbol{y}_{N-1}).
\label{eq:vector_stack}
\end{equation}
At the path level, the diffusion-process relation becomes
\begin{equation}
    \boldsymbol{X} = F(\boldsymbol{Z})
    :=
    \bigl(f_T(\boldsymbol{z}_i)\bigr)_{i=0}^{N-1},
    \label{eq:diffusion_mapping}
\end{equation}
and the decoded morph path is
    $\boldsymbol{Y} = \mathcal{D}(\boldsymbol{X})$,
where $\mathcal{D}$ is applied frame-wise to the elements of $\boldsymbol{X}$.

The endpoint latents $\boldsymbol{z}_0$ and $\boldsymbol{z}_{N-1}$ are obtained by inverting the endpoint images and remain fixed during optimization. Consequently, the morphing problem reduces to optimizing the interior latents $\{\boldsymbol{z}_i\}_{i=1}^{N-2}$ such that the decoded path $\boldsymbol{Y}$ forms a smooth and consistent transition between them.

\vspace{-4pt}
\section{Method}
\vspace{-4pt}
\label{sec:method}

\begin{figure}[t]
    \centering
    \includegraphics[width=\textwidth]{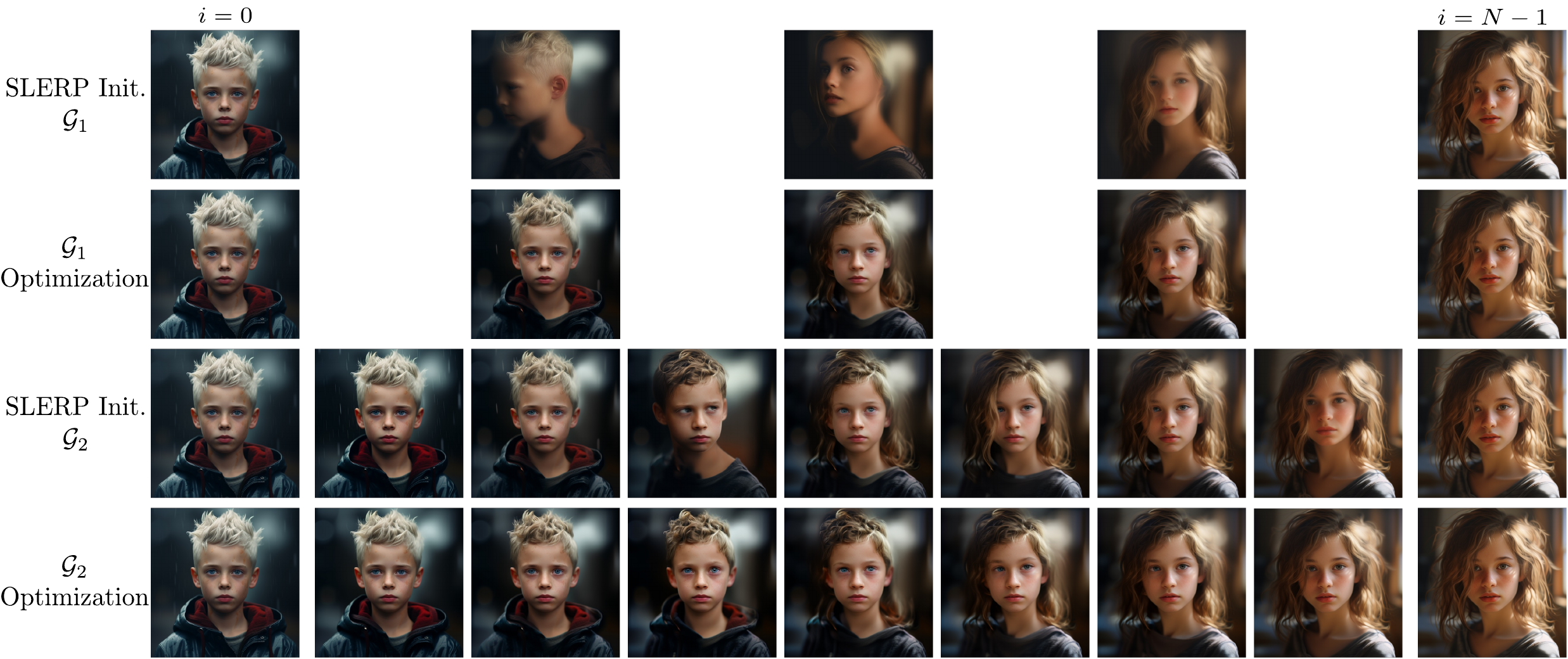}
    \caption{\textbf{\oursshort{} coarse-to-fine refinement.}
    Starting from the noise SLERP path, \oursshort{} first optimizes the sparse frames $\mathcal G_1$ while keeping the endpoints fixed. The path is then densified by local SLERP within the optimized coarse segments, followed by refinement of all non-endpoint frames $\mathcal G_2$. This coarse-to-fine schedule reduces mid-path drift and yields a smoother transition that remains more consistent with the endpoints.}
    \label{fig:qual_stages}
    \vspace{-1em}
\end{figure}

In this section, we formulate \oursshort{} as optimization of a decoded-sequence objective over the interior noise-path latents, introduce its surrogate update, which omits the diffusion-process Jacobian while retaining gradients through the decoder and decoded-path objective, and present the coarse-to-fine path refinement shown in Fig.~\ref{fig:qual_stages}.

\vspace{-4pt}
\subsection{Direct optimization of decoded morph paths}
\vspace{-4pt}

We formulate diffusion morphing as optimization over the noise path rather than over decoded frames. To our knowledge, this is the first formulation of diffusion morphing that optimizes the interior noise latents of a fixed diffusion model under a decoded sequence-level objective. We introduce a path-quality functional $\mathcal{S}(\boldsymbol{Y})$ and formulate \oursshort{} as
\begin{equation}
    \min_{\boldsymbol{z}_1,\dots,\boldsymbol{z}_{N-2}} \Psi_\lambda(\boldsymbol{Z}),
    \qquad
    \Psi_\lambda(\boldsymbol{Z}) := \mathcal{S}\bigl(\mathcal{D}(F(\boldsymbol{Z}))\bigr) + \frac{\lambda}{2}\|\boldsymbol{Z} - \bar{\boldsymbol{Z}}\|_2^2.
    \label{eq:exact_objective}
\end{equation}
Here, $\mathcal{S}$ is defined on the decoded sequence, and may combine local smoothness between adjacent frames, semantic consistency along the path, and regularity of the transition speed. The second term is a regularization term that attracts the optimized path toward an anchor path $\bar{\boldsymbol{Z}}$, such as an initialization to which we  wish the optimized path to remain close.

Although the objective is defined on the decoded sequence $\boldsymbol{Y}$, the optimization variables are the noise-path latents $\boldsymbol{Z}$. Treating $\boldsymbol{Y}$ directly as the variable turns morphing into an unconstrained image-space fitting problem. In Sec.~\ref{sec:main-quant}, we show that direct decoded-frame optimization can drastically reduce the optimized losses while leaving the visual sequence almost unchanged, suggesting that it adversarially exploits $\mathcal{S}(\boldsymbol{Y})$ without perceptually improving the transition. In contrast, optimizing $\boldsymbol{Z}$ through the diffusion mapping $F$ keeps each decoded frame tied to the diffusion process prior, while still allowing direct optimization of a sequence-level smoothness objective.

The full gradient of $\Psi$ with respect to the path variables is
\begin{equation}
    \nabla_{\boldsymbol{Z}} \Psi_\lambda(\boldsymbol{Z})
    =
    J_F(\boldsymbol{Z})^{\top}
    J_{\mathcal{D}}(F(\boldsymbol{Z}))^{\top}
    \nabla_{\boldsymbol{Y}} \mathcal{S}(\boldsymbol{Y}) + \lambda \left( \boldsymbol{Z} - \bar{\boldsymbol{Z}} \right),
    \label{eq:exact_gradient_generic}
\end{equation}
where $J_{\mathcal{D}}$ and $J_F$ are the Jacobians of the decoder $\mathcal{D}$ and the diffusion process $F$, respectively. Computing this gradient is expensive because it requires backpropagation through the whole diffusion process. We therefore use a surrogate update that approximates $J_F(\boldsymbol{Z})^\top$ by the identity map, while retaining gradients through the decoder and the decoded-path objective:
\begin{equation}
    q_\lambda(\boldsymbol{Z})
    :=
    J_{\mathcal{D}}(F(\boldsymbol{Z}))^{\top}
    \nabla_{\boldsymbol{Y}} \mathcal{S}(\boldsymbol{Y}) + \lambda \left( \boldsymbol{Z} - \bar{\boldsymbol{Z}} \right).
    \label{eq:surrogate_direction}
\end{equation}
We set to zero the elements of $q_\lambda(\cdot)$ corresponding to the endpoint images, as we do not wish to update them, and with slight abuse of notation regard this modified direction as $q_\lambda(\cdot)$. In the following, we omit $\lambda$ from $\Psi_\lambda(\cdot)$ and $q_\lambda(\cdot)$ for notational convenience. We then use $q(\boldsymbol{Z})$ as a surrogate update direction for the noise-path variables $\boldsymbol{Z}$ and update the interior latents by
\begin{equation}
    \boldsymbol{Z} \leftarrow \boldsymbol{Z} - \eta q(\boldsymbol{Z}),
    \label{eq:mixed_update}
\end{equation}
where $\eta>0$ is some step size.

This update rule is the zero-order type approximation used by \oursshort{}: the denoising-chain map is evaluated in the forward pass but is not backpropagated through, while gradients still propagate through the decoder and the decoded-path objective.
In this sense, $q$ is a straight-through-type estimator~\citep{bengio2013estimating}, applied to the entire denoising chain.
Intuitively, this surrogate can work when the omitted diffusion-process Jacobian does not strongly rotate the update directions encountered during optimization. In that case, moving the noise latents along the surrogate direction changes the denoised latents in a compatible direction, so replacing $J_F(\boldsymbol Z)^\top$ by the identity can still yield a direction aligned with the true gradient.
The following corollary formalizes this intuition: under alignment and regularity assumptions, the surrogate direction $q(\boldsymbol{Z})$ leads to a sufficient decrease of the target objective $\Psi(\boldsymbol{Z})$ (see App.~\ref{sec:all_proofs} for the proof).

\begin{corollary}[Sufficient decrease of the target objective]
    \label{thm:mixed_order_descent}
    Let $\boldsymbol{Z}$ be as defined in~\eqref{eq:vector_stack}, and let the iterates be generated by
    $\boldsymbol{Z}^{k+1}=\boldsymbol{Z}^{k}-\eta q(\boldsymbol{Z}^{k})$.
    Assume that $\Psi(\boldsymbol{Z}) \ge 0$, that $\Psi$ is $L_{\Psi}$-smooth, \ie
    \begin{equation}
        \| \nabla \Psi(\boldsymbol{Z}_1) - \nabla \Psi(\boldsymbol{Z}_2) \|_2
        \le
        L_\Psi \| \boldsymbol{Z}_1 - \boldsymbol{Z}_2 \|_2,
        \qquad
        \forall \boldsymbol{Z}_1,\boldsymbol{Z}_2,
        \label{eq:l_smoothness_def}
    \end{equation}
    and that there exists a constant $\gamma>0$ such that
    \begin{equation}
        \langle \nabla \Psi(\boldsymbol{Z}),\, q(\boldsymbol{Z}) \rangle
        \ge
        \gamma \|q(\boldsymbol{Z})\|_2^2,
        \qquad
        \forall \boldsymbol{Z}.
        \label{eq:acute_alignment}
    \end{equation}
    If the step size satisfies $0 < \eta < \frac{2\gamma}{L_{\Psi}}$, then
    $c_\eta := \gamma \eta-\frac{L_{\Psi}}{2}\eta^2 > 0$, and for every $k \ge 0$,
    \begin{equation}
        \Psi(\boldsymbol{Z}^{k+1})
        \le
        \Psi(\boldsymbol{Z}^{k})
        -
        c_\eta \|q(\boldsymbol{Z}^{k})\|_2^2
        \le
        \Psi(\boldsymbol{Z}^{k}).
    \label{eq:loss_monotonicity}
    \end{equation}
\end{corollary}

Corollary~\ref{thm:mixed_order_descent}  identifies the key condition under which the zero-order surrogate is descent-producing: alignment between $q(\boldsymbol Z)$ and the full gradient $\nabla\Psi(\boldsymbol Z)$, as in~\eqref{eq:acute_alignment}.
This result is reminiscent of descent analyses of gradient methods~\citep{bertsekas2000gradient,ajalloeian2020convergence}. Here, however, we analyze it in the framework of zero-order optimization through the entire diffusion process. This yields the condition in~\eqref{eq:acute_alignment}, that can be checked on a real model, as we do below.
Under the corollary's assumptions, the sequence of losses $\{\Psi(\boldsymbol{Z}^k)\}_{k\ge0}$ is monotonically non-increasing. Since $\Psi$ is bounded below, the surrogate updates vanish asymptotically, \ie $q(\boldsymbol{Z}^{k}) \to 0$. If, in addition, there exists $\delta>0$ such that
\begin{equation}
    \|\nabla \Psi(\boldsymbol{Z})\|_2 \le \delta \|q(\boldsymbol{Z})\|_2,
    \label{eq:grad_surrogate_compare}
\end{equation}
then also $\nabla\Psi(\boldsymbol{Z}^{k}) \to 0$.

\myparagraph{Verifying the alignment condition.}
We check the conditions of Cor.~\ref{thm:mixed_order_descent} at the configuration of all our experiments ($T=50$, $\lambda=0$). We compute the exact gradient $\nabla\Psi$ by backpropagating through the full 50-step DDIM chain with per-step checkpointing, and evaluate $\gamma(\boldsymbol Z)=\langle\nabla\Psi(\boldsymbol Z),q(\boldsymbol Z)\rangle/\|q(\boldsymbol Z)\|_2^2$ along the optimization trajectories of 20 MorphBench pairs, from the SLERP initialization to the final iterate, and on random Gaussian paths (App.~\ref{ap:assumptions_validation}). As Tab.~\ref{tab:gamma_T50} shows, $\gamma(\boldsymbol Z)$ is positive at every evaluated point, and it grows along the optimization: the smoother the path, the better the surrogate is aligned with the true gradient. The ratios in~\eqref{eq:l_smoothness_def} and~\eqref{eq:grad_surrogate_compare} remain bounded, as at $T=10$ (App.~\ref{ap:assumptions_validation}).

\begin{table}[t]
    \centering
    \caption{\textbf{Empirical alignment at the reported configuration.} Minimum and median of $\gamma(\boldsymbol Z)=\langle\nabla\Psi(\boldsymbol Z),q(\boldsymbol Z)\rangle/\|q(\boldsymbol Z)\|_2^2$ with exact gradients through the 50-step chain. The last row is the $T=10$ diagnostic of App.~\ref{ap:assumptions_validation}.}
    \label{tab:gamma_T50}
    \small
    \begin{tabular}{lcc}
        \toprule
        Setting & min $\gamma$ & median $\gamma$ \\
        \midrule
        Trajectories, sparse stage ($T=50$) & 0.020 & 0.32 \\
        Trajectories, dense stage ($T=50$) & 0.063 & 0.79 \\
        Random paths ($T=50$) & 0.064 & 0.41 \\
        Random paths ($T=10$) & 0.124 & -- \\
        \bottomrule
    \end{tabular}
\vspace{-1em}
\end{table}

\myparagraph{Why is the alignment positive?}
In high dimensions, unrelated vectors are nearly orthogonal, so why should $\gamma$ be positive? Let $\boldsymbol g=J_{\mathcal D}^\top\nabla_{\boldsymbol Y}\mathcal S$. With $\lambda=0$, we have $q=\boldsymbol g$ and $\nabla\Psi=J_F^\top \boldsymbol g$, so that $\langle\nabla\Psi,q\rangle=\boldsymbol g^\top J_F\,\boldsymbol g$. This is a quadratic form of the Jacobian of the diffusion map, not an inner product of unrelated vectors, and it is positive whenever the symmetric part of $J_F$ is positive definite along $\boldsymbol g$. This would be the case if the PF-ODE map were close to an optimal-transport map~\citep{khrulkov2023understanding}, since by Brenier's theorem~\citep{brenier1991polar} such a map is the gradient of a convex potential, whose Jacobian is symmetric positive semi-definite. We view this as a hypothesis consistent with our measurements, not as a rigorous proof.

The formulation also supports viewing \oursshort{} as a controlled refinement of a reference path. The regularization term in~\eqref{eq:exact_objective} provides an explicit way to bias the solution toward a reference path when $\lambda>0$. In App.~\ref{sec:all_proofs}, we further present Prop.~\ref{prop:local_bounded_drift}, which assumes a local error bound and characterizes when a limiting stationary point remains locally close to the chosen reference path. Thus, under the stated assumptions, the surrogate update decreases the target objective while the optimized path remains tied to the initial reference path.

\vspace{-4pt}
\subsection{Objective instantiation and coarse-to-fine refinement}
\vspace{-4pt}
The conceptual framework above does not depend on a particular initialization, path-quality functional $\mathcal{S}$, or optimization schedule. In our experiments, we instantiate $\mathcal{S}$ using commonly used morphing smoothness criteria on adjacent decoded frames: LPIPS-based~\citep{zhang2018unreasonable} perceptual path length (LPIPS-PPL), LPIPS-based path-distance variance (PDV), and a DINO-based~\citep{caron2021emerging} semantic path-length term (DINO-PPL). We initialize the path by SLERP in the model's native Gaussian noise space and update the noise latents using~\eqref{eq:mixed_update} inside the two-stage coarse-to-fine schedule described below. Thus, the practical instantiation refines a prior-aligned reference path using decoded-sequence losses.
Specifically, for a set $\mathcal P$ of consecutive frame pairs, let $d^{\mathrm L}_{ij}$ and $d^{\mathrm D}_{ij}$ denote the LPIPS and DINO distances between the decoded frames $\boldsymbol y_i$ and $\boldsymbol y_j$. We minimize
\begin{equation}
    \mathcal{L}(\mathcal{P})
    =
    \frac{1}{|\mathcal{P}|}\sum_{(i,j)\in\mathcal{P}}
    \Bigl(
    \lambda_{\mathrm{LPIPS}}\, d^{\mathrm L}_{ij}
    +\lambda_{\mathrm{DINO}}\, d^{\mathrm D}_{ij}
    +\lambda_{\mathrm{PDV}}\bigl(d^{\mathrm L}_{ij}-\mu_{\mathcal P}\bigr)^2
    \Bigr),
    \quad
    \mu_{\mathcal P}=\frac{1}{|\mathcal P|}\sum_{(i,j)\in\mathcal P} d^{\mathrm L}_{ij}.
    \label{eq:stage_loss}
\end{equation}
The first two terms are path lengths, and the third encourages a uniform transition speed. We use $(\lambda_{\mathrm{LPIPS}},\lambda_{\mathrm{DINO}},\lambda_{\mathrm{PDV}})=(0.5,0.5,3)$ throughout; the pair sets are defined below, and the DINO distance in App.~\ref{app:instantiated-objective}.
Optimizing the path in a single-stage may induce mid-path drift (we refer to the first and last rows of Fig.~\ref{fig:ablation_qual_chair03}). To mitigate this, we propose a two-stage coarse-to-fine optimization framework, as detailed in Alg.~\ref{alg:coarse_to_fine} (App.~\ref{ap:alg}). In our 17-frame experiments, frames $0$ and $16$ are fixed endpoints. Let $\mathcal G$ denote the set of frame indices optimized at a given stage. In the sparse stage, we optimize the coarse interior frames $\mathcal G_1=\{4,8,12\}$ and evaluate the objective on consecutive frames of the sorted set $\mathcal{G}_1$ along with the endpoints. We then initialize the remaining frames by local SLERP within the optimized coarse segments. In the dense stage, we refine all non-endpoint frames $\mathcal G_2=\{1,\ldots,15\}$ and evaluate the objective on the full set of adjacent-pairs. As illustrated in Fig.~\ref{fig:qual_stages}, this schedule helps preserve endpoint consistency before producing the dense morph. A step-by-step visualization of the intermediate frames along the optimization trajectory is provided in App.~\ref{app:diagnostics}, Fig.~\ref{fig:frames_along_opt_appendix}.

\vspace{-5pt}
\section{Experiments}
\vspace{-5pt}
\label{sec:experiments}

In this section, we evaluate \oursshort{} empirically and show that it improves morph quality over prior diffusion-morphing methods.

\vspace{-4pt}
\subsection{Experimental setup}
\vspace{-4pt}
We evaluate \oursshort{} on the MorphBench (MB)~\citep{zhang2024diffmorpher} and Morph4Data (M4D)~\citep{cao2025freemorph} datasets, which contain 90 and 76 pairs, respectively, as well as on 50-pair subsets of AFHQ (AF)~\citep{choi2020stargan} and CAHQ (CA)~\citep{karras2018progressive}, which we constructed as described in App.~\ref{app:data-prompts}.

\newcommand{\FigPairA}{CAHQ_pair006}
\newcommand{\FigPairB}{Metamorphosis_raccoon}
\newcommand{\FigPairC}{wave}
\newcommand{\FigPairD}{class_d_dog}
\newcommand{\FigPairE}{AFHQ_pair029}
\newcommand{\FigPairF}{van_pearl}

\newlength{\oursqualimgw}
\newlength{\oursqualgroupsep}
\newlength{\oursqualrowsep}
\newlength{\oursqualpairsep}
\newlength{\oursqualheaderspace}

\setlength{\oursqualimgw}{2.2cm}
\setlength{\oursqualgroupsep}{12pt}
\setlength{\oursqualrowsep}{8pt}
\setlength{\oursqualpairsep}{30pt}
\setlength{\oursqualheaderspace}{2pt}

\newcommand{\oursqualheaders}{%
    \multicolumn{1}{c}{\textbf{Input A}} &
    \multicolumn{3}{c}{} &
    \multicolumn{1}{c}{\textbf{Input B}} &
    \multicolumn{1}{c}{\textbf{Input A}} &
    \multicolumn{3}{c}{} &
    \multicolumn{1}{c}{\textbf{Input B}}%
}

\newcommand{\oursqualblock}[1]{%
    \adjustbox{valign=c}{\includegraphics[width=\oursqualimgw]{figs/morphs/Ours/#1/frame_000.png}} &
    \adjustbox{valign=c}{\includegraphics[width=\oursqualimgw]{figs/morphs/Ours/#1/frame_004.png}} &
    \adjustbox{valign=c}{\includegraphics[width=\oursqualimgw]{figs/morphs/Ours/#1/frame_008.png}} &
    \adjustbox{valign=c}{\includegraphics[width=\oursqualimgw]{figs/morphs/Ours/#1/frame_012.png}} &
    \adjustbox{valign=c}{\includegraphics[width=\oursqualimgw]{figs/morphs/Ours/#1/frame_016.png}}%
}

\begin{figure*}[t]
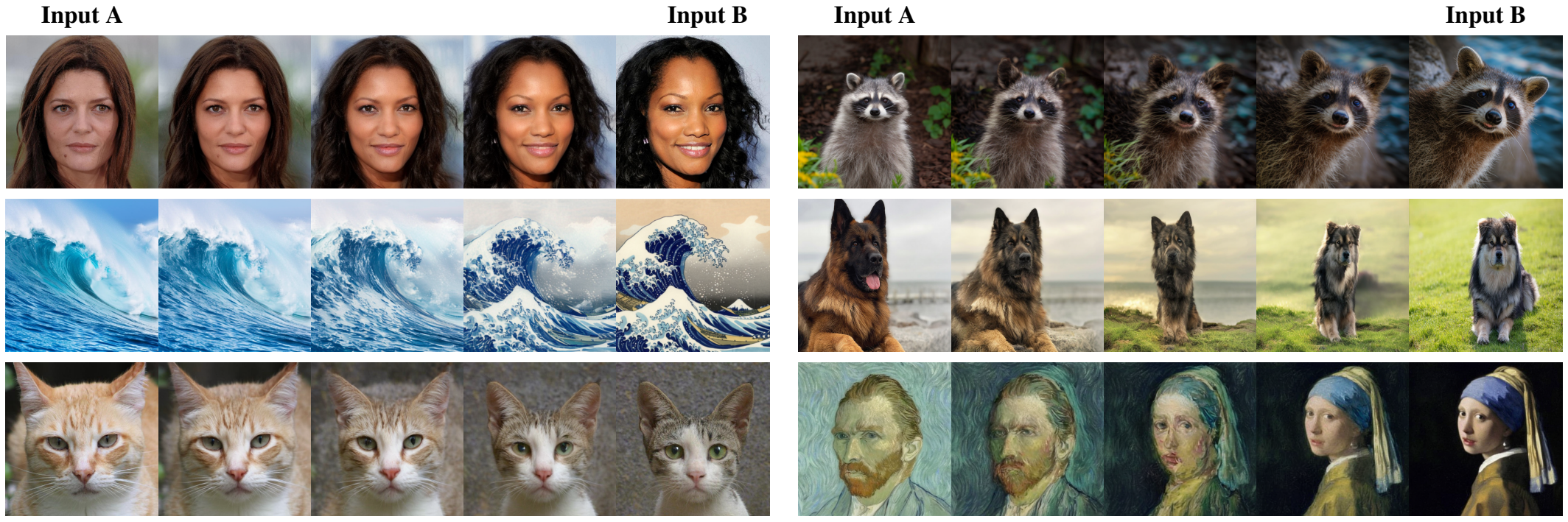

    \centering
    \resizebox{\textwidth}{!}{%
    \begin{tabular}{
        @{}c@{}c@{}c@{}c@{}c@{\hspace{\oursqualgroupsep}}
        c@{}c@{}c@{}c@{}c@{}
    }

        \oursqualheaders \\[\oursqualheaderspace]

        \oursqualblock{\FigPairA} &
        \oursqualblock{\FigPairB}
        \\[\oursqualpairsep]

        \oursqualblock{\FigPairC} &
        \oursqualblock{\FigPairD}
        \\[\oursqualpairsep]

        \oursqualblock{\FigPairE} &
        \oursqualblock{\FigPairF}

    \end{tabular}%
    }
    \caption{\textbf{Qualitative examples produced by \oursshort{}.} We show six representative morphs; for each pair, we display the two endpoints and three intermediate frames.}
    \label{fig:qual_ours_multi}
    \vspace{-1em}
\end{figure*}


We compare against the following baselines: plain SLERP, DiffMorpher~\citep{zhang2024diffmorpher}, IMPUS~\citep{yang2023impus}, FreeMorph~\citep{cao2025freemorph}, and the diffusion-latent geodesic method of~\citet{yu2025probability}, which we denote as \emph{GeoMorph}. We rerun all compared methods under the same Stable Diffusion~2.1 (SD~2.1) backbone and with the same dataset-specific prompts. For \oursshort{}, intermediate frame conditioning is obtained by linearly interpolating between the endpoint text embeddings. All experiments use $\lambda=0$ in~\eqref{eq:exact_objective} (see App.~\ref{app:ablations} for an ablation on $\lambda$). We note that \oursshort{} applies to other diffusion models as well -- results with SDXL are reported in App.~\ref{app:sdxl}.

We follow the standard 17-frame evaluation protocol used in prior diffusion-morphing works. All methods generate sequences of 17 frames (15 intermediate frames). All experiments are run on an NVIDIA A100 GPU. The sparse stage is optimized for $100$ steps. We report two dense-stage optimization budgets, \oursfifty{} and \oursonefifty{}, which use $50$ and $150$ dense-stage optimization steps, respectively. Since \oursshort{} is a finite-budget refinement initialized from the SLERP reference path, we use the unregularized objective, $\lambda=0$ in~\eqref{eq:exact_objective}; positive anchor-regularization weights are more conservative and thus require more iterations to reach comparable losses, as discussed in App.~\ref{app:ablations}. Unless explicitly stated otherwise, we use \oursshort{} to refer to the main \oursonefifty{} setting. Additional implementation details are provided in App.~\ref{app:impl-details}.

\vspace{-4pt}
\subsection{Qualitative results}
\vspace{-4pt}
\label{sec:qual-results}

Figures~\ref{fig:teaser} and~\ref{fig:qual_ours_multi} show representative morph sequences produced by \oursshort{} across multiple pairs, while Fig.~\ref{fig:qual_comp} compares all methods on a representative image pair. Additional qualitative results are provided in App.~\ref{ap:additional_results}.
Qualitatively, \oursshort{} produces smoother transitions than competing methods, with fewer abrupt semantic changes, while usually preserving coherent intermediate frames that remain visually consistent with the endpoints.

\vspace{-4pt}
\subsection{Quantitative results}
\vspace{-4pt}
\label{sec:main-quant}
\paragraph{Metrics.}
We report five quantitative metrics. As a distributional-fidelity proxy, FID is computed at the dataset level between the distribution of endpoint images and the distribution of generated intermediate images, following the benchmark protocol of~\citet{zhang2024diffmorpher}: we randomly sample two intermediate frames per pair over 10 trials and report the mean FID. LPIPS-PPL is the sum of adjacent LPIPS distances over the full 17-frame sequence. DINO-PPL is defined analogously, using DINOv2 patch-token cosine distance. DreamSim-PPL is defined analogously using DreamSim~\citep{fu2023dreamsim}. Following~\citet{yu2025probability}, we report PDV as the standard deviation of adjacent LPIPS distances in the sequence.
Lower is better for all metrics.

\newcommand{\otherMethodsFigPair}{class_d_dog}

\begin{figure*}[t]
    \centering
    \resizebox{\textwidth}{!}{%
    \begin{tabular}{
        @{}c@{\hspace{\cmplabelsep}}
        c@{\hspace{\cmpendptsep}}
        c@{}c@{}c@{}c@{}c@{}c@{}c@{\hspace{\cmpendptsep}}
        c@{}@{}
    }

        \adjustbox{valign=c}{\makebox[\cmplabelw][r]{\raisebox{.25\height}{SLERP}}} &
        \adjustbox{valign=c}{\includegraphics[width=\cmpimgw]{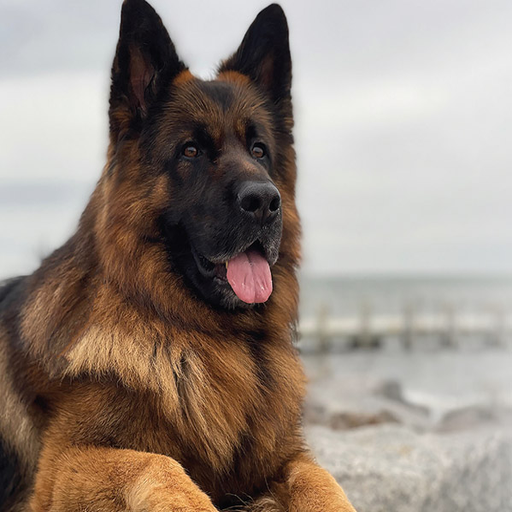}} &
        \adjustbox{valign=c}{\includegraphics[width=\cmpimgw]{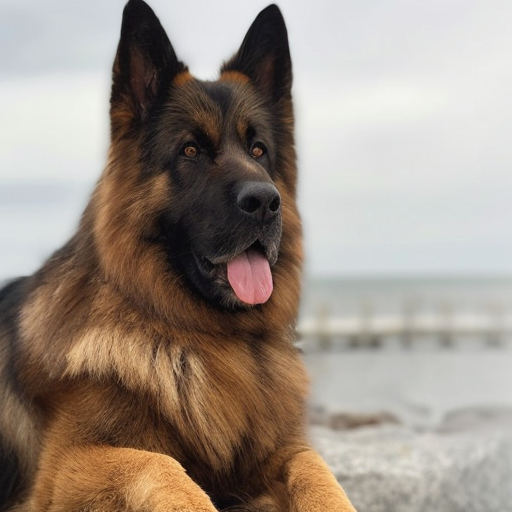}} &
        \adjustbox{valign=c}{\includegraphics[width=\cmpimgw]{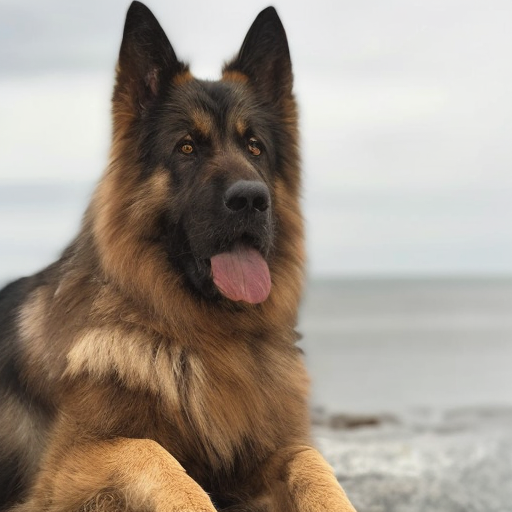}} &
        \adjustbox{valign=c}{\includegraphics[width=\cmpimgw]{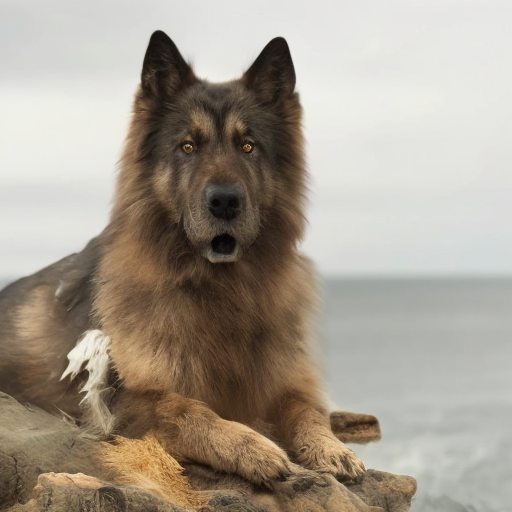}} &
        \adjustbox{valign=c}{\includegraphics[width=\cmpimgw]{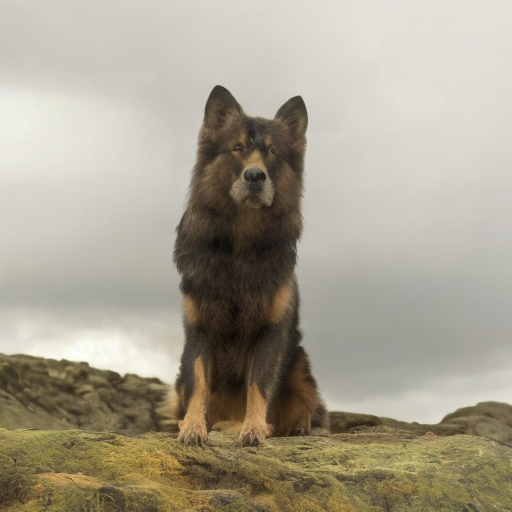}} &
        \adjustbox{valign=c}{\includegraphics[width=\cmpimgw]{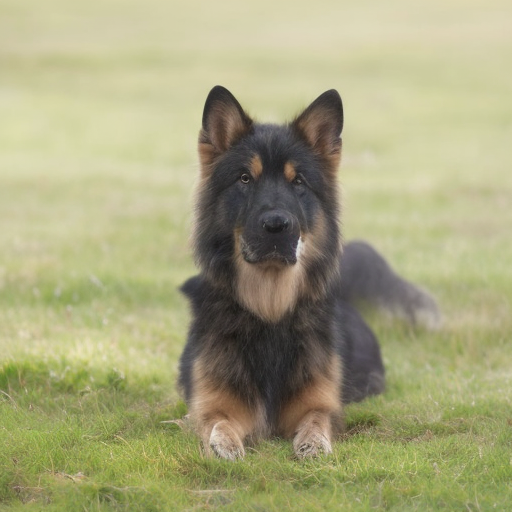}} &
        \adjustbox{valign=c}{\includegraphics[width=\cmpimgw]{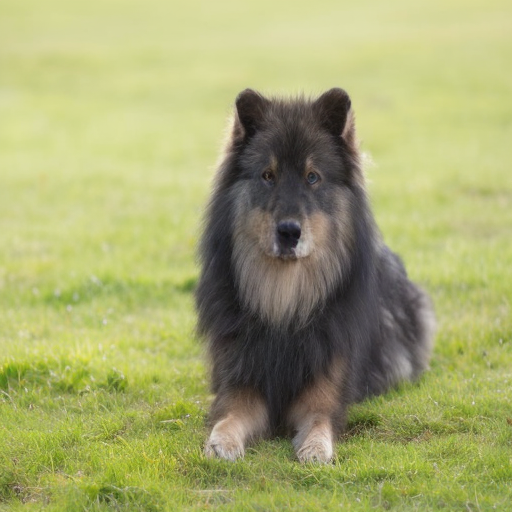}} &
        \adjustbox{valign=c}{\includegraphics[width=\cmpimgw]{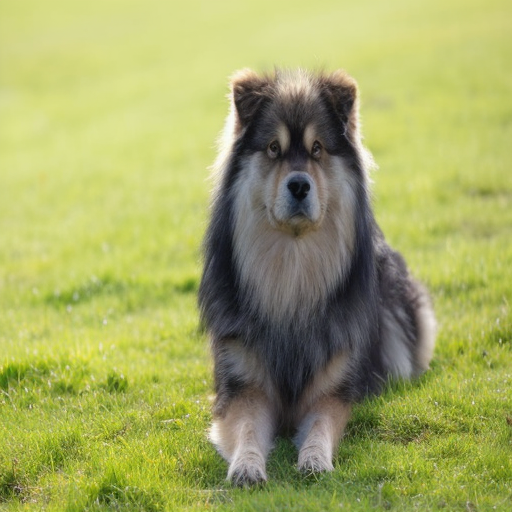}} &
        \adjustbox{valign=c}{\includegraphics[width=\cmpimgw]{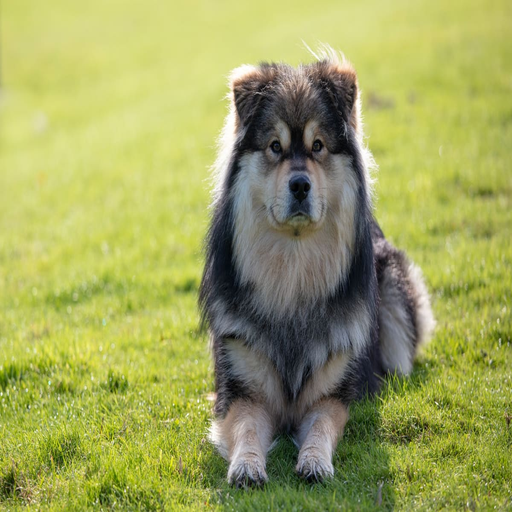}}
        \\[\cmprowsep]

        \adjustbox{valign=c}{\makebox[\cmplabelw][r]{\raisebox{.25\height}{DiffMorpher}}} &
        \adjustbox{valign=c}{\includegraphics[width=\cmpimgw]{figs/morphs/slerp/\otherMethodsFigPair/frame_000.png}} &
        \adjustbox{valign=c}{\includegraphics[width=\cmpimgw]{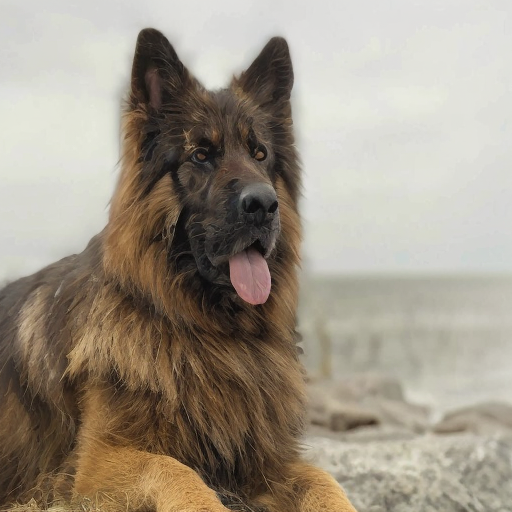}} &
        \adjustbox{valign=c}{\includegraphics[width=\cmpimgw]{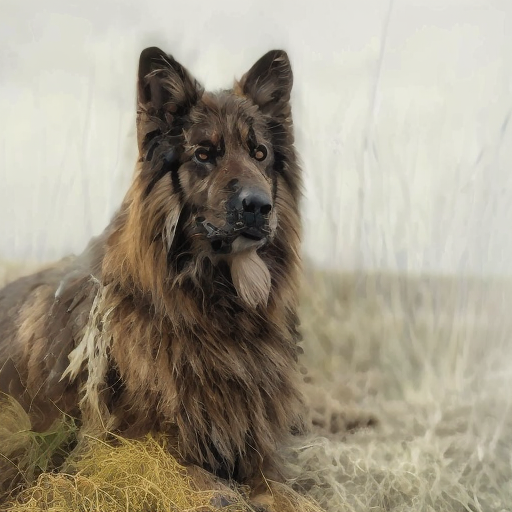}} &
        \adjustbox{valign=c}{\includegraphics[width=\cmpimgw]{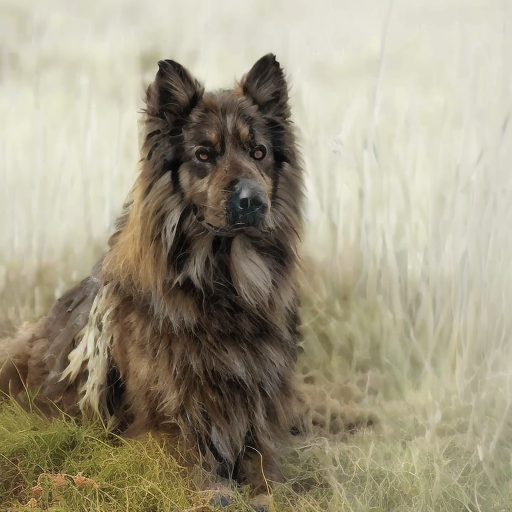}} &
        \adjustbox{valign=c}{\includegraphics[width=\cmpimgw]{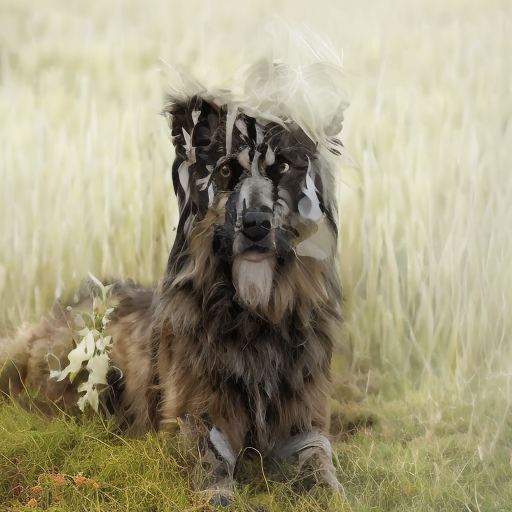}} &
        \adjustbox{valign=c}{\includegraphics[width=\cmpimgw]{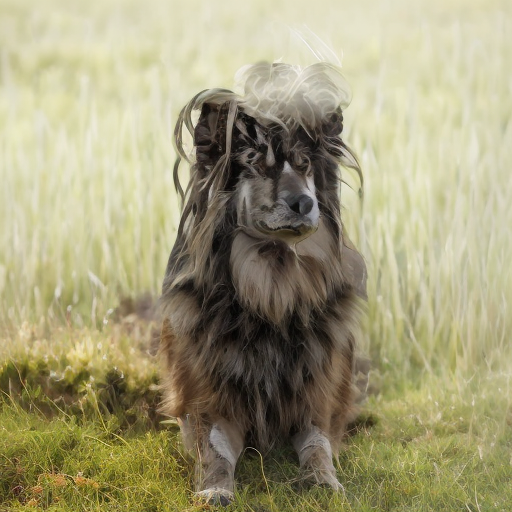}} &
        \adjustbox{valign=c}{\includegraphics[width=\cmpimgw]{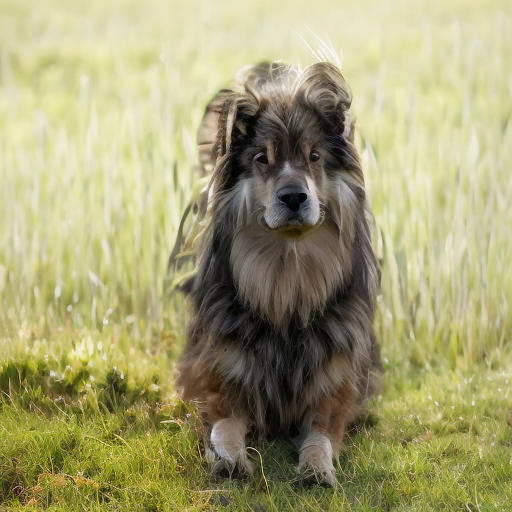}} &
        \adjustbox{valign=c}{\includegraphics[width=\cmpimgw]{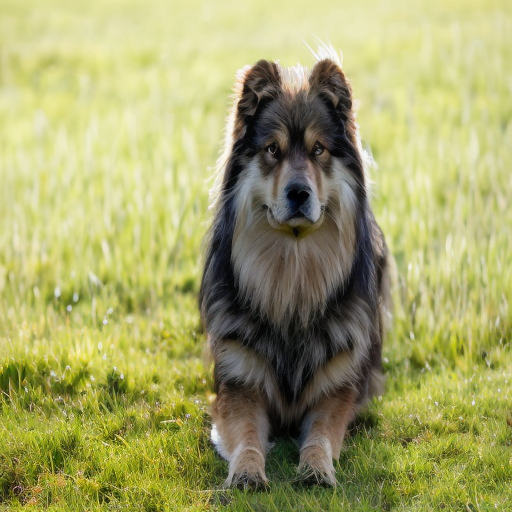}} &
        \adjustbox{valign=c}{\includegraphics[width=\cmpimgw]{figs/morphs/slerp/\otherMethodsFigPair/frame_016.png}}
        \\[\cmprowsep]

        \adjustbox{valign=c}{\makebox[\cmplabelw][r]{\raisebox{.25\height}{GeoMorph}}} &
        \adjustbox{valign=c}{\includegraphics[width=\cmpimgw]{figs/morphs/slerp/\otherMethodsFigPair/frame_000.png}} &
        \adjustbox{valign=c}{\includegraphics[width=\cmpimgw]{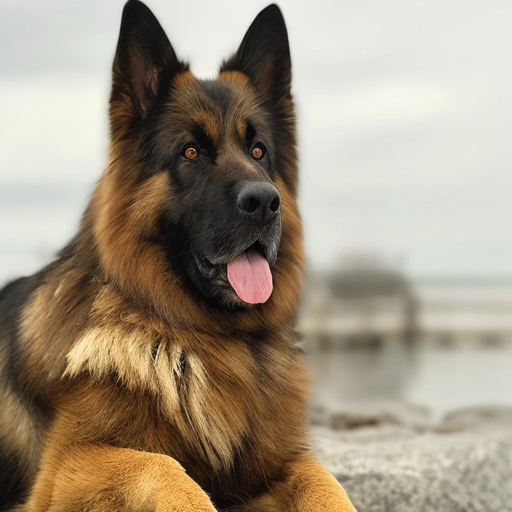}} &
        \adjustbox{valign=c}{\includegraphics[width=\cmpimgw]{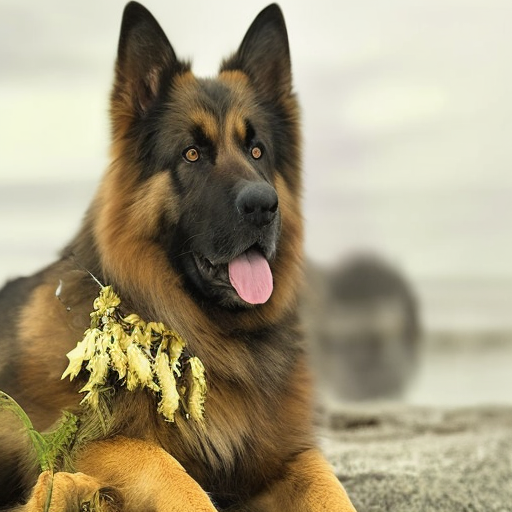}} &
        \adjustbox{valign=c}{\includegraphics[width=\cmpimgw]{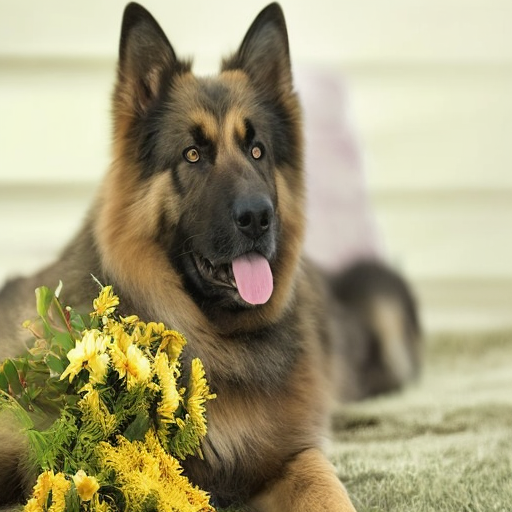}} &
        \adjustbox{valign=c}{\includegraphics[width=\cmpimgw]{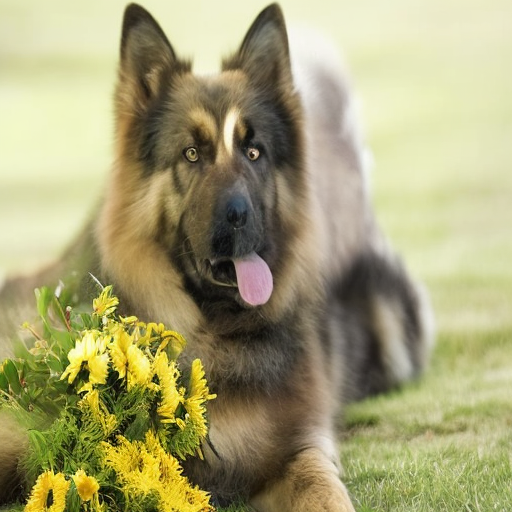}} &
        \adjustbox{valign=c}{\includegraphics[width=\cmpimgw]{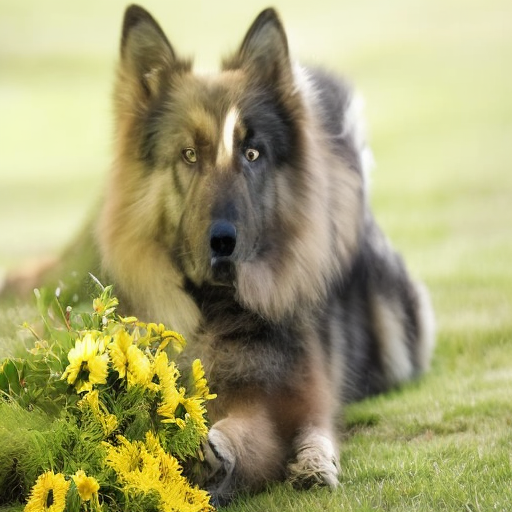}} &
        \adjustbox{valign=c}{\includegraphics[width=\cmpimgw]{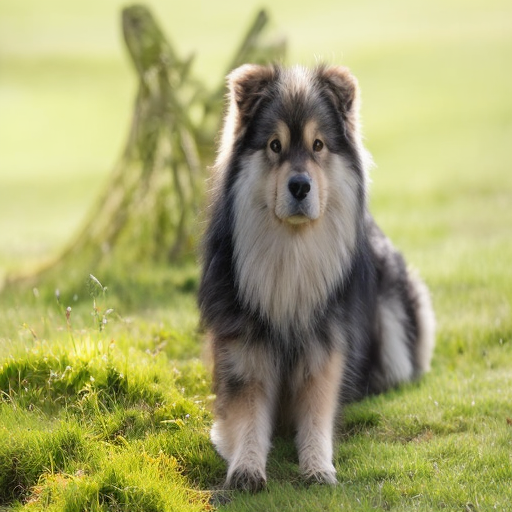}} &
        \adjustbox{valign=c}{\includegraphics[width=\cmpimgw]{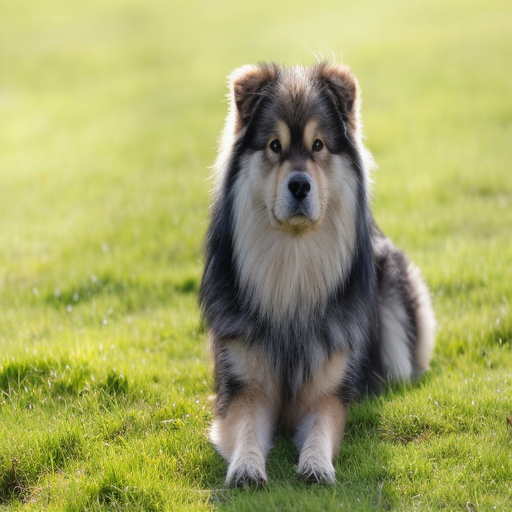}} &
        \adjustbox{valign=c}{\includegraphics[width=\cmpimgw]{figs/morphs/slerp/\otherMethodsFigPair/frame_016.png}}
        \\[\cmprowsep]

        \adjustbox{valign=c}{\makebox[\cmplabelw][r]{\raisebox{.25\height}{IMPUS}}} &
        \adjustbox{valign=c}{\includegraphics[width=\cmpimgw]{figs/morphs/slerp/\otherMethodsFigPair/frame_000.png}} &
        \adjustbox{valign=c}{\includegraphics[width=\cmpimgw]{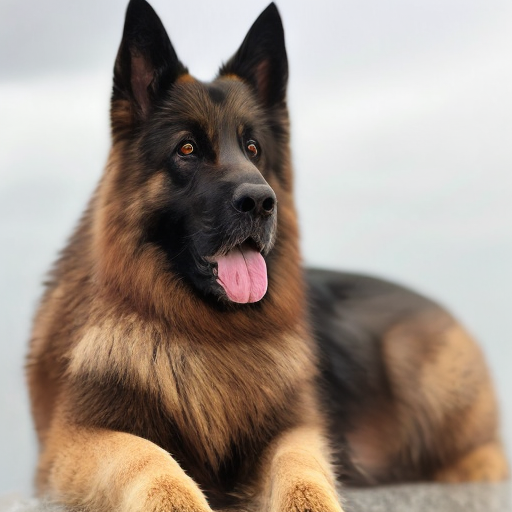}} &
        \adjustbox{valign=c}{\includegraphics[width=\cmpimgw]{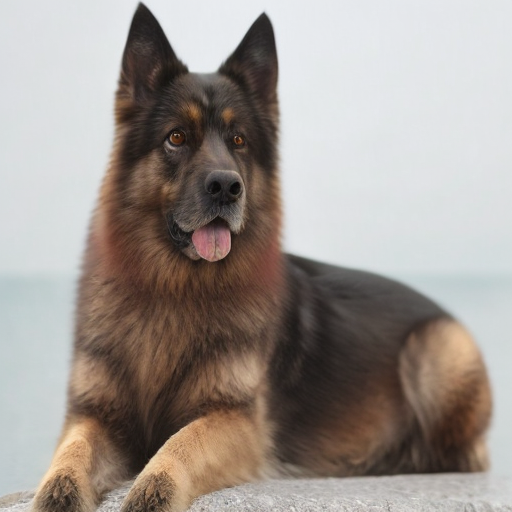}} &
        \adjustbox{valign=c}{\includegraphics[width=\cmpimgw]{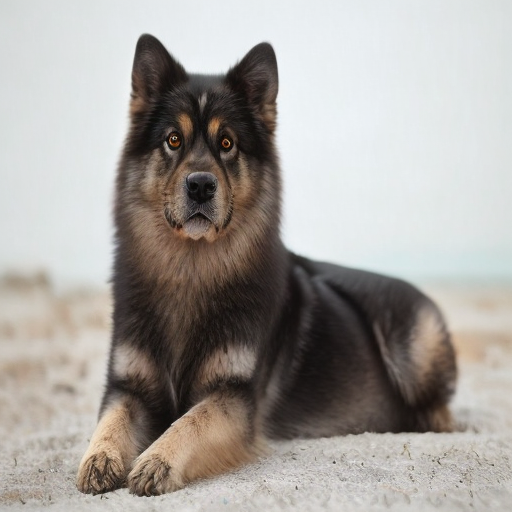}} &
        \adjustbox{valign=c}{\includegraphics[width=\cmpimgw]{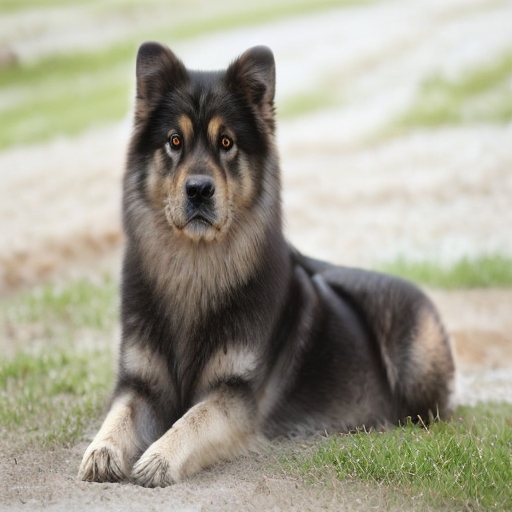}} &
        \adjustbox{valign=c}{\includegraphics[width=\cmpimgw]{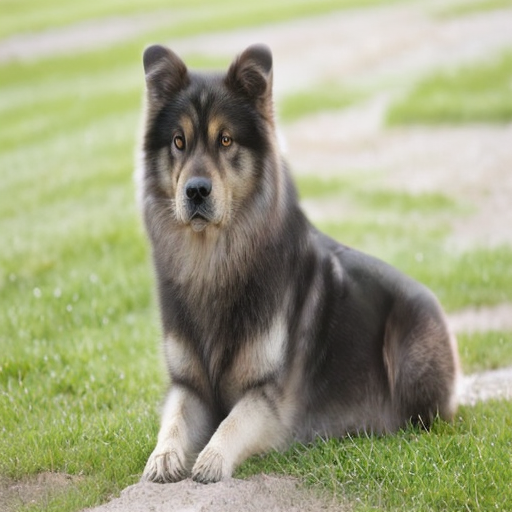}} &
        \adjustbox{valign=c}{\includegraphics[width=\cmpimgw]{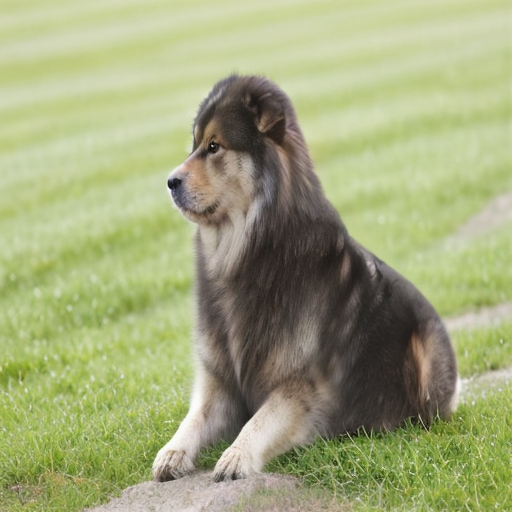}} &
        \adjustbox{valign=c}{\includegraphics[width=\cmpimgw]{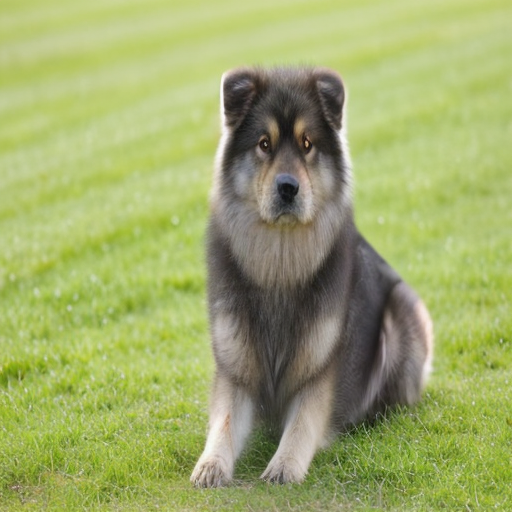}} &
        \adjustbox{valign=c}{\includegraphics[width=\cmpimgw]{figs/morphs/slerp/\otherMethodsFigPair/frame_016.png}}
        \\[\cmprowsep]

        \adjustbox{valign=c}{\makebox[\cmplabelw][r]{\raisebox{.25\height}{FreeMorph}}} &
        \adjustbox{valign=c}{\includegraphics[width=\cmpimgw]{figs/morphs/slerp/\otherMethodsFigPair/frame_000.png}} &
        \adjustbox{valign=c}{\includegraphics[width=\cmpimgw]{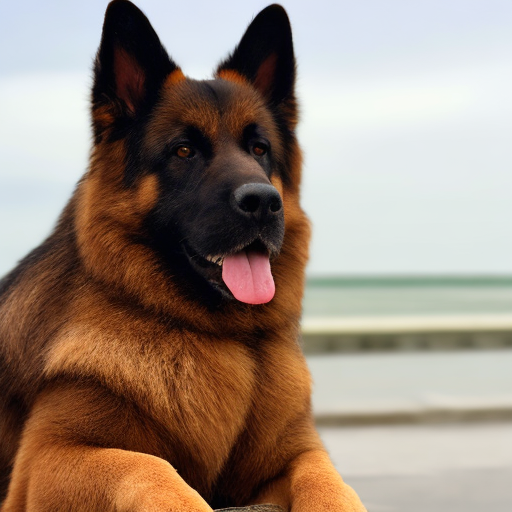}} &
            \adjustbox{valign=c}{\includegraphics[width=\cmpimgw]{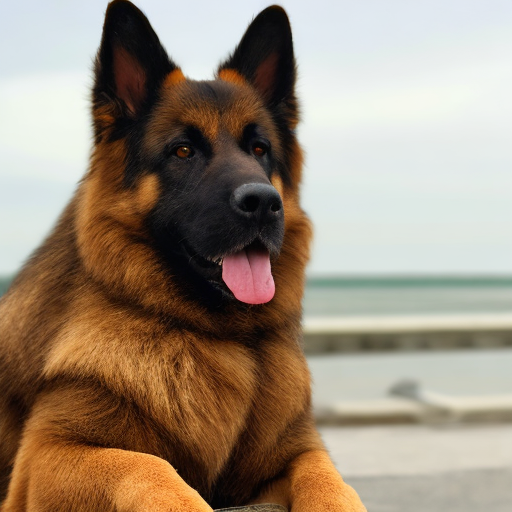}} &
        \adjustbox{valign=c}{\includegraphics[width=\cmpimgw]{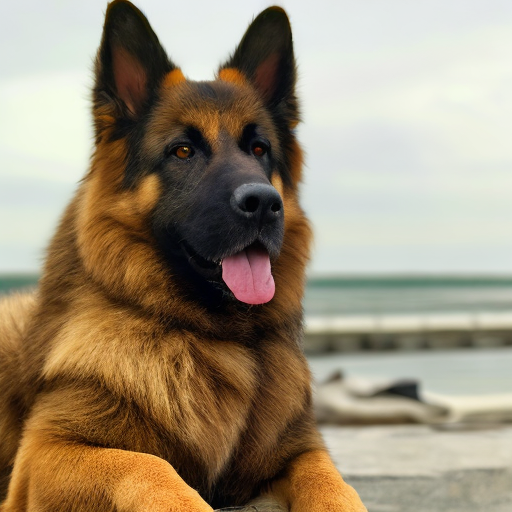}} &
        \adjustbox{valign=c}{\includegraphics[width=\cmpimgw]{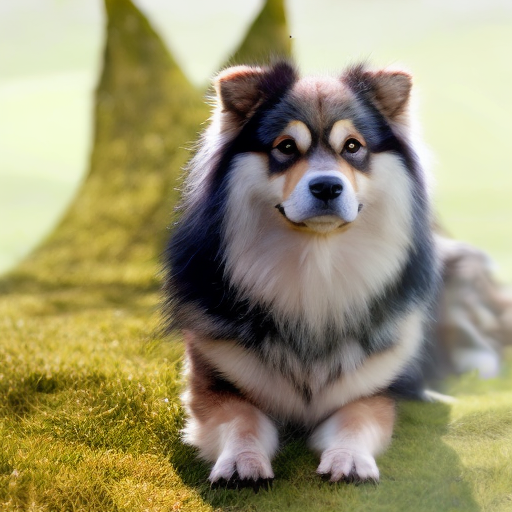}} &
        \adjustbox{valign=c}{\includegraphics[width=\cmpimgw]{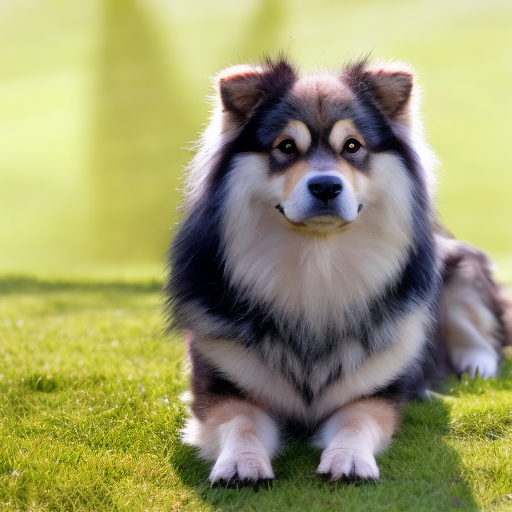}} &
        \adjustbox{valign=c}{\includegraphics[width=\cmpimgw]{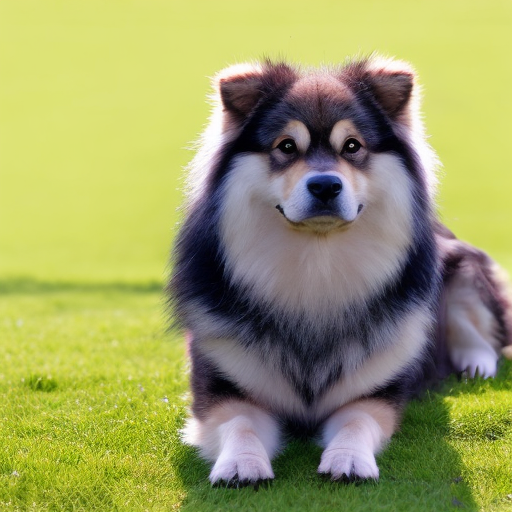}} &
        \adjustbox{valign=c}{\includegraphics[width=\cmpimgw]{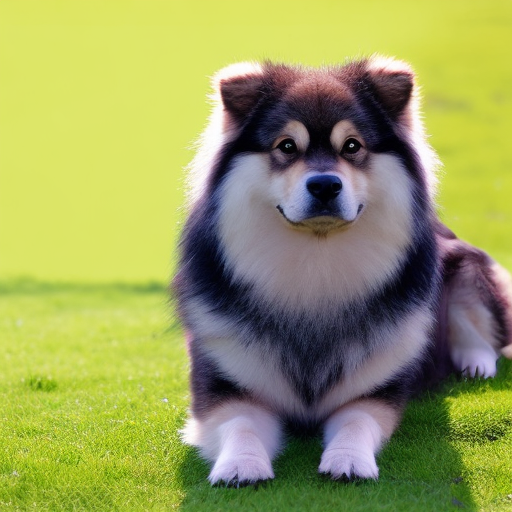}} &
        \adjustbox{valign=c}{\includegraphics[width=\cmpimgw]{figs/morphs/slerp/\otherMethodsFigPair/frame_016.png}}
        \\[\cmprowsep]
        
        \adjustbox{valign=c}{\makebox[\cmplabelw][r]{\raisebox{.25\height}{Ours}}} &
        \adjustbox{valign=c}{\includegraphics[width=\cmpimgw]{figs/morphs/slerp/\otherMethodsFigPair/frame_000.png}} &
        \adjustbox{valign=c}{\includegraphics[width=\cmpimgw]{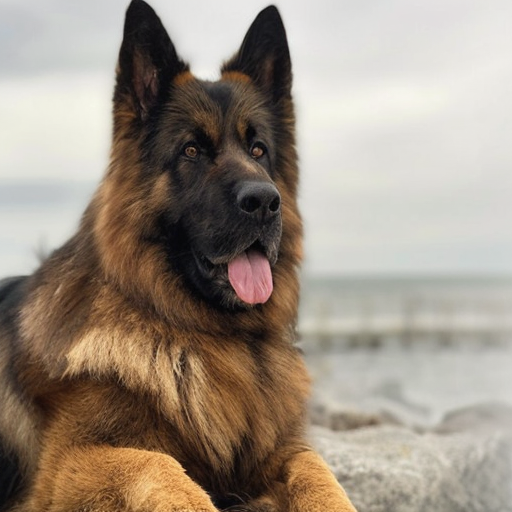}} &
        \adjustbox{valign=c}{\includegraphics[width=\cmpimgw]{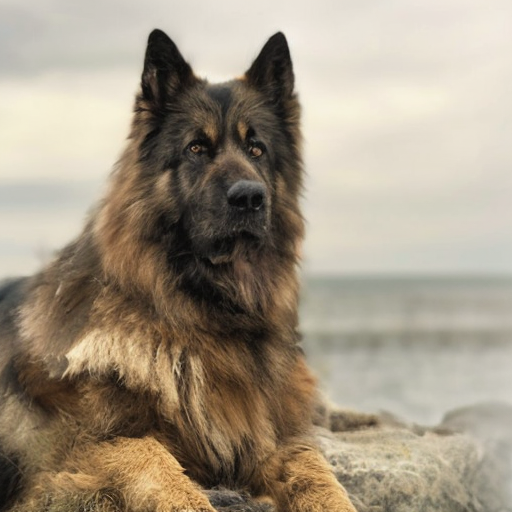}} &
        \adjustbox{valign=c}{\includegraphics[width=\cmpimgw]{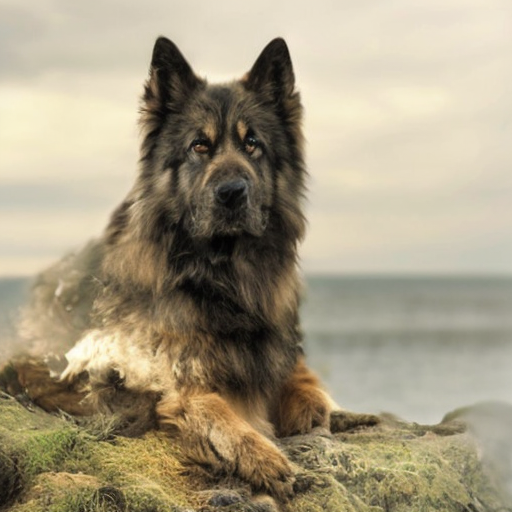}} &
        \adjustbox{valign=c}{\includegraphics[width=\cmpimgw]{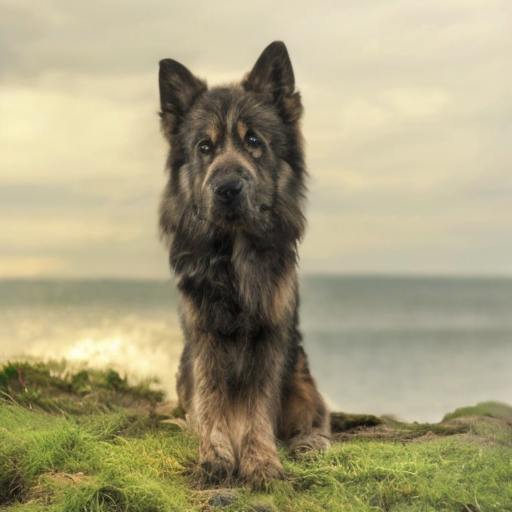}} &
        \adjustbox{valign=c}{\includegraphics[width=\cmpimgw]{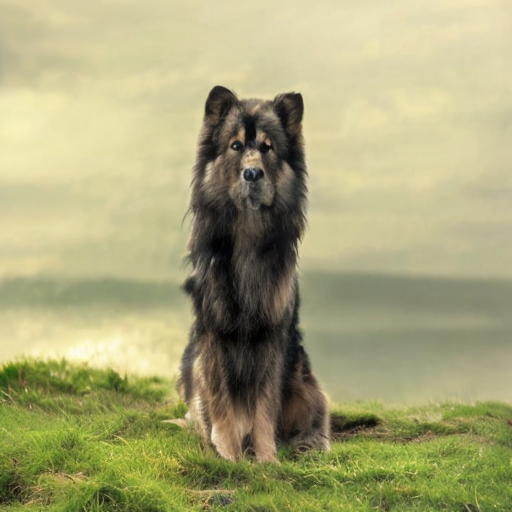}} &
        \adjustbox{valign=c}{\includegraphics[width=\cmpimgw]{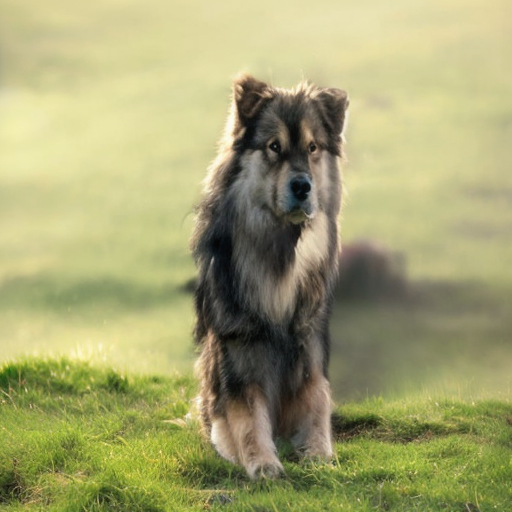}} &
        \adjustbox{valign=c}{\includegraphics[width=\cmpimgw]{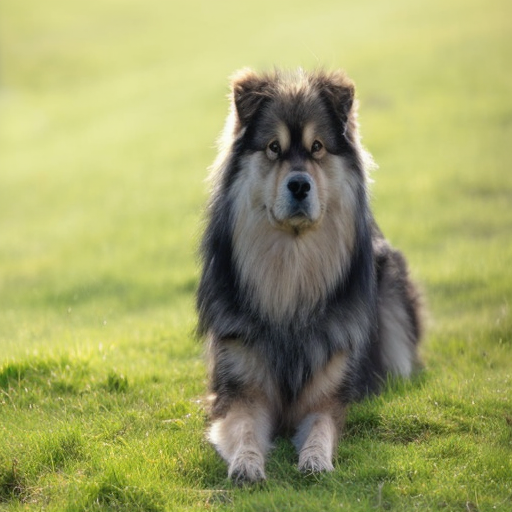}} &
        \adjustbox{valign=c}{\includegraphics[width=\cmpimgw]{figs/morphs/slerp/\otherMethodsFigPair/frame_016.png}}
        \\[\cmprowsep]

    \end{tabular}%
    }
    \caption{\textbf{Qualitative comparison.} Compared with prior methods, our approach yields smoother transitions while maintaining intermediate frames that remain more consistent with the endpoints.}
    \label{fig:qual_comp}
    \vspace{-1em}
\end{figure*}

\myparagraph{Quantitative comparison.} Table~\ref{tab:main_results} reports a quantitative comparison on all four datasets. Across all datasets, \oursshort{} achieves the best LPIPS-PPL, DINO-PPL, and DreamSim-PPL, and obtains the best or second-best PDV on most datasets. On three datasets, the \oursshort{} variants also achieve the best FID. On Morph4Data, \oursshort{} does not obtain the best FID, but it substantially improves the smoothness metrics, suggesting a dataset-dependent tradeoff between direct path smoothing and distributional fidelity. Overall, the quantitative results are consistent with the qualitative examples: \oursshort{} substantially improves path-smoothness metrics, with FID improvements on three of the four datasets. Statistical uncertainty for the per-pair smoothness metrics is analyzed in App.~\ref{app:paired_bootstrap}, where we report paired bootstrap confidence intervals over endpoint pairs for both \oursfifty{} and \oursonefifty{} against each competitor.

\begin{wrapfigure}{r}{0.36\textwidth}
    \centering
    \includegraphics[width=0.6\linewidth]{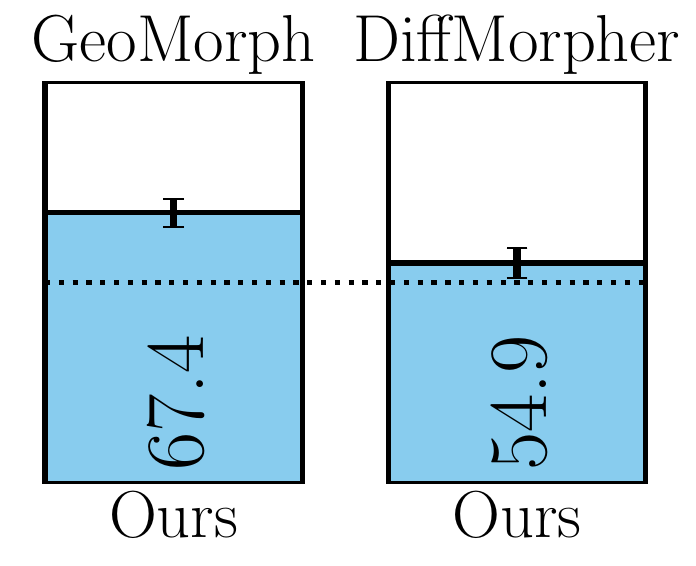}
    \vspace{-.5em}
    \captionof{figure}{\textbf{Human perceptual study.} The bar plots report the percentage of users who preferred our method over competing methods overall \wrt ($i$)~transition smoothness, ($ii$)~endpoint consistency, and ($iii$)~naturalness. Error bars show Wilson's $95\%$ confidence intervals.}
    \label{fig:user_study_res}
    \vspace{-.8em}
\end{wrapfigure}

\myparagraph{User study.} To further validate our method, we conducted a pairwise user study in which each participant was shown two image-morphing results -- ours and a competing method -- in random order. We compared our method to GeoMorph and DiffMorpher, which achieve the most comparable results to \oursshort{}. Participation in the user study was voluntary. Each questionnaire contained $20$ comparisons, where from each dataset $5$ comparisons were randomly selected. Users were asked a two-alternative forced-choice question to select their preferred morphing result, \wrt the following criteria: ($i$)~smoothness of the transitions, ($ii$)~consistency to the endpoints, and ($iii$)~visual plausibility of the intermediate frames, \ie naturalness. We collected $70$ user responses, covering a sample size of $700$ questions for each method. The results are reported in Fig.~\ref{fig:user_study_res}, where the error bars correspond to $95\%$ Wilson's confidence intervals~\citep{wilson1927probable}. 
These results support the quantitative results in Tab.~\ref{tab:main_results}. Additional details and the results are provided in App.~\ref{app:user_study}.

\begin{table*}[t]
    \centering
    \caption{\textbf{Quantitative comparison across the four evaluation datasets.}
    Lower is better for all shown metrics. MB: MorphBench, M4D: Morph4Data,
    AF: AFHQ subset, CA: CAHQ subset. DM: DiffMorpher, FM: FreeMorph,
    GM: GeoMorph, DNP-50: \oursfifty{}, DNP-150: \oursonefifty{}. Bold indicates the best value and underline indicates the second-best value. The last two rows report the runtime and peak GPU memory per pair on a single A100 GPU, which do not depend on the dataset (App.~\ref{app:runtime}).}
    \label{tab:main_results}
    \small
    \setlength{\tabcolsep}{5pt}
    \renewcommand{\arraystretch}{0.96}
    \begin{tabular}{l|l|ccccc|cc}
\hline
\multicolumn{1}{c|}{Dataset} & \multicolumn{1}{c|}{Metric} & SLERP & DM    & IMPUS & FM     & GM   & \multicolumn{1}{l}{DNP-50} & \multicolumn{1}{l}{DNP-150} \\ \hline
                             & FID$\downarrow$             & 64.1  & 58.2           & 60.1  & 64.6          & 56.2       & \textbf{52.2}                    & \sbu{52.3}                           \\
                             & LPIPS-PPL$\downarrow$       & 1.33  & 0.98           & 1.75  & 1.24          & 0.80       & \sbu{0.67}                        & \textbf{0.53}                       \\
\multicolumn{1}{c|}{MB}      & PDV$\downarrow$             & 0.056 & \sbu{0.015}     & 0.037 & 0.082         & 0.023      & 0.018                            & \textbf{0.014}                      \\
                             & DINO-PPL$\downarrow$        & 1.67  & 1.12           & 1.64  & 1.55          & 1.08       & \sbu{0.66}                        & \textbf{0.50}                        \\
                             & DreamSim-PPL$\downarrow$    & 0.59  & 0.33           & 0.48  & 0.57          & 0.30        & \sbu{0.29}                        & \textbf{0.25}                       \\ \hline
                             & FID$\downarrow$             & 112.8 & 119.8          & 104.3 & \textbf{93.1} & \sbu{93.9}  & 103.6                            & 103.4                               \\
                             & LPIPS-PPL$\downarrow$       & 2.37  & 1.80            & 3.22  & 1.71          & 1.45       & \sbu{1.33}                        & \textbf{1.05}                       \\
\multicolumn{1}{c|}{M4D}     & PDV$\downarrow$             & 0.087 & \textbf{0.025} & 0.041 & 0.111         & 0.037      & 0.039                            & \sbu{0.036}                          \\
                             & DINO-PPL$\downarrow$        & 3.24  & 2.62           & 3.40   & 2.21          & 2.12       & \sbu{1.48}                        & \textbf{1.12}                       \\
                             & DreamSim-PPL$\downarrow$    & 1.50   & 1.00            & 1.34  & 0.96          & \sbu{0.70}   & 0.77                             & \textbf{0.65}                       \\ \hline
                             & FID$\downarrow$             & 44.1  & 42.8           & 44.3  & 46.5          & 43.7       & \textbf{40.4}                    & \sbu{41.0}                             \\
                             & LPIPS-PPL$\downarrow$       & 1.45  & 1.10           & 1.80  & 1.48          & 1.00       & \sbu{0.62}                        & \textbf{0.51}                       \\
\multicolumn{1}{c|}{AF}      & PDV$\downarrow$             & 0.053 & \textbf{0.016} & 0.034 & 0.099         & \sbu{0.022} & 0.024                            & 0.024                               \\
                             & DINO-PPL$\downarrow$        & 1.39  & 0.95           & 1.37  & 1.38          & 0.95       & \sbu{0.48}                        & \textbf{0.37}                       \\
                             & DreamSim-PPL$\downarrow$    & 0.39  & 0.19           & 0.29  & 0.51          & 0.23       & \sbu{0.17}                        & \textbf{0.15}                       \\ \hline
                             & FID$\downarrow$             & 56.1  & 52.5           & 52.7  & 68.2          & 102.6      & \sbu{50.0}                          & \textbf{49.9}                       \\
                             & LPIPS-PPL$\downarrow$       & 0.96  & 0.74           & 1.17  & 1.24          & 1.10       & \sbu{0.50}                         & \textbf{0.40}                        \\
\multicolumn{1}{c|}{CA}      & PDV$\downarrow$             & 0.038 & \textbf{0.013} & 0.032 & 0.078         & 0.024      & \sbu{0.020}                        & \sbu{0.020}                           \\
                             & DINO-PPL$\downarrow$        & 1.03  & 0.80           & 1.09  & 1.35          & 1.55       & \sbu{0.42}                        & \textbf{0.32}                       \\
                             & DreamSim-PPL$\downarrow$    & 0.38  & 0.22           & 0.34  & 0.63          & 0.73       & \sbu{0.21}                        & \textbf{0.18}                       \\ \hline
\multicolumn{2}{c|}{Time / pair (min)} & -- & 4.5 & 17 & 0.75 & 2.5 & 20 & 45 \\
\multicolumn{2}{c|}{Peak memory (GB)} & -- & 8.9 & 35.5 & 5.3 & 8.3 & 35.9 & 35.9 \\ \hline
\end{tabular}
\vspace{-1em}
\end{table*}

\myparagraph{Metric transfer and direct decoded-frame optimization.}
\oursshort{} directly optimizes LPIPS-PPL, DINO-PPL, and an LPIPS-based PDV term, and we further assess whether these gains transfer beyond the optimized feature losses in two ways. First, Tab.~\ref{tab:main_results} shows that \oursshort{} also improves DreamSim-PPL, which is not used in the objective; App.~\ref{app:dreamsim-pdv} provides detailed DreamSim analysis, including the optimization trajectory and DreamSim-PDV. Second, we compare against direct decoded-frame optimization: optimizing $\boldsymbol{Y}$ directly with the same LPIPS/DINO/PDV objective drives the optimized losses even lower than \oursshort{}, but changes the visual sequence only weakly, transfers poorly to DreamSim-PPL, and substantially worsens FID. This suggests adversarial-like exploitation of the optimized feature losses rather than a meaningful improvement in morph quality. Full results and a qualitative example appear in App.~\ref{app:direct-y-optimization}. Together with the FID results, qualitative comparisons, and user study, these analyses indicate that \oursshort{} improves both the optimized objective and complementary measures of morph quality.

\myparagraph{Ablations.}
In App.~\ref{app:ablations}, we report ablations on the coarse-to-fine schedule, the contribution of individual loss terms, and the effect of the anchor-regularization weight.

\myparagraph{Runtime.}
\oursshort{} directly optimizes a decoded-sequence objective at test time, whereas prior methods typically improve smoothness indirectly through conditioning/model adaptation, inference-time dynamics, or prior-guided latent trajectories. This direct optimization enables the improved smoothness reported in Tab.~\ref{tab:main_results}, but also increases runtime because each iteration invokes the full diffusion-process map. To make this quality-compute tradeoff explicit, we evaluate \oursshort{} along the dense-stage optimization trajectory and compare it with competing methods at their measured runtimes (App.~\ref{app:runtime}, Fig.~\ref{fig:runtime_tradeoff_morphbench}).
Table~\ref{tab:main_results} reports runtime and peak memory. Memory remains bounded since the denoiser is run only forward. \oursfifty{} and IMPUS require similar time and memory, and \oursfifty{} is better on all metrics and datasets. FreeMorph, GeoMorph, and DiffMorpher are faster, but as single-shot methods they cannot trade additional compute for a smoother morph, whereas \oursshort{} improves gradually along the optimization, letting the user choose an operating point. We therefore target offline, high-quality morphing.

\myparagraph{FID on Morph4Data.}
On Morph4Data, \oursshort{} improves FID over SLERP, DiffMorpher, and IMPUS, while FreeMorph and GeoMorph attain lower FID. Many pairs in this dataset involve large semantic gaps between the endpoints, and we hypothesize that on such pairs a smoother path may pass through intermediate content that is further from both endpoint distributions.

\vspace{-4pt}
\subsection{Preservation of the diffusion-prior geometry}
\vspace{-4pt}
\label{sec:prior_geometry}

As discussed in Sec.~\ref{sec:method}, \oursshort{} can be viewed as a controlled refinement of a prior-aligned reference path. We therefore examine whether the optimized noise latents preserve the diffusion model's native prior geometry: they should remain close to the Gaussian noise distribution and to the geometry of the initial SLERP paths, rather than freely drifting in latent space.

\begin{figure}[t]
    \centering
    \begin{minipage}{\textwidth}
        \centering
        \begin{minipage}[t]{0.58\textwidth}
            \vspace{0pt}
            \centering
            \captionof{table}{\textbf{Gaussianity via random 1D projections.}
            AD is the mean Anderson--Darling statistic; DP and SW are mean $p$-values. Percent columns are projection pass rates under AD$<0.752$ and DP/SW $p>0.05$. SD~2.1 is reported in~\citet{tasker2026universal}; the remaining rows are computed on AFHQ.}
            \label{tab:gaussianity}
            \vspace{2pt}
            \scriptsize
            \setlength{\tabcolsep}{2.2pt}
            \renewcommand{\arraystretch}{1.05}
            \resizebox{\linewidth}{!}{%
            \begin{tabular}{lcccccc}
                \toprule
                Path & AD$\downarrow$ & AD\%$\uparrow$ & DP$\uparrow$ & DP\%$\uparrow$ & SW$\uparrow$ & SW\%$\uparrow$ \\
                \midrule
                SD~2.1 & 0.381 & 95.80 & 0.496 & 94.76 & 0.497 & 94.96 \\
                SLERP & 0.378 & 95.38 & 0.509 & 94.16 & 0.499 & 94.95 \\
                \oursshort{} & 0.379 & 95.31 & 0.507 & 94.22 & 0.497 & 94.90 \\
                \bottomrule
            \end{tabular}%
            }
        \end{minipage}
        \hfill
        \begin{minipage}[t]{0.38\textwidth}
            \vspace{0pt}
            \centering
            \includegraphics[width=\linewidth]{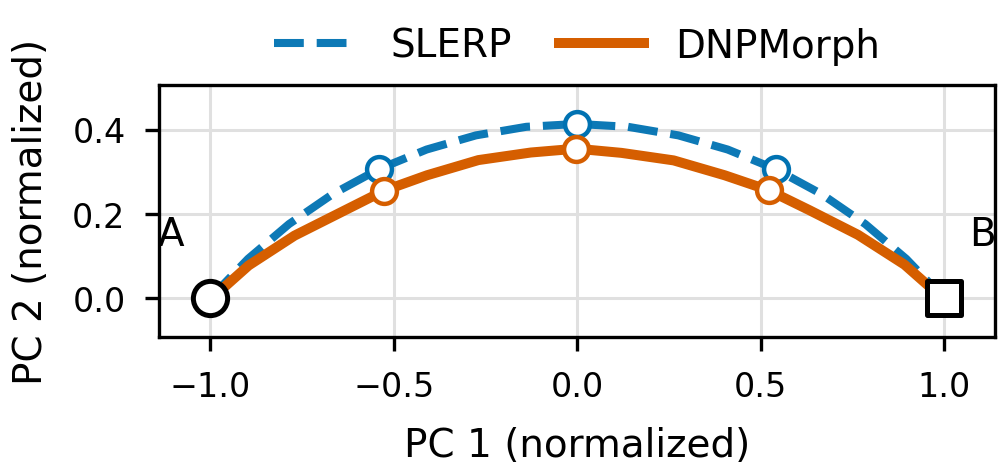}
            \vspace{-15pt}
            \captionof{figure}{\textbf{Mean latent-path geometry.}
            Projected mean paths in the pair-specific SLERP PCA plane over 50 AFHQ pairs.}
            \label{fig:slerp_pca_geometry}
        \end{minipage}
    \end{minipage}
    \vspace{-1em}
\end{figure}

We first validate prior preservation by testing Gaussianity of the optimized noise latents. On the AFHQ subset, we follow the random-projection protocol of~\citet{tasker2026universal}. For each path type, we randomly select one interior noise latent from each of the 50 AFHQ pairs, yielding 50 high-dimensional latent samples. For each of 5{,}000 random one-dimensional directions, we project these samples to 50 scalar values and run Anderson--Darling (AD)~\citep{anderson1954test}, D'Agostino--Pearson (DP)~\citep{d1973tests}, and Shapiro--Wilk (SW)~\citep{shapiro1965analysis} normality tests on the resulting 1D sample. Table~\ref{tab:gaussianity} reports the mean AD statistic, the mean DP/SW $p$-values across projections, and the projection pass rates using AD$<0.752$, the $5\%$ AD critical threshold used by~\citet{tasker2026universal}, and DP/SW with $p>0.05$. Under the null hypothesis of Gaussian projected samples, calibrated DP/SW $p$-values are approximately uniform on $[0,1]$, so their mean is expected to be near $0.5$ and the pass rate for $p>0.05$ near $95\%$. The first row reports the SD~2.1 reference values from~\citet{tasker2026universal}; the remaining rows are computed on our AFHQ latent paths. The SLERP and optimized latents obtain nearly identical Gaussianity statistics, indicating that the optimization largely preserves the Gaussian noise geometry.

We also test whether the optimized paths preserve the geometry of the initial noise-SLERP arcs. For each AFHQ pair, using the same 17-frame paths as in our evaluation protocol, we fit a two-dimensional PCA basis to the original SLERP noise-latent path and project the optimized path onto the same two directions. Averaged over the 50 AFHQ pairs, these two SLERP directions explain $75.2\% \pm 2.0\%$ of the optimized-path variance (mean $\pm$ standard deviation across pairs). Fig.~\ref{fig:slerp_pca_geometry} visualizes the corresponding mean projection: for visualization only, each pair is centered at the SLERP midpoint and rescaled by the projected endpoint distance before averaging. The optimized trajectory follows the same arc-shaped geometry as the original SLERP path, supporting the view that the optimization behaves as a refinement of the prior path rather than a free drift in latent space.

\vspace{-4pt}
\subsection{Limitations}
\vspace{-4pt}
\label{sec:main-limitations}
As with existing diffusion-morphing methods, endpoint pairs with large semantic, structural, or viewpoint changes can remain challenging, since local smoothness alone may not resolve all correspondence ambiguities. In particular, the adjacent-frame smoothness objective does not explicitly enforce long-range correspondence or physically plausible motion.
Adjacent-frame LPIPS and DINO distances measure how much the image changes between frames, but not how it changes, so a gradual rotation and a quick cross-fade between two poses may incur similar costs. Moreover, \oursshort{} refines the SLERP path locally, whereas a physically plausible pose change often lies far from it. Since $\mathcal S$ is modular, a flow-based warp-consistency term~\citep{teed2020raft} or a depth-aware term can be added without changing the optimizer, a promising extension.
\oursshort{} improves path quality by directly optimizing the decoded sequence, which naturally requires more computation than methods that construct or guide the path without iterative sequence-level optimization. This gives a controllable quality-compute tradeoff: the  runtime analysis in App.~\ref{app:runtime} compares \oursshort{} optimization trajectory with the competing methods at their measured runtimes, showing that additional iterations improve smoothness but increase runtime.
\oursshort{} is therefore intended for offline, high-quality morph generation; ways to reduce its cost are discussed in App.~\ref{app:runtime}.
Appendix~\ref{app:limitations} provides additional failure cases.

\vspace{-5pt}
\section{Conclusion}
\vspace{-5pt}
\label{sec:conclusions}
We presented \oursshort{}, a diffusion-morphing method that directly optimizes noise-path latents for decoded-sequence smoothness. \oursshort{} optimizes a sequence-level objective through a fixed diffusion model, keeping the morph tied to the generative prior rather than treating decoded frames as free variables. A surrogate update makes this practical by omitting backpropagation through the denoising-chain map while retaining gradients through the decoder and decoded-path objective. Starting from a noise SLERP path, \oursshort{} refines the morph with a two-stage coarse-to-fine schedule. Empirically, it produces smoother and more consistent transitions than competing methods, while the optimized latents remain close to the diffusion-prior geometry.
In terms of broader impact, \oursshort{} offers a framework for advancing generative modeling, yet these advancements require continued vigilance toward the ethical risks inherent in media synthesis and manipulation.

\subsection*{AI use statement}
In this work, we used generative AI tools only for minor text polishing to improve readability, to modify software code, and to validate theoretical proofs.
We have not used generative AI tools to generate synthetic data sets, help develop theoretical models or conceptual frameworks, formulate mathematical claims, provide critical ingredients for proving mathematical claims, assist in the writing of proofs, propose or refine hypotheses, design or provide feedback on research methodology or experiments, implement methods from scratch, assist with translation, clean and reformat dataset, support qualitative and thematic data analysis, and interpret results.
We have reviewed all AI-assisted work. We take responsibility for the final content of this work, including text, claims or artifacts produced with the aid of generative AI.

\subsection*{Reproducibility statement}
Our results can be fully reproduced by implementing the method as described in Sec.~\ref{sec:method}, and summarized in App.~\ref{ap:alg}, with the hyperparameters as provided in App.~\ref{app:impl-details}. Code is available on the project \href{https://orronai.github.io/DNPMorph/}{webpage}.

\subsection*{Acknowledgments}
This research was supported by the Israel Science Foundation (grant no. 2318/22) and by the Joseph and Sadie Danciger Chair in Engineering.
The Miriam and Aaron Gutwirth Memorial Fellowship supported the research of OR.

\bibliography{iclr2027_conference}
\bibliographystyle{iclr2027_conference}

\newpage
\onecolumn
\beginsupplement
\appendix
\mySuppTitle
\section{Theoretical extensions and proofs}
\label{sec:all_proofs}
\subsection{Path drift bound}
\begin{proposition}[Local bounded drift]
    \label{prop:local_bounded_drift}
    Let $\boldsymbol{Z}_q^\star$ be a stationary point, and let $U$ be a neighborhood of $\boldsymbol{Z}_q^\star$. Suppose there exist constants $\kappa,\delta>0$ such that $\|\boldsymbol{Z}-\boldsymbol{Z}_q^\star\|_2 \le \kappa\|\nabla\Psi(\boldsymbol{Z})\|_2$ and $\|\nabla\Psi(\boldsymbol{Z})\|_2 \le \delta\|q(\boldsymbol{Z})\|_2$ for all $\boldsymbol{Z}\in U$. Then any initialization $\boldsymbol{Z}^{0}\in U$ satisfies
    \[
        \|\boldsymbol{Z}^{0}-\boldsymbol{Z}_q^\star\|_2
        \le
        \kappa \delta \|q(\boldsymbol{Z}^{0})\|_2.
    \]
\end{proposition}

\subsection{Proof of Corollary~\ref{thm:mixed_order_descent}}
\begin{proof}
By $L_{\Psi}$-smoothness of $\Psi$,
\begin{equation}
    \Psi(\boldsymbol{Z}^{k+1})
    \le
    \Psi(\boldsymbol{Z}^k)
    +
    \langle \nabla \Psi(\boldsymbol{Z}^k),\, \boldsymbol{Z}^{k+1} - \boldsymbol{Z}^k \rangle
    +
    \frac{L_{\Psi}}{2}\|\boldsymbol{Z}^{k+1} - \boldsymbol{Z}^k\|_2^2.
\end{equation}
Using $\boldsymbol{Z}^{k+1} - \boldsymbol{Z}^k = -\eta q(\boldsymbol{Z}^k)$ gives
\begin{equation}
    \Psi(\boldsymbol{Z}^{k+1})
    \le
    \Psi(\boldsymbol{Z}^k)
    -
    \eta \langle \nabla \Psi(\boldsymbol{Z}^k),\, q(\boldsymbol{Z}^k) \rangle
    +
    \frac{L_{\Psi}}{2}\eta^2\|q(\boldsymbol{Z}^k)\|_2^2.
\end{equation}
Using the alignment assumption~\eqref{eq:acute_alignment}, \ie
\[
    \langle \nabla \Psi(\boldsymbol{Z}),\, q(\boldsymbol{Z}) \rangle
    \ge
    \gamma \|q(\boldsymbol{Z})\|_2^2,
\]
we obtain
\begin{equation}
    \Psi(\boldsymbol{Z}^{k+1})
    \le
    \Psi(\boldsymbol{Z}^k)
    -
    \Bigl(\gamma\eta-\frac{L_{\Psi}}{2}\eta^2\Bigr)\|q(\boldsymbol{Z}^k)\|_2^2.
\end{equation}

Since $0 < \eta < 2\gamma/L_{\Psi}$, the coefficient in parentheses is strictly positive, which proves the claim in~\eqref{eq:loss_monotonicity}. Consequently, the sequence $\{\Psi(\boldsymbol{Z}^k)\}_{k\ge0}$ is monotonically non-increasing. Since $\Psi$ is bounded below by zero, summing~\eqref{eq:loss_monotonicity} over $k$ gives $\sum_{k=0}^{\infty}\|q(\boldsymbol{Z}^k)\|_2^2 < \infty$, and therefore $q(\boldsymbol{Z}^k)\to 0$. If the gradient-comparison condition~\eqref{eq:grad_surrogate_compare} also holds, then $\|\nabla\Psi(\boldsymbol{Z}^k)\|_2 \le \delta\|q(\boldsymbol{Z}^k)\|_2 \to 0$, completing the proof.

\end{proof}

\subsection{Proof of Proposition~\ref{prop:local_bounded_drift}}
\begin{proof}
Since $\boldsymbol{Z}^0 \in U$, the local error bound $\|\boldsymbol{Z} - \boldsymbol{Z}_q^\star\|_2 \le \kappa \|\nabla \Psi(\boldsymbol{Z})\|_2$ gives
\begin{equation}
    \|\boldsymbol{Z}^0 - \boldsymbol{Z}_q^\star\|_2 \le \kappa \|\nabla \Psi(\boldsymbol{Z}^0)\|_2.
\end{equation}
Using the gradient-comparison assumption~\eqref{eq:grad_surrogate_compare}, \ie $\|\nabla \Psi(\boldsymbol{Z})\|_2 \le \delta \|q(\boldsymbol{Z})\|_2$ at $\boldsymbol{Z}^0$ yields
\begin{equation}
    \|\nabla \Psi(\boldsymbol{Z}^0)\|_2 \le \delta \|q(\boldsymbol{Z}^0)\|_2.
\end{equation}
Combining the two inequalities proves the result.
\end{proof}

\newpage
\section{Empirical diagnostics for the assumptions of Corollary~\ref{thm:mixed_order_descent} (with \texorpdfstring{$\lambda = 0$}{lambda = 0})}
\label{ap:assumptions_validation}
The verification at the reported configuration ($T=50$) appears in Sec.~\ref{sec:method} (Tab.~\ref{tab:gamma_T50}). This appendix details the protocol and reports the earlier diagnostics at $T=10$.

Due to the significant memory overhead of backpropagating through $T=50$ denoising timesteps, we probe the assumptions of Cor.~\ref{thm:mixed_order_descent} with $\lambda = 0$ in a reduced setting with $T=10$ timesteps, where exact full-gradient computation is still feasible. Memory usage is further reduced using gradient checkpointing and slicing for both attention and the VAE. These diagnostics do not prove that the assumptions hold throughout the full $T=50$ experimental setting. However, the $T=10$ case still differentiates through a nontrivial multi-step denoising chain, and the $T=50$ sampler uses the same denoising family with a finer discretization. We therefore view this experiment as a tractable diagnostic of whether the surrogate direction can remain aligned with the true gradient when full gradients can be computed explicitly.

We use randomly sampled Gaussian noise paths and random prompt pairs rather than optimized trajectories, since this probes a broader portion of the model's native prior space rather than only trajectories selected by the method.

We first probe the smoothness condition~\eqref{eq:l_smoothness_def}. We conduct a diagnostic experiment similar to \citet{ronai2025flowopt}, but with each $\boldsymbol{Z}$ containing $N=5$ random latent samples.
Specifically, we drew many pairs of samples $\boldsymbol{Z}_1, \boldsymbol{Z}_2$, as we detail next. We generated $2000$ nonidentical text prompts using ChatGPT-4~\citep{achiam2023gpt}, drew $5$ white Gaussian noise samples for both $\boldsymbol{Z}_1$ and $\boldsymbol{\varepsilon}$ for each of the $2$ randomly chosen text prompts, and defined $\boldsymbol{Z}_2$ as
\begin{equation}
    \boldsymbol{Z}_2 = \sqrt{\alpha} \boldsymbol{Z}_1 + \sqrt{1 - \alpha} \boldsymbol{\varepsilon},
\end{equation}
for various $\alpha$ values, so that both $\boldsymbol{Z}_1$ and $\boldsymbol{Z}_2$ are distributed as $\mathcal{N}(\boldsymbol{0}, \boldsymbol{I})$ (an isotropic Gaussian).
The text embeddings of each $\boldsymbol{Z}$ follow~\eqref{eq:text_interp}.

By substituting $\boldsymbol{Z}_2$ into the left-hand side of $L_{\Psi_0}$-smoothness assumption~\eqref{eq:l_smoothness_def} we obtain, for each $\alpha$ value
\begin{equation}
    \max_{\boldsymbol{Z}_1, \boldsymbol{\varepsilon}}{\frac{\| \nabla \Psi_0(\boldsymbol{Z}_1) - \nabla \Psi_0(\sqrt{\alpha} \boldsymbol{Z}_1 + \sqrt{1 - \alpha} \boldsymbol{\varepsilon}) \|_2}{\| (1 - \sqrt{\alpha}) \boldsymbol{Z}_1 - \sqrt{1 - \alpha} \boldsymbol{\varepsilon} \|_2}}.
\label{eq:max_assumption_alpha}
\end{equation}

\begin{figure}[htbp]
\centering
    \includegraphics[width=.45\textwidth]{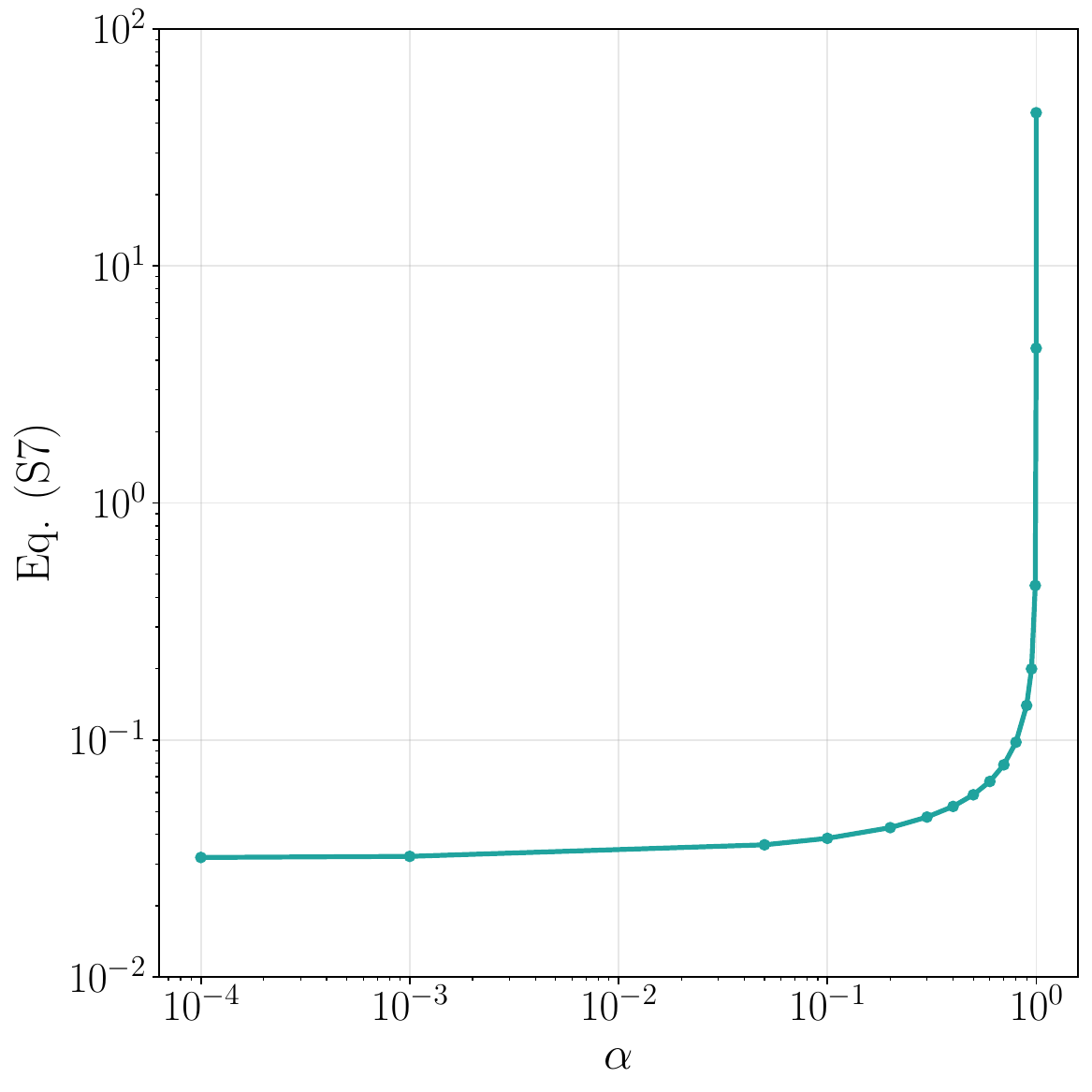}
    \caption{\textbf{Diagnostic for the smoothness condition \eqref{eq:l_smoothness_def} in Corollary~\ref{thm:mixed_order_descent}.} The maximum obtained over $2000 \times 5$ noise realizations for each $\boldsymbol{Z}_1, \boldsymbol{\varepsilon}$ in~\eqref{eq:max_assumption_alpha}, achieved for various $\alpha$ values. Both x- and y-axes are plotted on a logarithmic scale.}
\label{fig:assumptions_theorem}
\end{figure}

As illustrated in Fig.~\ref{fig:assumptions_theorem}, the obtained maximum in~\eqref{eq:max_assumption_alpha} remains finite over the sampled points, providing empirical evidence consistent with the smoothness condition in this reduced setting.
Note that both axes in Fig.~\ref{fig:assumptions_theorem} are plotted on logarithmic scales.

We next probe the alignment condition~\eqref{eq:acute_alignment} and the gradient-comparison condition~\eqref{eq:grad_surrogate_compare}. For this part, we use the same experimental setup as above, but evaluate the ratios on single sampled latents $\boldsymbol{Z}$, \ie $\boldsymbol{Z}=\boldsymbol{Z}_1$. For the alignment condition~\eqref{eq:acute_alignment}, we estimate the empirical lower bound
\begin{equation}
    \gamma = \min_{\boldsymbol{Z}} \frac{\langle \nabla \Psi_0(\boldsymbol{Z}), q_0(\boldsymbol{Z}) \rangle}{\| q_0(\boldsymbol{Z}) \|_2^2}\;,\quad\forall \boldsymbol{Z}.
\label{eq:min_assumption_acute_alignment}
\end{equation}
The minimum obtained value is $\gamma = 0.1236$, giving a positive empirical lower bound in this diagnostic.
Additionally, for the gradient-comparison condition~\eqref{eq:grad_surrogate_compare}, we calculated the upper bound, \ie
\begin{equation}
    \delta = \max_{\boldsymbol{Z}} \frac{\| \nabla \Psi_0(\boldsymbol{Z}) \|_2}{\| q_0(\boldsymbol{Z}) \|_2}\;,\quad\forall \boldsymbol{Z}.
\label{eq:max_assumption_grad_norm}
\end{equation}
The maximum obtained value is $\delta = 107.6272$, giving a finite empirical upper bound in this diagnostic.

Overall, these finite-sample diagnostics provide empirical evidence consistent with the smoothness condition~\eqref{eq:l_smoothness_def}, the alignment condition~\eqref{eq:acute_alignment}, and the gradient-comparison condition~\eqref{eq:grad_surrogate_compare} of Cor.~\ref{thm:mixed_order_descent} in the reduced $T=10$ setting.

\FloatBarrier
\newpage

\section{Additional experimental details}
\label{app:exp-details}

\subsection{Instantiated path objective}
\label{app:instantiated-objective}

In the experiments, we instantiate the generic path-quality functional $\mathcal{S}$ with three terms defined on decoded-frame pairs. We use $\mathcal{G}_1$ along with the endpoints in the sparse stage and all the frames in the dense stage, as defined in Sec.~\ref{sec:method}. For each pair $(i,j)$ in the relevant pair set, we compute the LPIPS distance
\begin{equation}
    d^{\mathrm{L}}_{ij}
    =
    \operatorname{LPIPS}(\boldsymbol{y}_i,\boldsymbol{y}_j)
\end{equation}
and a DINO distance $d^{\mathrm{D}}_{ij}$. Following DINO-based perceptual similarity measures, our DINO path length measures semantic smoothness through distances between DINOv2~\citep{oquab2024dinov} features of adjacent frames~\citep{ma2026pixelgen}. Following PixelGen~\citep{ma2026pixelgen}, the DINO distance uses patch-token features $\phi(\cdot)\in\mathbb{R}^{P\times C}$, excluding the CLS token, and is defined by
\begin{equation}
    d^{\mathrm{D}}_{ij}
    =
    \frac{1}{P}\sum_{p=1}^{P}
    \Bigl(
    1-\langle
    \bar{\phi}_p(\boldsymbol{y}_i),
    \bar{\phi}_p(\boldsymbol{y}_j)
    \rangle
    \Bigr),
\end{equation}
where $\bar{\phi}_p(\boldsymbol{y}_i)=\phi_p(\boldsymbol{y}_i)/\|\phi_p(\boldsymbol{y}_i)\|_2$.

We define an ordered sorted set of consecutive pairs as $\mathcal{P}$. For the first stage, $\mathcal{P}_1$ is defined as the consecutive ordered pairs of $\mathcal{G}_1 \cup \{ 0, N-1 \}$. For the second stage, $\mathcal{P}_2$ is defined similarly, but for all frames.

For a pair set $\mathcal{P}\in\{\mathcal{P}_1,\mathcal{P}_2\}$, we define the LPIPS and DINO path-length terms as
\begin{equation}
    \mathcal{L}_{\mathrm{LPIPS}}(\mathcal{P})
    =
    \frac{1}{|\mathcal{P}|}
    \sum_{(i,j)\in\mathcal{P}}
    d^{\mathrm{L}}_{ij},
\end{equation}
\begin{equation}
    \mathcal{L}_{\mathrm{DINO}}(\mathcal{P})
    =
    \frac{1}{|\mathcal{P}|}
    \sum_{(i,j)\in\mathcal{P}}
    d^{\mathrm{D}}_{ij}.
\end{equation}
To encourage uniform transition speed, we also penalize the variance of adjacent LPIPS distances:
\begin{equation}
    \mathcal{L}_{\mathrm{PDV}}(\mathcal{P})
    =
    \frac{1}{|\mathcal{P}|}
    \sum_{(i,j)\in\mathcal{P}}
    \bigl(d^{\mathrm{L}}_{ij}-\mu_{\mathcal{P}}\bigr)^2,
    \qquad
    \mu_{\mathcal{P}}
    =
    \frac{1}{|\mathcal{P}|}
    \sum_{(i,j)\in\mathcal{P}}
    d^{\mathrm{L}}_{ij}.
\end{equation}
This variance penalty is used during optimization; reported PDV values use the standard-deviation convention defined in Sec.~\ref{sec:experiments}.

These terms are combined into the stage objective~\eqref{eq:stage_loss} of Sec.~\ref{sec:method}, with $(\lambda_{\mathrm{LPIPS}},\lambda_{\mathrm{DINO}},\lambda_{\mathrm{PDV}})=(0.5,0.5,3)$ in all experiments.

\subsection{Implementation details}
\label{app:impl-details}
All experiments use SD~2.1-base with DDIM inversion and denoising using 50 steps. Images are processed at $512\times512$ resolution, and all morph sequences contain $N = 17$ frames.
The initial path is constructed by SLERP between the inverted endpoint noises at full noise level. For two vectors $\boldsymbol{a},\boldsymbol{b}$ and interpolation parameter $\tau\in[0,1]$, we use
\begin{equation}
    \operatorname{SLERP}(\boldsymbol{a},\boldsymbol{b};\tau)
    =
    \frac{\sin((1-\tau)\omega)}{\sin\omega}\,\boldsymbol{a}
    +
    \frac{\sin(\tau\omega)}{\sin\omega}\,\boldsymbol{b},
    \qquad
    \omega
    =
    \arccos\!\left(
    \frac{\langle \boldsymbol{a},\boldsymbol{b}\rangle}
         {\|\boldsymbol{a}\|_2\,\|\boldsymbol{b}\|_2}
    \right),
\label{eq:slerp_def}
\end{equation}
where for the $i$th frame we define $\tau_i$ as the normalized position of the $i$th frame for a morph with $N$ frames, \ie $\tau_i = \frac{i}{N-1}$.
We apply~\eqref{eq:slerp_def} to construct the initial interior latent path between the fixed endpoint noises. In the main configuration, we optimize the latent path using LPIPS-PPL, DINO-PPL, and PDV with weights $(0.5,0.5,3)$. As defined in Sec.~\ref{sec:experiments}, \oursonefifty{} is the main setting and \oursfifty{} is the shorter compute-budget setting. LPIPS uses the AlexNet backbone, while DINO-PPL uses \texttt{facebook/dinov2-base} at input resolution $224$.

For efficiency, we use batching at several stages of the optimization pipeline. In the reported experiments, we batch all 15 intermediate frames together when applying the diffusion model, so each denoising step is evaluated in parallel across the full set of optimized frames. We additionally use a batch size of 4 for the decoder, LPIPS, and DINO computations. Under the black-box stop-gradient approximation, we do not backpropagate through the diffusion model, so its evaluations are cheaper and can be batched more aggressively, whereas the decoder and the LPIPS/DINO networks remain in the backward pass and are therefore more memory-intensive. Overall, this batching strategy speeds up test-time optimization by evaluating multiple frames or adjacent-frame pairs together whenever memory allows, while leaving the optimization procedure itself unchanged.

For text conditioning, we perform textual inversion~\citep{gal2023an} independently for the two endpoint images. Specifically, for each endpoint prompt, we optimize the corresponding CLIP text embedding for $500$ steps using AdamW with learning rate $0.005$, yielding endpoint conditioning vectors $c_0$ and $c_{N-1}$. For the intermediate frames, we linearly interpolate these conditioning vectors:
\begin{equation}
    c_i = (1-\tau_i)c_0 + \tau_i c_{N-1},
    \qquad i=0,\dots,N-1.
    \label{eq:text_interp}
\end{equation}

We use an initial learning rate of $100.0$ for both optimization stages. For the reported 17-frame setting, we use the sparse and dense optimization sets defined in Sec.~\ref{sec:method}: $\mathcal G_1=\{4,8,12\}$ and $\mathcal G_2=\{1,\ldots,15\}$. The sparse stage optimizes $\{\boldsymbol z_i\}_{i\in\mathcal G_1}$ for $100$ steps and evaluates the objective on $\mathcal P_1=\{(0,4),(4,8),(8,12),(12,16)\}$. We then densify the path by segment-wise SLERP within the optimized coarse segments. In the dense stage, we jointly optimize $\{\boldsymbol z_i\}_{i\in\mathcal G_2}$ for $150$ steps in the main \oursonefifty{} setting and for $50$ steps in the shorter \oursfifty{} setting, with the objective evaluated on $\mathcal P_2=\{(i,i+1)\}_{i=0}^{15}$. For both stages, we use the same reduce-on-plateau rule: if the total weighted stage objective does not improve for $12$ consecutive iterations, we restore the latent residuals to the best state found so far, and multiply the learning rate by $0.1$. We allow at most one such decay, so the learning rate can decrease from $100.0$ to $10.0$.

\subsection{Dataset and prompt construction}
\label{app:data-prompts}
MorphBench and Morph4Data are used as provided datasets, while AFHQ and CAHQ are custom evaluation subsets that we construct for this work.

\myparagraph{MorphBench and Morph4Data.}
For MorphBench and Morph4Data, prompts are generated automatically with LLaVA. Concretely, we use \texttt{llava-hf/llava-1.5-7b-hf} to produce one short caption per image.

\myparagraph{AFHQ and CAHQ.}
In constructing the AFHQ and CAHQ subsets, we follow the same subset-construction procedure used in prior work on curated morphing evaluations~\citep{saito2025tangential}. The datasets are built by randomly sampling candidate image pairs and accepting only pairs whose LPIPS distance falls below a dataset-specific threshold, while enforcing that each source image appears in at most one accepted pair. We construct 50 accepted pairs for AFHQ and 50 accepted pairs for CAHQ, using LPIPS on images resized to $512\times512$, with thresholds $0.7$ and $0.6$, respectively. Prompts for these two datasets are not generated by LLaVA; instead, they are assigned deterministically from the filename prefixes, \eg \texttt{cat\_*} $\mapsto$ ``a photo of a cat'' and \texttt{female\_*} $\mapsto$ ``a photo of a woman''.

\subsection{Ablation studies}
\label{app:ablations}

We report three ablation groups on MorphBench. First, under the shorter \oursfifty{} compute budget, we evaluate the contribution of the coarse-to-fine schedule by replacing it with a single-stage variant that optimizes all non-endpoint frames jointly from the start; we denote this variant as \emph{Single-stage}. Second, we evaluate the contribution of each loss term by zeroing one of the three weights in~\eqref{eq:stage_loss}. Third, we examine the anchor regularizer in~\eqref{eq:exact_objective} by varying $\lambda$.

\myparagraph{Coarse-to-fine ablation.}
Table~\ref{tab:ablation_hierarchy} compares the full model to the single-stage variant. Removing the coarse-to-fine schedule degrades LPIPS-PPL, DINO-PPL, and especially FID, while leaving PDV unchanged. This indicates that the coarse-to-fine schedule mainly improves path quality and endpoint consistency, rather than merely enforcing uniform step sizes.

\begin{table}[t]
    \centering
    \caption{\textbf{Coarse-to-fine ablation on MorphBench.} Lower is better for all metrics.}
    \label{tab:ablation_hierarchy}
    \small
    \begin{tabular}{lcccc}
        \toprule
        Variant & LPIPS-PPL $\downarrow$ & DINO-PPL $\downarrow$ & PDV $\downarrow$ & FID $\downarrow$ \\
        \midrule
        Single-stage & 0.73 & 0.73 & 0.018 & 61.2 \\
        Full model        & 0.67 & 0.66 & 0.018 & 52.2 \\
        \bottomrule
    \end{tabular}
\end{table}

\myparagraph{Loss-term ablations.}
Table~\ref{tab:ablation_loss_terms} studies the effect of removing each loss term. Removing DINO-PPL yields the best LPIPS-PPL, but worsens DINO-PPL and slightly degrades FID, suggesting that LPIPS alone already encourages some semantic smoothness, while the explicit DINO term is needed for the strongest semantic consistency. Removing LPIPS-PPL substantially degrades LPIPS-PPL and also worsens DINO-PPL and FID, indicating that LPIPS is a central component of the objective. Removing PDV leaves LPIPS-PPL and DINO-PPL unchanged but increases PDV from 0.01 to 0.03, confirming that this term mainly enforces transition uniformity; at the same time, it slightly improves FID, likely because without the uniformity constraint the optimization can shorten the path by pulling intermediate frames closer to the endpoints. 

Figure~\ref{fig:ablation_qual_chair03} provides a qualitative comparison of the ablation variants on a representative MorphBench pair.

\begin{table}[t]
    \centering
    \caption{\textbf{Loss-term ablations on MorphBench.} Lower is better for all metrics.}
    \label{tab:ablation_loss_terms}
    \small
    \begin{tabular}{lcccc}
        \toprule
        Variant & LPIPS-PPL $\downarrow$ & DINO-PPL $\downarrow$ & PDV $\downarrow$ & FID $\downarrow$ \\
        \midrule
        Without DINO-PPL  & 0.54 & 1.03 & 0.017 & 53.3 \\
        Without LPIPS-PPL & 1.40 & 0.73 & 0.018 & 57.4 \\
        Without PDV       & 0.66 & 0.66 & 0.028 & 49.1 \\
        Full model        & 0.67 & 0.66 & 0.018 & 52.2 \\
        \bottomrule
    \end{tabular}
\end{table}

\newcommand{\ablationFigPair}{chair03}

\newlength{\abimgw}
\newlength{\ablabelw}
\newlength{\ablabelsep}
\newlength{\abendptsep}
\newlength{\abrowsep}
\setlength{\abimgw}{1.42cm}
\setlength{\ablabelw}{2.2cm}
\setlength{\ablabelsep}{6pt}
\setlength{\abendptsep}{6pt}
\setlength{\abrowsep}{2pt}

\newcommand{\ablationblock}[2]{%
    \adjustbox{valign=c}{\makebox[\ablabelw][r]{\raisebox{.25\height}{#1}}} &
    \adjustbox{valign=c}{\includegraphics[width=\abimgw]{figs/ablations_jpeg_only_q85/\ablationFigPair/#2/frame_000.jpg}} &
    \adjustbox{valign=c}{\includegraphics[width=\abimgw]{figs/ablations_jpeg_only_q85/\ablationFigPair/#2/frame_002.jpg}} &
    \adjustbox{valign=c}{\includegraphics[width=\abimgw]{figs/ablations_jpeg_only_q85/\ablationFigPair/#2/frame_004.jpg}} &
    \adjustbox{valign=c}{\includegraphics[width=\abimgw]{figs/ablations_jpeg_only_q85/\ablationFigPair/#2/frame_006.jpg}} &
    \adjustbox{valign=c}{\includegraphics[width=\abimgw]{figs/ablations_jpeg_only_q85/\ablationFigPair/#2/frame_008.jpg}} &
    \adjustbox{valign=c}{\includegraphics[width=\abimgw]{figs/ablations_jpeg_only_q85/\ablationFigPair/#2/frame_010.jpg}} &
    \adjustbox{valign=c}{\includegraphics[width=\abimgw]{figs/ablations_jpeg_only_q85/\ablationFigPair/#2/frame_012.jpg}} &
    \adjustbox{valign=c}{\includegraphics[width=\abimgw]{figs/ablations_jpeg_only_q85/\ablationFigPair/#2/frame_014.jpg}} &
    \adjustbox{valign=c}{\includegraphics[width=\abimgw]{figs/ablations_jpeg_only_q85/\ablationFigPair/#2/frame_016.jpg}}
}

\begin{figure*}[t]
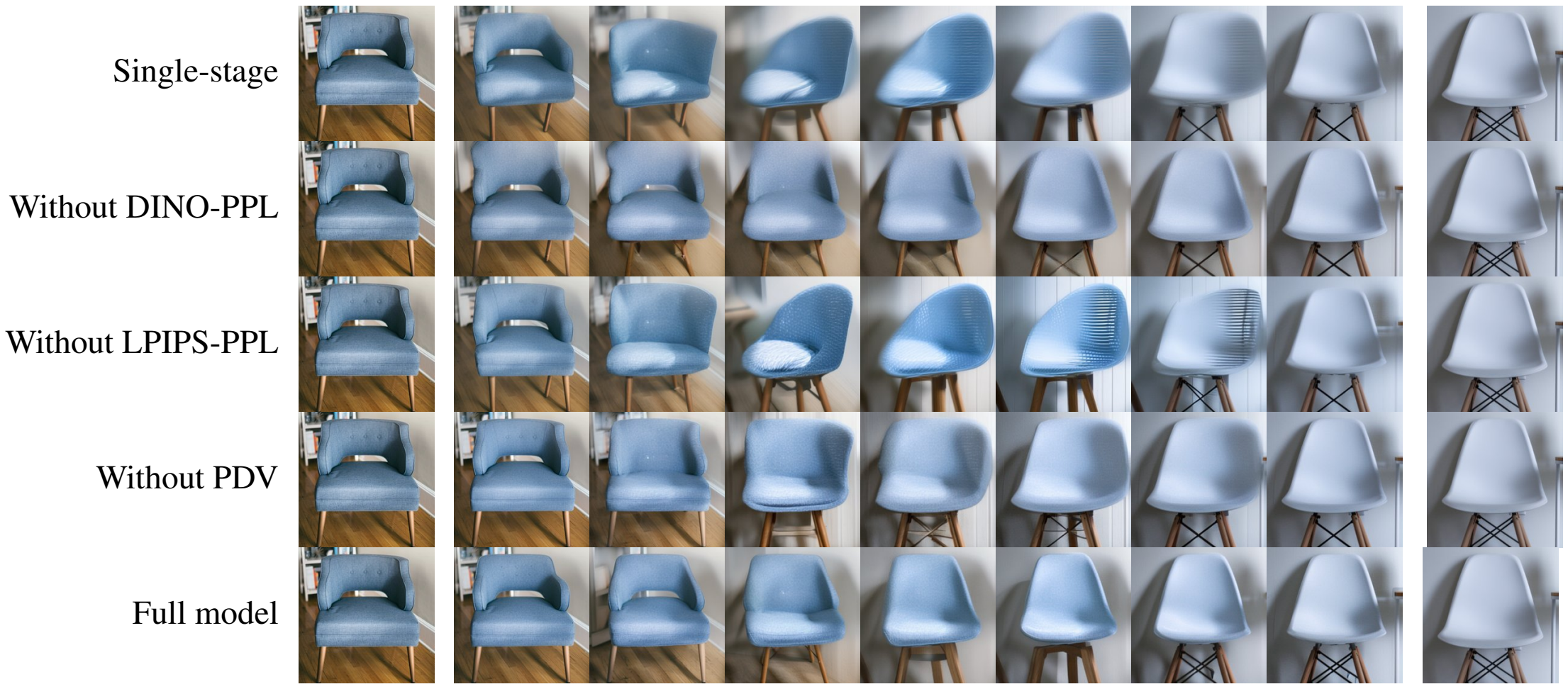

    \centering
    \resizebox{\textwidth}{!}{%
    \begin{tabular}{
        @{}c@{\hspace{\ablabelsep}}
        c@{\hspace{\abendptsep}}
        c@{}c@{}c@{}c@{}c@{}c@{}c@{\hspace{\abendptsep}}
        c@{}@{}
    }

        \ablationblock{Single-stage}{single_stage}
        \\[\abrowsep]

        \ablationblock{Without DINO-PPL}{wo_dino}
        \\[\abrowsep]

        \ablationblock{Without LPIPS-PPL}{wo_lpips}
        \\[\abrowsep]

        \ablationblock{Without PDV}{wo_pdv}
        \\[\abrowsep]

        \ablationblock{Full model}{full}

    \end{tabular}%
    }
    \caption{\textbf{Qualitative ablation comparison on a representative MorphBench pair.} We show the effect of using a single-stage optimization and of removing each loss term, compared with the full model.}
    \label{fig:ablation_qual_chair03}
\end{figure*}

\myparagraph{Anchor-regularization weight.}
The objective in~\eqref{eq:exact_objective} includes an optional anchor regularizer that biases the noise path toward the SLERP initialization. We evaluate $\lambda\in\{10^{-2},10^{-3},10^{-4}\}$ on MorphBench using the low-budget setting of $100$ sparse steps and $50$ dense steps. To quantify the compute effect of this conservative regularization, we also run the unregularized objective ($\lambda=0$) with the same $100$ sparse steps and report the minimum number of dense steps required to match or improve each positive-$\lambda$ setting on all reported metrics. As shown in Tab.~\ref{tab:ablation_lambda}, positive anchor regularization yields more conservative updates and can require additional optimization to reach comparable smoothness.

\begin{table}[t]
    \centering
    \caption{\textbf{Effect of anchor-regularization weight on MorphBench.}
    Each positive-$\lambda$ row uses $100$ sparse steps and $50$ dense steps. The last column reports the minimum number of dense steps required by the unregularized setting ($\lambda=0$), after the same $100$ sparse steps, to match or improve that row on all reported metrics. Lower is better for all metrics.}
    \label{tab:ablation_lambda}
    \small
    \setlength{\tabcolsep}{4pt}
    \begin{tabular}{lccccc}
    \hline
    $\lambda$ & LPIPS-PPL $\downarrow$ & DINO-PPL $\downarrow$ & DreamSim-PPL $\downarrow$ & PDV $\downarrow$ & $\lambda=0$ dense steps \\ \hline
    $10^{-2}$ & 1.25                   & 1.47                  & 0.55                      & 0.049            & 0                       \\
    $10^{-3}$ & 1.00                   & 1.04                  & 0.44                      & 0.034            & 5                       \\
    $10^{-4}$ & 0.70                   & 0.71                  & 0.32                      & 0.021            & 45                      \\ \hline
    \end{tabular}
\end{table}

\subsection{Direct decoded-frame optimization}
\label{app:direct-y-optimization}

The objective optimized by \oursshort{} is defined on the decoded morph sequence, but the optimization variables are the initial-noise latents $\boldsymbol{Z}$. To isolate the role of this parametrization, we compare against direct decoded-frame optimization. Specifically, we initialize from the same decoded path, keep the endpoint frames fixed, and optimize the intermediate decoded frames $\boldsymbol{Y}$ directly using the same LPIPS-PPL, DINO-PPL, and LPIPS-based PDV terms used by \oursshort{}.

Table~\ref{tab:direct_y_optimization} reports results on MorphBench after 150 optimization iterations. Direct $\boldsymbol{Y}$ optimization achieves substantially lower values on the optimized metrics, but performs much worse on the held-out DreamSim-PPL metric and on FID. This indicates that unconstrained decoded-frame optimization can exploit the optimized feature losses without producing a correspondingly better morph.

\begin{table}[t]
    \centering
    \caption{\textbf{Direct decoded-frame optimization on MorphBench.}
    We compare \oursonefifty{} to direct optimization of decoded frames $\boldsymbol{Y}$ for 150 iterations using the same LPIPS/DINO/PDV objective. Lower is better.}
    \label{tab:direct_y_optimization}
    \small
    \begin{tabular}{lccccc}
        \toprule
        & \multicolumn{3}{c}{Optimized metrics} & \multicolumn{2}{c}{Held-out / fidelity} \\
        \cmidrule(lr){2-4}
        \cmidrule(lr){5-6}
        Variant
        & LPIPS-PPL $\downarrow$
        & DINO-PPL $\downarrow$
        & PDV $\downarrow$
        & DreamSim-PPL $\downarrow$
        & FID $\downarrow$ \\
        \midrule
        \oursonefifty{}
        & 0.53
        & 0.50
        & 0.014
        & \textbf{0.25}
        & \textbf{52.3} \\
        Direct $\boldsymbol{Y}$ optimization
        & \textbf{0.27}
        & \textbf{0.26}
        & \textbf{0.006}
        & 0.50
        & 80.12 \\
        \bottomrule
    \end{tabular}
\end{table}

Figure~\ref{fig:direct_y_qual} shows a representative qualitative example. Although direct $\boldsymbol{Y}$ optimization strongly reduces the optimized losses, the visual sequence changes only weakly and does not yield the same perceptual improvement as optimizing the latent noise path. This behavior is consistent with adversarial-like exploitation of LPIPS/DINO feature distances. In contrast, \oursshort{} optimizes through the fixed diffusion generator and yields substantially better held-out/fidelity behavior.

\newcommand{\directYFigPair}{Metamorphosis_boy_girl_3}

\newlength{\directyimgw}
\newlength{\directylabelw}
\newlength{\directyrowsep}
\newlength{\directyheaderspace}
\newlength{\directylabelsep}

\setlength{\directyimgw}{1.2cm}
\setlength{\directylabelw}{2.35cm}
\setlength{\directyrowsep}{6pt}
\setlength{\directyheaderspace}{2pt}
\setlength{\directylabelsep}{6pt}

\newcommand{\directyheaders}{%
    \multicolumn{1}{c}{} &
    \multicolumn{1}{c}{\textbf{Input A}} &
    \multicolumn{7}{c}{} &
    \multicolumn{1}{c}{\textbf{Input B}}%
}

\newcommand{\directyrow}[2]{%
    \makebox[\directylabelw][r]{\small #1} &
    \adjustbox{valign=c}{\includegraphics[width=\directyimgw]{figs/morphs_jpeg_only_q85/#2/\directYFigPair/frame_000.jpg}} &
    \adjustbox{valign=c}{\includegraphics[width=\directyimgw]{figs/morphs_jpeg_only_q85/#2/\directYFigPair/frame_002.jpg}} &
    \adjustbox{valign=c}{\includegraphics[width=\directyimgw]{figs/morphs_jpeg_only_q85/#2/\directYFigPair/frame_004.jpg}} &
    \adjustbox{valign=c}{\includegraphics[width=\directyimgw]{figs/morphs_jpeg_only_q85/#2/\directYFigPair/frame_006.jpg}} &
    \adjustbox{valign=c}{\includegraphics[width=\directyimgw]{figs/morphs_jpeg_only_q85/#2/\directYFigPair/frame_008.jpg}} &
    \adjustbox{valign=c}{\includegraphics[width=\directyimgw]{figs/morphs_jpeg_only_q85/#2/\directYFigPair/frame_010.jpg}} &
    \adjustbox{valign=c}{\includegraphics[width=\directyimgw]{figs/morphs_jpeg_only_q85/#2/\directYFigPair/frame_012.jpg}} &
    \adjustbox{valign=c}{\includegraphics[width=\directyimgw]{figs/morphs_jpeg_only_q85/#2/\directYFigPair/frame_014.jpg}} &
    \adjustbox{valign=c}{\includegraphics[width=\directyimgw]{figs/morphs_jpeg_only_q85/#2/\directYFigPair/frame_016.jpg}}%
}

\begin{figure*}[t]
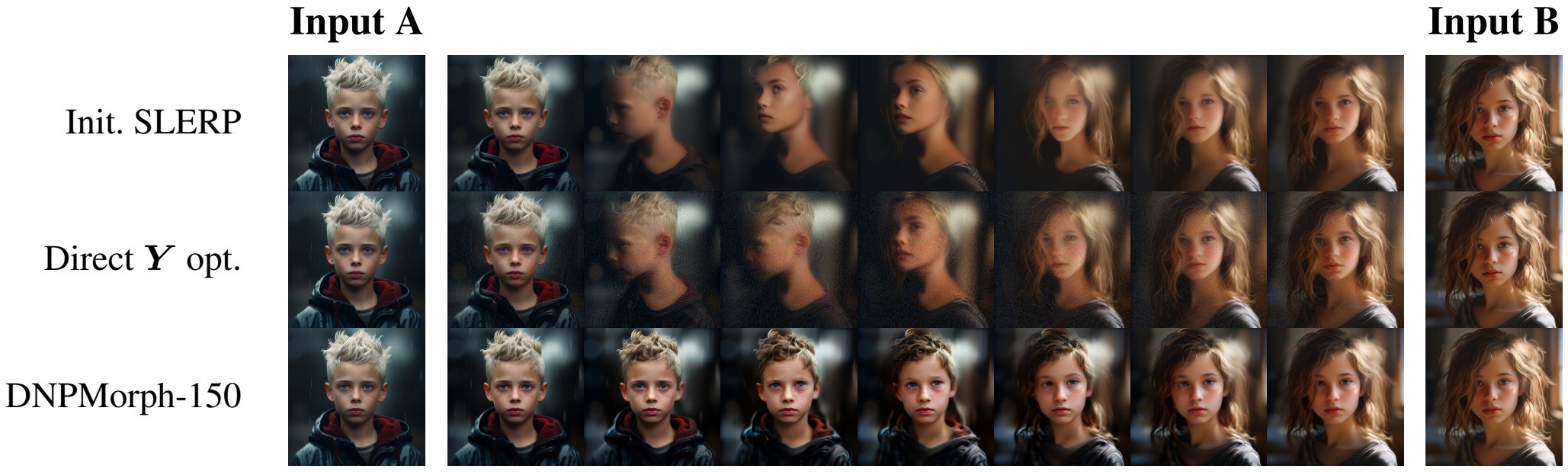

    \centering
    \resizebox{\textwidth}{!}{%
    \begin{tabular}{@{}r@{\hspace{\directylabelsep}}c@{}c@{}c@{}c@{}c@{}c@{}c@{}c@{}c@{}}

        \directyheaders \\[\directyheaderspace]

        \directyrow{Init.\ SLERP}{slerp} \\[\directyrowsep]
        \directyrow{Direct $\boldsymbol{Y}$ opt.}{DirectY} \\[\directyrowsep]
        \directyrow{\oursonefifty{}}{Ours}

    \end{tabular}%
    }
    \caption{\textbf{Direct decoded-frame optimization can exploit optimized metrics without visibly improving the morph.}
    We compare the initialization (noise-space SLERP), direct $\boldsymbol{Y}$ optimization, and \oursonefifty{} on a representative MorphBench pair. Direct $\boldsymbol{Y}$ optimization strongly reduces the optimized LPIPS/DINO/PDV objective, but yields worse held-out DreamSim-PPL and FID, as reported in Tab.~\ref{tab:direct_y_optimization}.}
    \label{fig:direct_y_qual}
\end{figure*}

\subsection{Transfer beyond optimized metrics}
\label{app:dreamsim-pdv}

The main objective used by \oursshort{} directly optimizes LPIPS-PPL, DINO-PPL, and an LPIPS-based PDV term. Therefore, improvements on these metrics primarily show that the proposed latent-path optimization improves its intended decoded-sequence objective. App.~\ref{app:direct-y-optimization} shows that directly optimizing decoded frames can reduce these optimized losses even further, but transfers poorly to held-out DreamSim-PPL and FID. We therefore additionally evaluate whether the gains obtained by \oursshort{} transfer to metrics that are not used in the optimization objective.

\begin{figure}[t]
    \centering
    \includegraphics[width=0.72\linewidth]{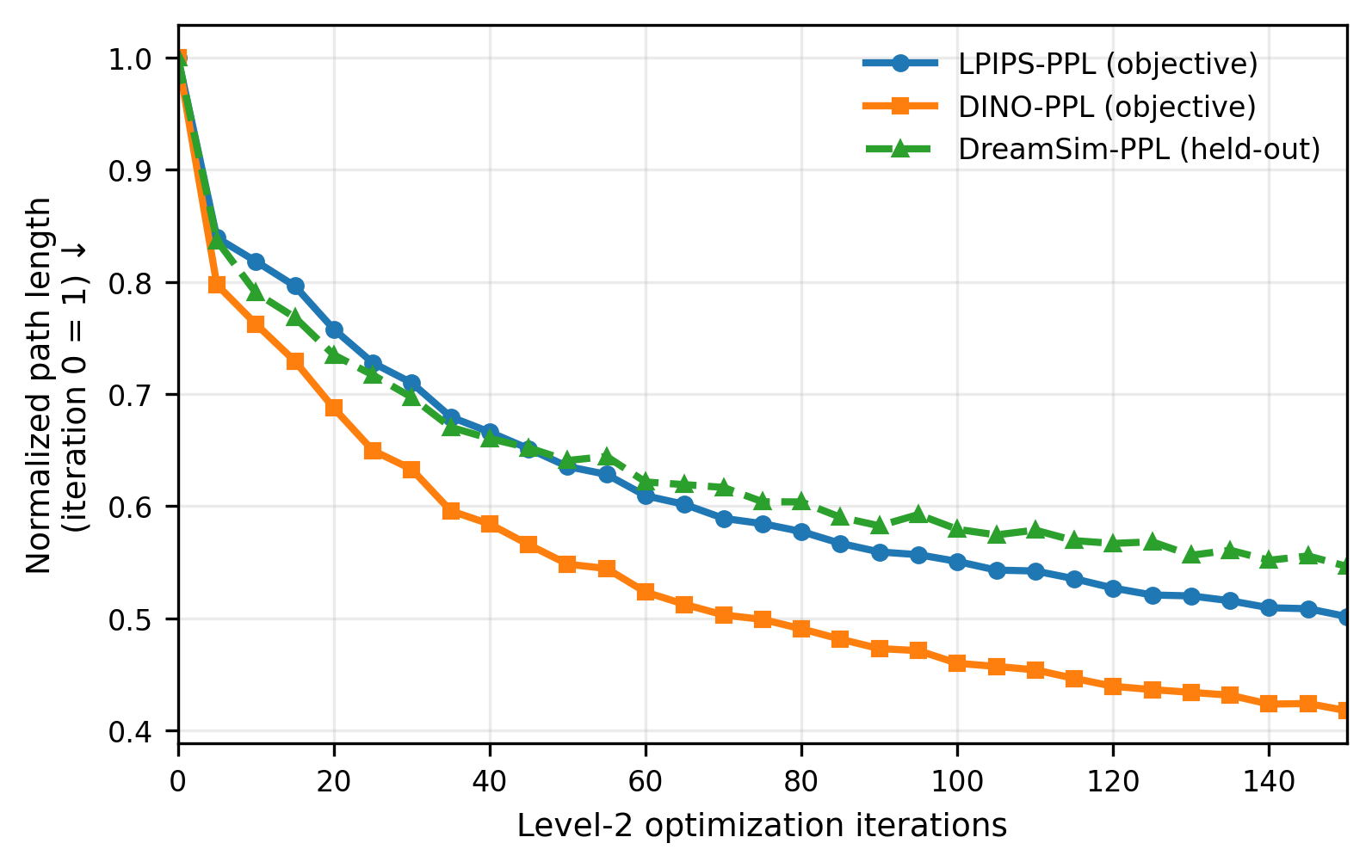}
    \caption{\textbf{Relative path-length reduction during the dense stage on MorphBench.}
    Each curve is normalized by its value at iteration $0$ of the dense stage. LPIPS-PPL and DINO-PPL are part of the \oursshort{} objective, while DreamSim-PPL is held out.}
    \label{fig:normalized_path_lengths}
\end{figure}

To test transfer beyond the optimized losses, we evaluate DreamSim-based metrics, which are not used in the optimization objective. First, Fig.~\ref{fig:normalized_path_lengths} shows the evolution of LPIPS-PPL, DINO-PPL, and DreamSim-PPL along the dense stage on MorphBench. Each curve is normalized by its value at iteration $0$ of the dense stage. LPIPS-PPL and DINO-PPL are part of the objective, while DreamSim-PPL is held out. The held-out DreamSim-PPL decreases together with the optimized path-length terms, suggesting that the optimization improves perceptual smoothness beyond the particular losses used directly.

We also evaluate transition-speed uniformity using DreamSim. Since \oursshort{} optimizes an LPIPS-based transition-speed regularizer and reports PDV as the standard deviation of adjacent LPIPS distances, we compute the analogous standard-deviation metric with adjacent DreamSim distances. For the full evaluated path, we use the dense-stage adjacent-pair set $\mathcal{P}_2$ defined in Sec.~\ref{sec:method}. For $(i,j)\in\mathcal{P}_2$, define
\[
    d^{\mathrm{DS}}_{ij}
    =
    \mathrm{DreamSim}(\boldsymbol{y}_i,\boldsymbol{y}_j),
    \qquad
    \bar d^{\mathrm{DS}}
    =
    \frac{1}{|\mathcal{P}_2|}
    \sum_{(i,j)\in\mathcal{P}_2} d^{\mathrm{DS}}_{ij}.
\]
We define DreamSim-PDV as
\[
    \mathrm{DreamSim\text{-}PDV}
    =
    \sqrt{
    \frac{1}{|\mathcal{P}_2|}
    \sum_{(i,j)\in\mathcal{P}_2}
    \left(d^{\mathrm{DS}}_{ij}-\bar d^{\mathrm{DS}}\right)^2
    }.
\]
This metric follows the same standard-deviation convention as the reported LPIPS-based PDV metric, but replaces adjacent LPIPS distances with adjacent DreamSim distances.

\begin{table}[t]
    \centering
    \caption{\textbf{DreamSim-based path-distance variance.}
    DreamSim-PDV measures the standard deviation of adjacent DreamSim distances along the generated path. Lower is better. This metric is not used in the optimization objective. The \oursshort{} column uses the main \oursonefifty{} setting.}
    \label{tab:dreamsim_pdv}
    \small
    \begin{tabular}{lcccccc}
    \hline
    Dataset & SLERP & DiffMorpher    & IMPUS & FreeMorph & GeoMorph & \oursshort     \\ \hline
    MB      & 0.04  & 0.013          & 0.019 & 0.052     & 0.019    & \textbf{0.011} \\
    M4D     & 0.08  & 0.038          & 0.044 & 0.089     & 0.041    & \textbf{0.031} \\
    AF      & 0.021 & \textbf{0.005} & 0.009 & 0.05      & 0.009    & 0.006          \\
    CA      & 0.026 & 0.01           & 0.019 & 0.052     & 0.035    & \textbf{0.008} \\ \hline
    \end{tabular}
\end{table}

Table~\ref{tab:dreamsim_pdv} reports this additional held-out measure of transition-speed uniformity. \oursshort{} obtains the best DreamSim-PDV on three of four datasets and is close to the best method on AFHQ. Together with the DreamSim-PPL results in Tab.~\ref{tab:main_results} and the optimization trajectory in Fig.~\ref{fig:normalized_path_lengths}, these results suggest that the improvements are not confined to the LPIPS- and DINO-based quantities used in the optimization objective.

\FloatBarrier

\subsection{Paired bootstrap confidence intervals}
\label{app:paired_bootstrap}

Prior diffusion-morphing benchmarks typically report aggregate metric values over fixed endpoint pairs, following the standard reporting convention for this task. We include an additional paired uncertainty analysis to quantify whether the observed improvements are stable with respect to the sampled endpoint pairs. A raw standard deviation over image pairs is not the most informative uncertainty estimate here, because it is dominated by endpoint-pair difficulty: some endpoint pairs naturally require long perceptual paths, while others require short paths. Such variability mainly reflects the diversity of the benchmark pairs, rather than uncertainty in the method comparison.

We therefore use a paired nonparametric bootstrap over endpoint pairs. This follows the standard idea of paired bootstrap resampling for system comparison, where two methods are evaluated on the same test examples and the examples are resampled with replacement~\citep{koehn2004statistical,graham2014randomized}. More generally, bootstrap confidence intervals provide a nonparametric way to estimate uncertainty for statistics whose sampling distribution is not available in closed form~\citep{diciccio1996bootstrap}. Bootstrap confidence intervals are also used in generative-model evaluation, e.g., in HYPE~\citep{zhou2019hype}.

For each dataset, metric, competitor $b$, and endpoint pair $i$, let $M_{i,\mathrm{ours}}$ and $M_{i,b}$ denote the corresponding per-pair metric values, where lower is better. We compute the paired log-ratio
\[
    r_i =
    \log
    \frac{M_{i,\mathrm{ours}}+\epsilon}
         {M_{i,b}+\epsilon},
\]
with $\epsilon=10^{-8}$ for numerical stability. We report the geometric mean ratio
\[
    R =
    \exp\left(
    \frac{1}{N}\sum_{i=1}^{N} r_i
    \right).
\]
Values below $1$ indicate that our method improves over the competitor on the same endpoint pairs. To estimate uncertainty, we draw $B=10{,}000$ bootstrap samples by resampling the $N$ endpoint pairs with replacement. For each bootstrap sample, we recompute $R$, yielding bootstrap ratios $R^{*(1)},\ldots,R^{*(B)}$. We then report the percentile 95\% confidence interval,
\[
    \left[
        Q_{0.025}\bigl(\{R^{*(j)}\}_{j=1}^{B}\bigr),
        Q_{0.975}\bigl(\{R^{*(j)}\}_{j=1}^{B}\bigr)
    \right],
\]
where $Q_{\alpha}$ denotes the empirical $\alpha$-quantile. Thus, the interval contains the central 95\% of the bootstrap distribution, leaving 2.5\% mass in each tail.

These intervals capture variability with respect to benchmark endpoint-pair composition, not training randomness or model initialization. Since FID is computed at the dataset level rather than per pair, we apply this paired analysis only to the per-pair smoothness metrics.

Tables~\ref{tab:paired_bootstrap_all_competitors_50} and~\ref{tab:paired_bootstrap_all_competitors_150} report the results for \oursfifty{} and \oursonefifty{}, respectively. For both settings, the LPIPS-PPL and DINO-PPL improvements are supported at the nominal 95\% bootstrap-CI level across all datasets and competitors, with all confidence intervals below $1$. The held-out DreamSim-PPL improvements are strongest for \oursonefifty{}, where all confidence intervals are also below $1$. PDV is more mixed: \oursshort{} improves over several competitors but does not consistently outperform DiffMorpher on PDV, matching the aggregate results in Tab.~\ref{tab:main_results}. Overall, the paired analysis supports the main smoothness claim while clarifying that the strongest statistical evidence is for path-length smoothness rather than transition-uniformity against every baseline.

\begin{table*}[t]
\centering
\caption{\textbf{Paired bootstrap confidence intervals for \oursfifty{} against each competitor.}
For each dataset and metric, each cell compares \oursfifty{} against the indicated competitor using paired per-pair log-ratios on matched endpoint pairs. We report the geometric mean ratio with the 95\% paired bootstrap confidence interval in brackets. Values below $1$ indicate that \oursfifty{} is better.}
\label{tab:paired_bootstrap_all_competitors_50}
\scriptsize
\setlength{\tabcolsep}{2.5pt}
\resizebox{\textwidth}{!}{%
\begin{tabular}{@{}llccccc@{}}
\toprule
Dataset & Metric & SLERP & DiffMorpher & IMPUS & FreeMorph & GeoMorph \\
\midrule
MB & LPIPS-PPL & 0.459 [0.421, 0.498] & 0.670 [0.623, 0.725] & 0.368 [0.335, 0.404] & 0.453 [0.406, 0.504] & 0.761 [0.707, 0.822] \\
MB & PDV & 0.293 [0.260, 0.328] & 1.110 [0.966, 1.274] & 0.407 [0.353, 0.473] & 0.175 [0.153, 0.200] & 0.744 [0.652, 0.846] \\
MB & DINO-PPL & 0.350 [0.314, 0.389] & 0.588 [0.535, 0.650] & 0.375 [0.337, 0.419] & 0.341 [0.302, 0.385] & 0.547 [0.504, 0.596] \\
MB & DreamSim-PPL & 0.463 [0.408, 0.521] & 0.917 [0.847, 0.995] & 0.561 [0.506, 0.623] & 0.397 [0.348, 0.452] & 0.878 [0.815, 0.951] \\
M4D & LPIPS-PPL & 0.555 [0.524, 0.587] & 0.716 [0.672, 0.763] & 0.418 [0.388, 0.451] & 0.736 [0.671, 0.805] & 0.904 [0.845, 0.969] \\
M4D & PDV & 0.411 [0.374, 0.450] & 1.445 [1.268, 1.656] & 0.839 [0.722, 0.977] & 0.305 [0.270, 0.346] & 1.027 [0.908, 1.163] \\
M4D & DINO-PPL & 0.456 [0.423, 0.493] & 0.564 [0.521, 0.608] & 0.444 [0.405, 0.489] & 0.623 [0.558, 0.695] & 0.687 [0.630, 0.751] \\
M4D & DreamSim-PPL & 0.539 [0.499, 0.581] & 0.797 [0.738, 0.861] & 0.625 [0.566, 0.691] & 0.736 [0.652, 0.828] & 1.083 [0.999, 1.181] \\
AF & LPIPS-PPL & 0.425 [0.403, 0.449] & 0.552 [0.524, 0.582] & 0.336 [0.318, 0.355] & 0.404 [0.382, 0.428] & 0.598 [0.571, 0.627] \\
AF & PDV & 0.470 [0.417, 0.528] & 1.525 [1.319, 1.754] & 0.693 [0.620, 0.778] & 0.233 [0.216, 0.251] & 1.081 [0.990, 1.174] \\
AF & DINO-PPL & 0.340 [0.319, 0.364] & 0.482 [0.454, 0.512] & 0.330 [0.308, 0.355] & 0.322 [0.296, 0.351] & 0.473 [0.445, 0.505] \\
AF & DreamSim-PPL & 0.485 [0.445, 0.525] & 0.914 [0.864, 0.966] & 0.598 [0.561, 0.639] & 0.326 [0.305, 0.350] & 0.731 [0.702, 0.762] \\
CA & LPIPS-PPL & 0.520 [0.485, 0.568] & 0.672 [0.627, 0.735] & 0.421 [0.391, 0.463] & 0.395 [0.363, 0.434] & 0.456 [0.409, 0.508] \\
CA & PDV & 0.591 [0.513, 0.685] & 1.707 [1.480, 1.988] & 0.658 [0.586, 0.749] & 0.270 [0.249, 0.299] & 0.983 [0.855, 1.125] \\
CA & DINO-PPL & 0.407 [0.373, 0.454] & 0.522 [0.477, 0.583] & 0.377 [0.342, 0.422] & 0.303 [0.272, 0.340] & 0.275 [0.239, 0.316] \\
CA & DreamSim-PPL & 0.588 [0.546, 0.645] & 0.995 [0.932, 1.086] & 0.627 [0.581, 0.692] & 0.325 [0.295, 0.361] & 0.305 [0.262, 0.356] \\
\bottomrule
\end{tabular}%
}
\end{table*}

\begin{table*}[t]
\centering
\caption{\textbf{Paired bootstrap confidence intervals for \oursonefifty{} against each competitor.}
For each dataset and metric, each cell compares \oursonefifty{} against the indicated competitor using paired per-pair log-ratios on matched endpoint pairs. We report the geometric mean ratio with the 95\% paired bootstrap confidence interval in brackets. Values below $1$ indicate that \oursonefifty{} is better.}
\label{tab:paired_bootstrap_all_competitors_150}
\scriptsize
\setlength{\tabcolsep}{2.5pt}
\resizebox{\textwidth}{!}{%
\begin{tabular}{@{}llccccc@{}}
\toprule
Dataset & Metric & SLERP & DiffMorpher & IMPUS & FreeMorph & GeoMorph \\
\midrule
MB & LPIPS-PPL & 0.363 [0.330, 0.398] & 0.530 [0.487, 0.580] & 0.291 [0.263, 0.323] & 0.358 [0.319, 0.401] & 0.602 [0.554, 0.656] \\
MB & PDV & 0.236 [0.209, 0.268] & 0.896 [0.775, 1.037] & 0.328 [0.284, 0.384] & 0.141 [0.124, 0.161] & 0.601 [0.521, 0.690] \\
MB & DINO-PPL & 0.266 [0.236, 0.299] & 0.446 [0.401, 0.499] & 0.285 [0.252, 0.323] & 0.259 [0.228, 0.294] & 0.415 [0.377, 0.459] \\
MB & DreamSim-PPL & 0.394 [0.345, 0.446] & 0.779 [0.714, 0.851] & 0.477 [0.428, 0.531] & 0.338 [0.295, 0.385] & 0.747 [0.691, 0.811] \\
M4D & LPIPS-PPL & 0.426 [0.396, 0.458] & 0.550 [0.510, 0.593] & 0.321 [0.293, 0.351] & 0.565 [0.513, 0.622] & 0.694 [0.640, 0.754] \\
M4D & PDV & 0.373 [0.334, 0.415] & 1.312 [1.136, 1.519] & 0.762 [0.651, 0.895] & 0.277 [0.245, 0.314] & 0.932 [0.818, 1.068] \\
M4D & DINO-PPL & 0.328 [0.297, 0.364] & 0.406 [0.370, 0.445] & 0.319 [0.285, 0.360] & 0.449 [0.400, 0.503] & 0.494 [0.447, 0.550] \\
M4D & DreamSim-PPL & 0.435 [0.401, 0.474] & 0.644 [0.595, 0.698] & 0.506 [0.457, 0.561] & 0.595 [0.528, 0.669] & 0.876 [0.805, 0.959] \\
AF & LPIPS-PPL & 0.348 [0.326, 0.374] & 0.452 [0.425, 0.482] & 0.275 [0.259, 0.294] & 0.330 [0.311, 0.353] & 0.489 [0.463, 0.524] \\
AF & PDV & 0.479 [0.422, 0.542] & 1.556 [1.342, 1.797] & 0.707 [0.630, 0.797] & 0.238 [0.221, 0.256] & 1.103 [1.016, 1.194] \\
AF & DINO-PPL & 0.263 [0.242, 0.286] & 0.371 [0.347, 0.403] & 0.255 [0.236, 0.278] & 0.248 [0.227, 0.272] & 0.365 [0.340, 0.398] \\
AF & DreamSim-PPL & 0.438 [0.395, 0.481] & 0.824 [0.774, 0.880] & 0.540 [0.504, 0.582] & 0.294 [0.276, 0.315] & 0.659 [0.628, 0.697] \\
CA & LPIPS-PPL & 0.421 [0.399, 0.445] & 0.544 [0.518, 0.572] & 0.341 [0.323, 0.362] & 0.320 [0.298, 0.343] & 0.370 [0.334, 0.408] \\
CA & PDV & 0.568 [0.501, 0.642] & 1.643 [1.444, 1.859] & 0.633 [0.575, 0.698] & 0.260 [0.246, 0.275] & 0.945 [0.824, 1.084] \\
CA & DINO-PPL & 0.305 [0.285, 0.328] & 0.391 [0.364, 0.422] & 0.282 [0.260, 0.307] & 0.227 [0.207, 0.249] & 0.206 [0.181, 0.234] \\
CA & DreamSim-PPL & 0.500 [0.473, 0.527] & 0.847 [0.810, 0.884] & 0.533 [0.506, 0.560] & 0.276 [0.256, 0.297] & 0.259 [0.223, 0.302] \\
\bottomrule
\end{tabular}%
}
\end{table*}

\FloatBarrier
\clearpage

\subsection{User study}
\label{app:user_study}
\begin{figure}[htbp]
    \centering
    \includegraphics[width=0.6\linewidth]{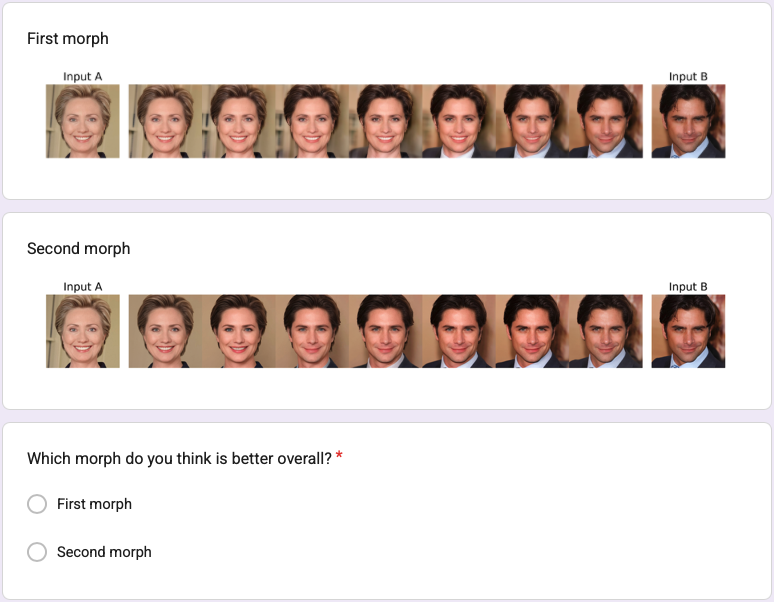}
    \captionof{figure}{\textbf{A screenshot of a representative example from the human perceptual study.} The order of the pairwise comparison is random, and users were asked a two-alternative forced-choice question to select their preferred morphing results.}
    \label{fig:user_study_print}
\end{figure}

A screenshot from the user study is provided in Fig.~\ref{fig:user_study_print}.

The exact instructions we provided to each participant in the user study were as follows: ``In each section, you will see two morphing results, each showing the same two endpoint images (`Input A' and `Input B'), and the intermediate morph between them.
Please answer the question `Which morph do you think is better overall?', according to the following criteria:
Smoothness - the sequence should change gradually from frame to frame, with no sudden jumps or abrupt semantic changes.
Endpoint consistency - the intermediate frames should stay visually related to the two endpoint images and not drift to unrelated content.
Naturalness - the intermediate frames should look visually plausible and free of obvious artifacts.
Please select `First morph' or `Second morph' according to which one you think is better overall. If possible, zoom in on the images to get a better view.''

\FloatBarrier

\subsection{Optimization curves and diagnostics}
\label{app:diagnostics}

\begin{figure*}[t]
    \centering

    \begin{subfigure}[t]{0.48\textwidth}
        \centering
        \includegraphics[width=\linewidth]{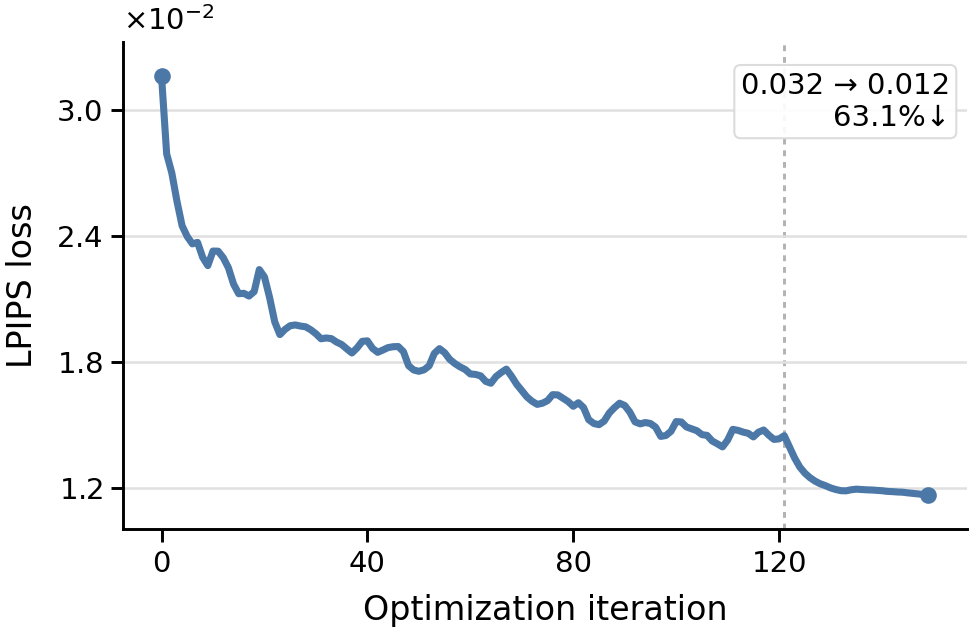}
        \caption{LPIPS loss.}
    \end{subfigure}
    \hfill
    \begin{subfigure}[t]{0.48\textwidth}
        \centering
        \includegraphics[width=\linewidth]{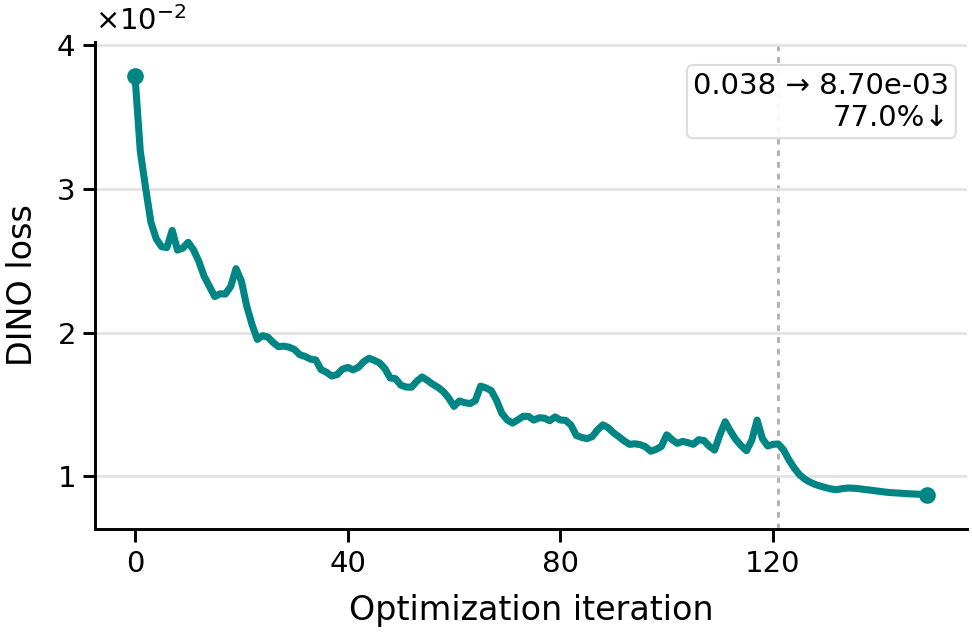}
        \caption{DINO loss.}
    \end{subfigure}

    \vspace{4pt}

    \begin{subfigure}[t]{0.48\textwidth}
        \centering
        \includegraphics[width=\linewidth]{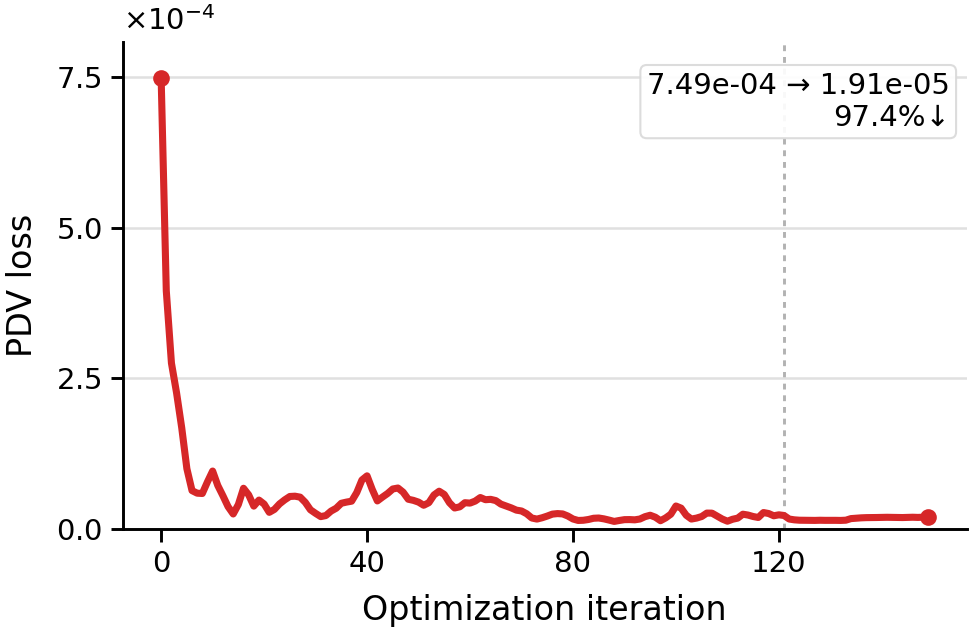}
        \caption{PDV loss.}
    \end{subfigure}
    \hfill
    \begin{subfigure}[t]{0.48\textwidth}
        \centering
        \includegraphics[width=\linewidth]{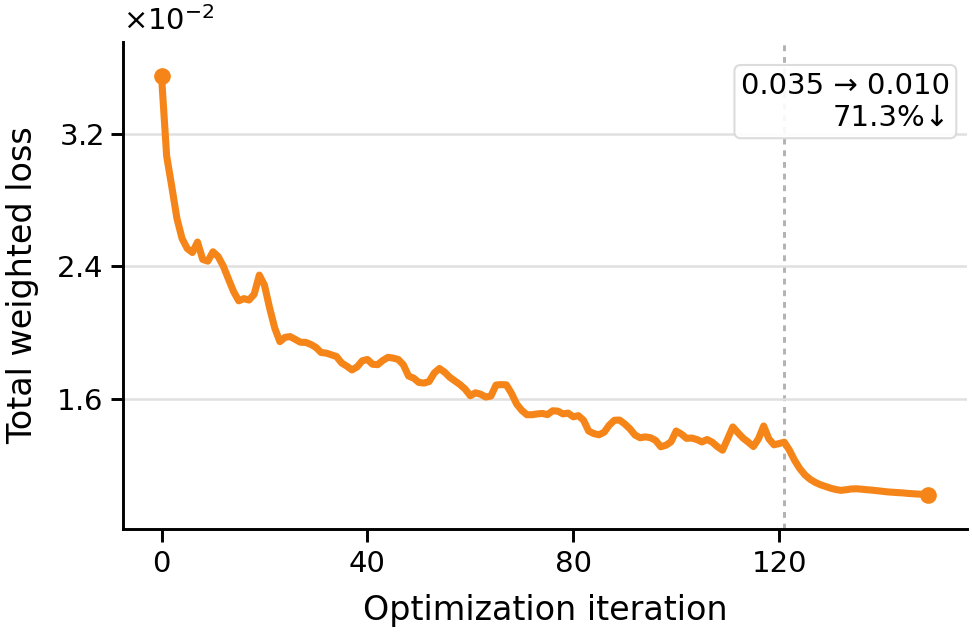}
        \caption{Total weighted loss.}
    \end{subfigure}

    \caption{\textbf{Dense refinement-stage optimization curves for the representative boy-to-girl pair.}
    After the sparse stage, the path is densified and refined over all non-endpoint frames. We show the LPIPS, DINO, PDV, and total weighted losses during this refinement stage. The dashed vertical line marks the learning-rate reduction and rollback step used by the optimizer.}
    \label{fig:opt-curves}
\end{figure*}

We provide additional optimization diagnostics for the representative boy-to-girl pair.
Figure~\ref{fig:frames_along_opt_appendix} visualizes the evolution of the optimized frames during the sparse stage.
Figure~\ref{fig:opt-curves-stage1} reports the corresponding sparse-stage losses, and Fig.~\ref{fig:opt-curves} reports the losses during the subsequent dense refinement stage.
The curves are stage-local: in the sparse stage, losses are computed on the coarse segment pairs, while in the dense stage they are computed on all adjacent frame pairs.

\newlength{\appoptimgw}
\newlength{\appoptlabelw}
\newlength{\appoptheaderspace}
\setlength{\appoptimgw}{0.78cm}
\setlength{\appoptlabelw}{1.0cm}
\setlength{\appoptheaderspace}{2pt}

\newcommand{\appoptcell}[2]{%
    \adjustbox{valign=c}{\includegraphics[width=\appoptimgw]{figs/frames_along_opt_jpeg_only_q85/iter#1/frame_#2.jpg}}%
}

\begin{figure*}[t]
    \centering
    \resizebox{\textwidth}{!}{%
    \begin{tabular}{@{}c@{}c@{}c@{}c@{}c@{}c@{}c@{}c@{}c@{}}
        \makebox[\appoptlabelw][r]{} &
        \multicolumn{8}{c}{%
            \begin{tikzpicture}[x=\appoptimgw,y=0.32cm,baseline=(current bounding box.center)]
                \draw[->,line width=0.3pt] (0.02,0) -- (6.82,0) node[right, font=\tiny] {$K$};
            \end{tikzpicture}%
        }
        \\[\appoptheaderspace]

        \makebox[\appoptlabelw][r]{\tiny Input A} &
        \appoptcell{000}{000} &
        \appoptcell{010}{000} &
        \appoptcell{020}{000} &
        \appoptcell{030}{000} &
        \appoptcell{040}{000} &
        \appoptcell{050}{000} &
        \appoptcell{060}{000} &
        \appoptcell{070}{000} \\

        \makebox[\appoptlabelw][r]{} &
        \appoptcell{000}{004} &
        \appoptcell{010}{004} &
        \appoptcell{020}{004} &
        \appoptcell{030}{004} &
        \appoptcell{040}{004} &
        \appoptcell{050}{004} &
        \appoptcell{060}{004} &
        \appoptcell{070}{004} \\

        \makebox[\appoptlabelw][r]{} &
        \appoptcell{000}{008} &
        \appoptcell{010}{008} &
        \appoptcell{020}{008} &
        \appoptcell{030}{008} &
        \appoptcell{040}{008} &
        \appoptcell{050}{008} &
        \appoptcell{060}{008} &
        \appoptcell{070}{008} \\

        \makebox[\appoptlabelw][r]{} &
        \appoptcell{000}{012} &
        \appoptcell{010}{012} &
        \appoptcell{020}{012} &
        \appoptcell{030}{012} &
        \appoptcell{040}{012} &
        \appoptcell{050}{012} &
        \appoptcell{060}{012} &
        \appoptcell{070}{012} \\

        \makebox[\appoptlabelw][r]{\tiny Input B} &
        \appoptcell{000}{016} &
        \appoptcell{010}{016} &
        \appoptcell{020}{016} &
        \appoptcell{030}{016} &
        \appoptcell{040}{016} &
        \appoptcell{050}{016} &
        \appoptcell{060}{016} &
        \appoptcell{070}{016}
    \end{tabular}%
    }
    \caption{\textbf{Intermediate results along the sparse stage for the representative boy-to-girl pair.}
    Rows correspond to the two endpoints and the three intermediate frames optimized in the sparse stage. The inner frames are progressively refined toward a smoother and more endpoint-consistent transition.}
    \label{fig:frames_along_opt_appendix}
\end{figure*}
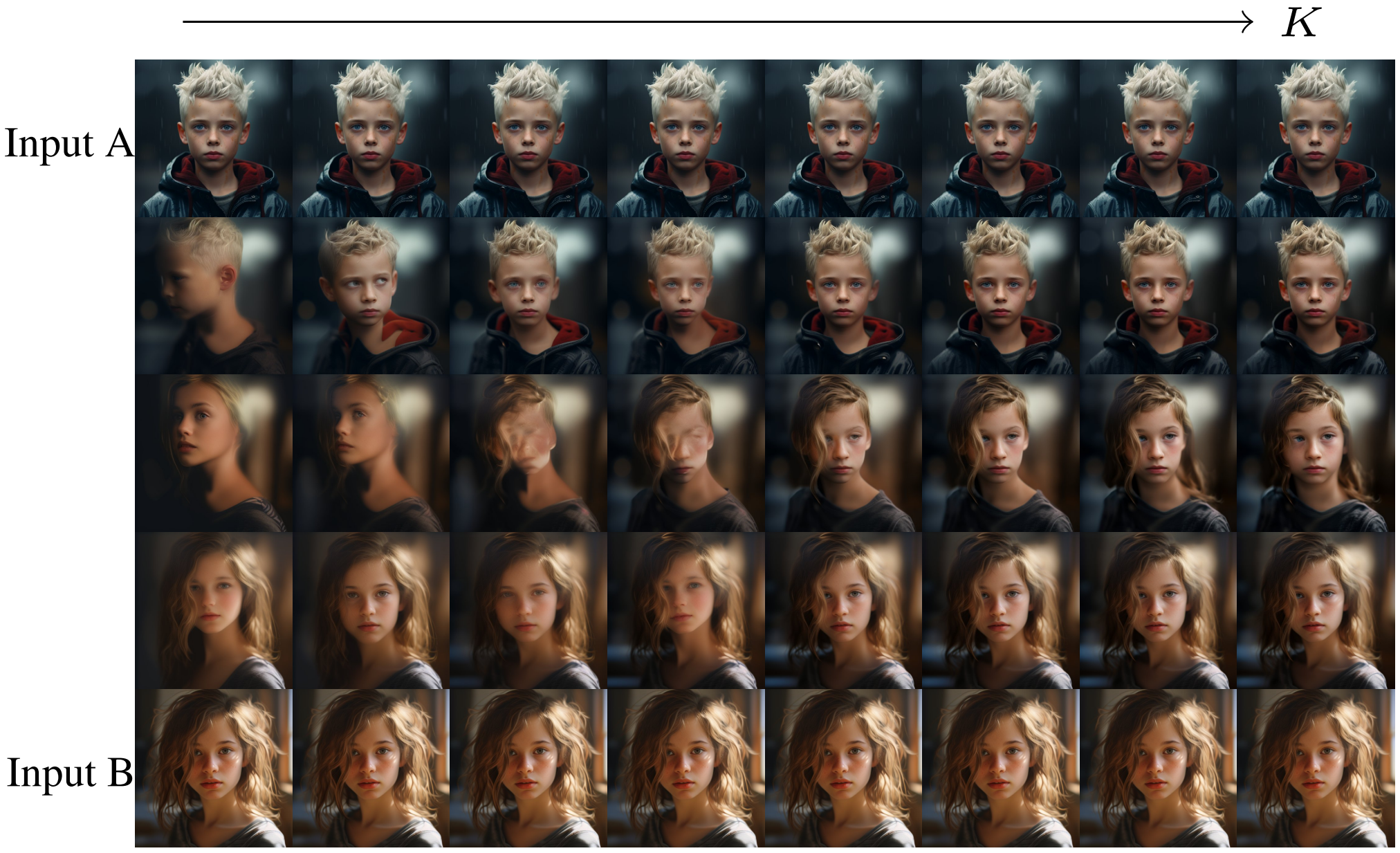

\begin{figure*}[t]
    \centering

    \begin{subfigure}[t]{0.48\textwidth}
        \centering
        \includegraphics[width=\linewidth]{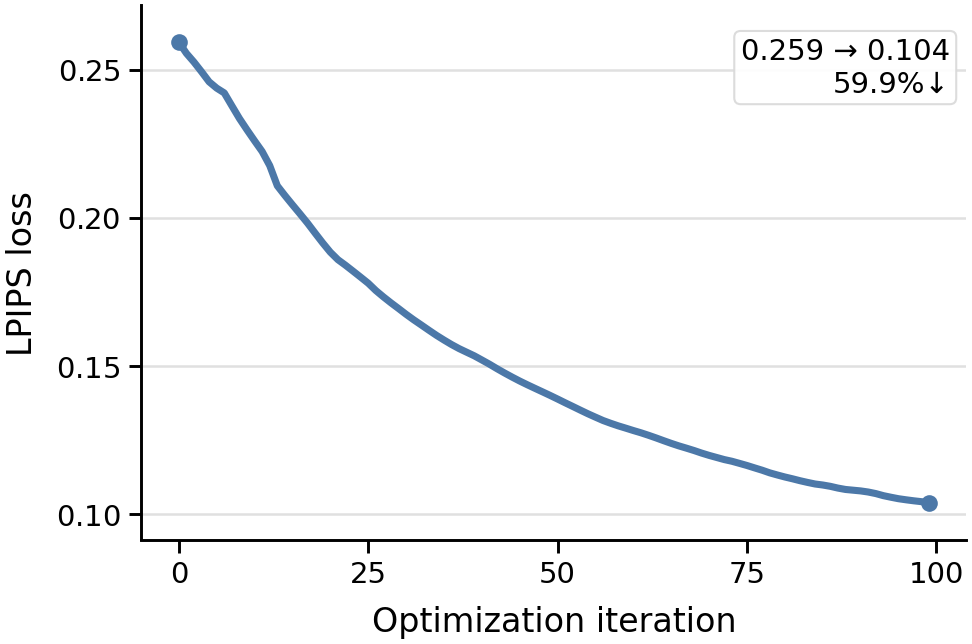}
        \caption{LPIPS loss.}
    \end{subfigure}
    \hfill
    \begin{subfigure}[t]{0.48\textwidth}
        \centering
        \includegraphics[width=\linewidth]{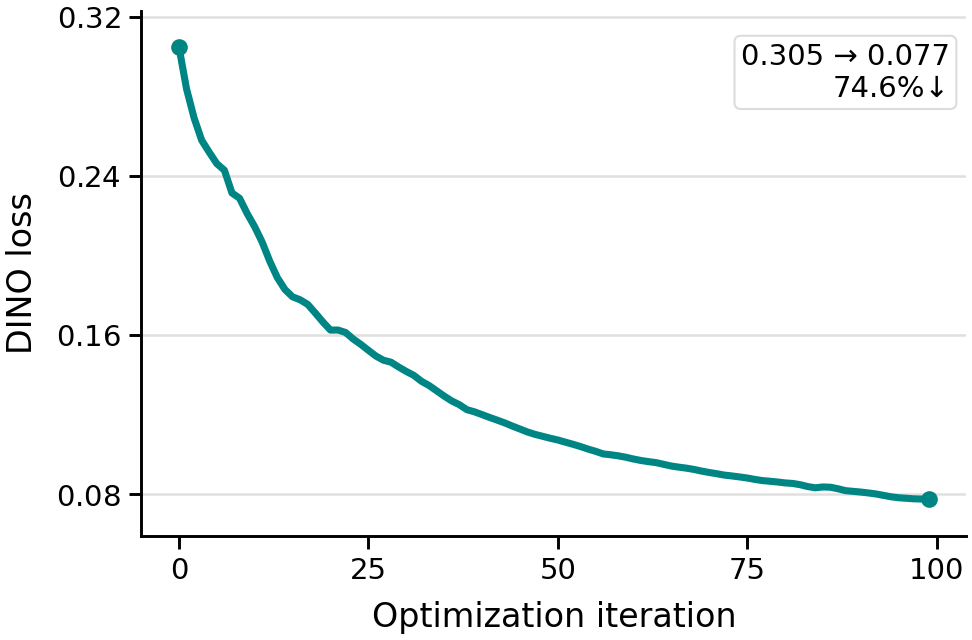}
        \caption{DINO loss.}
    \end{subfigure}

    \vspace{4pt}

    \begin{subfigure}[t]{0.48\textwidth}
        \centering
        \includegraphics[width=\linewidth]{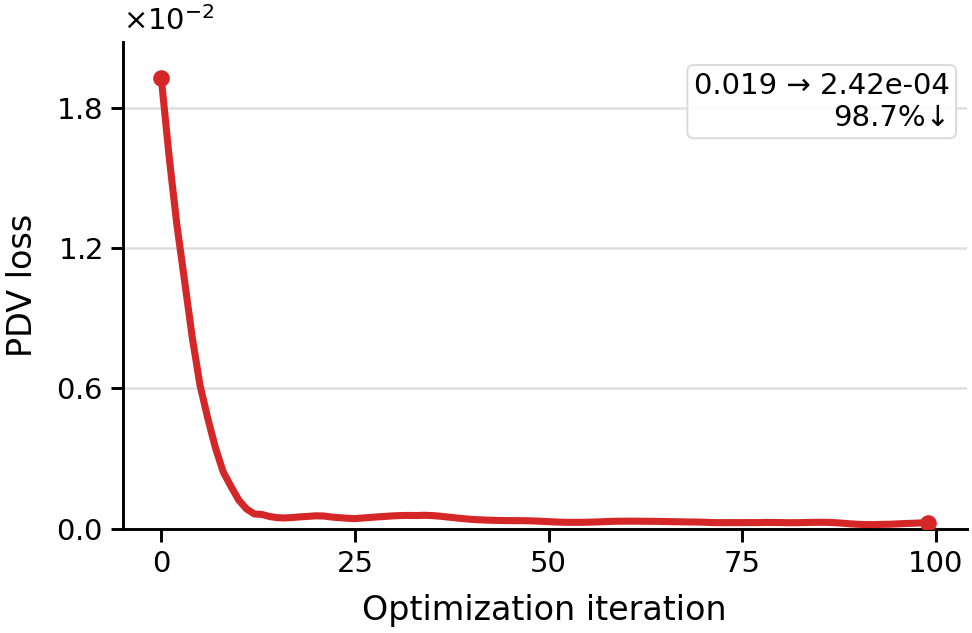}
        \caption{PDV loss.}
    \end{subfigure}
    \hfill
    \begin{subfigure}[t]{0.48\textwidth}
        \centering
        \includegraphics[width=\linewidth]{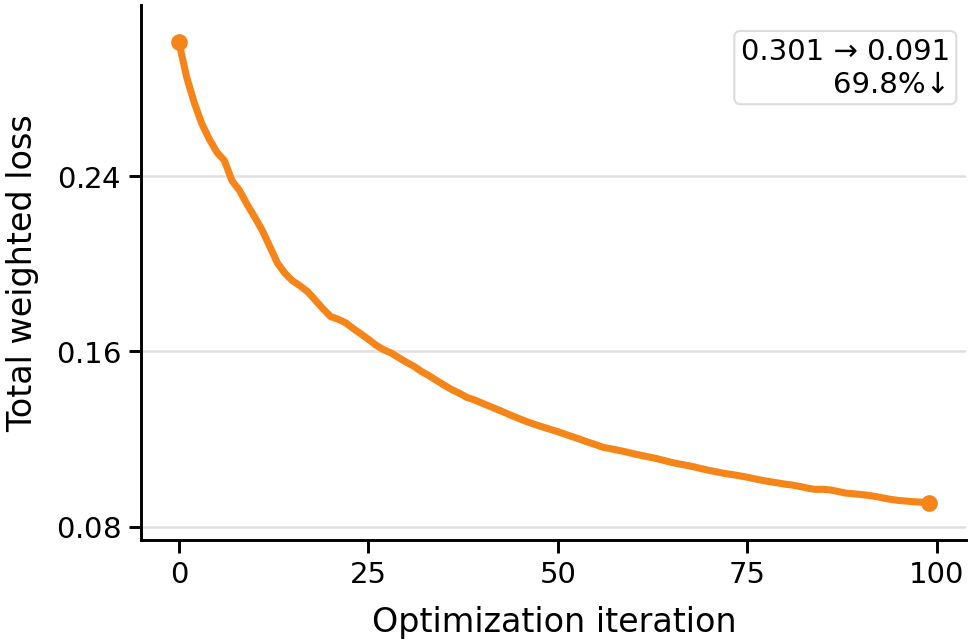}
        \caption{Total weighted loss.}
    \end{subfigure}

    \caption{\textbf{Sparse-stage optimization curves for the representative boy-to-girl pair.}
    We show the LPIPS, DINO, PDV, and total weighted losses during the sparse stage. This stage optimizes only the three intermediate frames shown in Fig.~\ref{fig:frames_along_opt_appendix}, and evaluates the objective on the corresponding coarse segment pairs.}
    \label{fig:opt-curves-stage1}
\end{figure*}

\FloatBarrier
\clearpage

\section{Additional results}
\label{ap:additional_results}

In addition to the static examples shown below, we provide supplementary GIF visualizations comparing morph sequences produced by \oursshort{} and competing methods.

\paragraph{Visualization note.}
To satisfy the submission PDF-size limit, the qualitative grids in this appendix are displayed using JPEG-compressed copies of the generated frames. All quantitative metrics are computed from the original generated images, not from the compressed visualization files.

\begin{figure}[htbp]
    \centering
    \includegraphics[width=\textwidth]{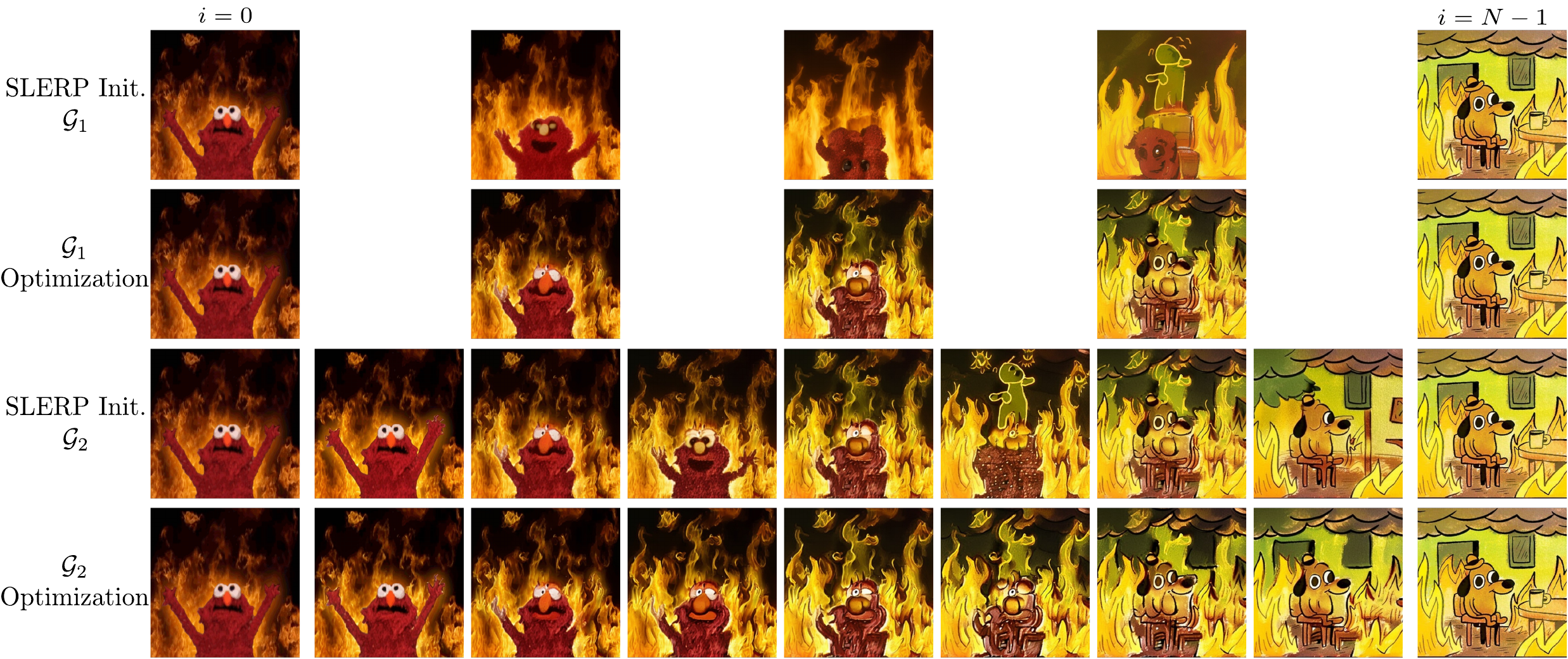}
    \caption{\textbf{\oursshort{} coarse-to-fine refinement.}
    Another representative example of the two-stage refinement process shown in Fig.~\ref{fig:qual_stages}. Starting from a sparse path, we first optimize frames $4,8,12$, densify the path by local SLERP, and then refine all non-endpoint frames.}
    \label{fig:qual_stages_supp}
\end{figure}

Figure~\ref{fig:qual_stages_supp} presents another representative example of the coarse-to-fine refinement shown in Fig.~\ref{fig:qual_stages}.

Figures~\ref{fig:qual_comp_appendix}, \ref{fig:qual_comp_appendix2}, and~\ref{fig:qual_comp_appendix3} present the same comparison as Fig.~\ref{fig:qual_comp}, each for a different representative example.

\newcommand{\otherMethodsFigPairAppendix}{morph4data_dog9}
\newcommand{\otherMethodsFigPairAppendixA}{van_mona}
\newcommand{\otherMethodsFigPairAppendixB}{CAHQ_pair002}

\begin{figure*}[t]
    \centering
    \resizebox{\textwidth}{!}{%
    \begin{tabular}{
        @{}c@{\hspace{\cmplabelsep}}
        c@{\hspace{\cmpendptsep}}
        c@{}c@{}c@{}c@{}c@{}c@{}c@{\hspace{\cmpendptsep}}
        c@{}@{}
    }

        \adjustbox{valign=c}{\makebox[\cmplabelw][r]{\raisebox{.25\height}{SLERP}}} &
        \adjustbox{valign=c}{\includegraphics[width=\cmpimgw]{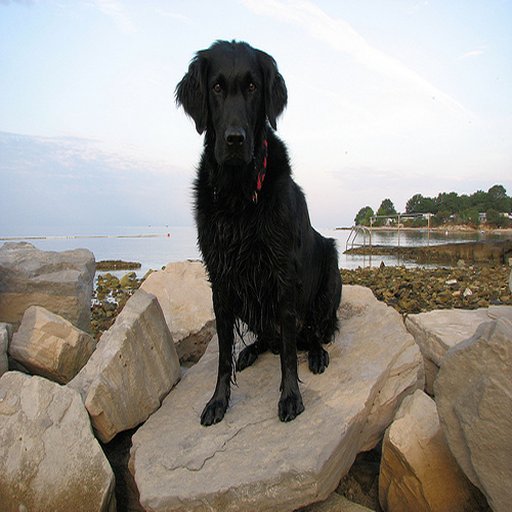}} &
        \adjustbox{valign=c}{\includegraphics[width=\cmpimgw]{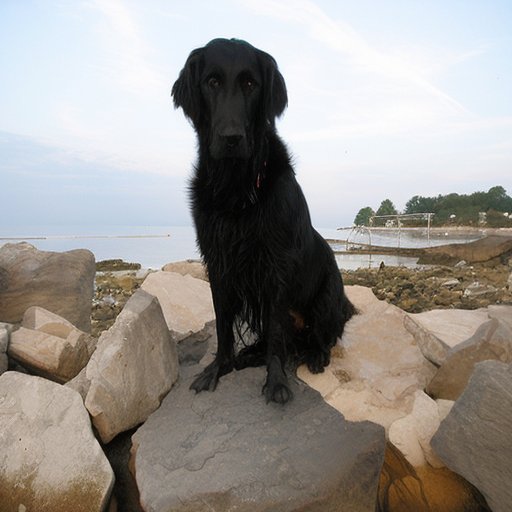}} &
        \adjustbox{valign=c}{\includegraphics[width=\cmpimgw]{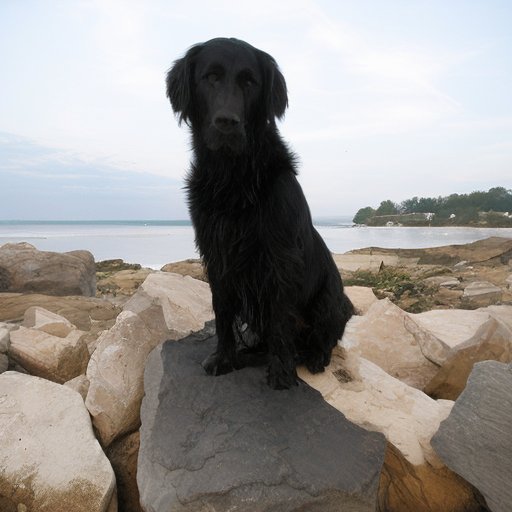}} &
        \adjustbox{valign=c}{\includegraphics[width=\cmpimgw]{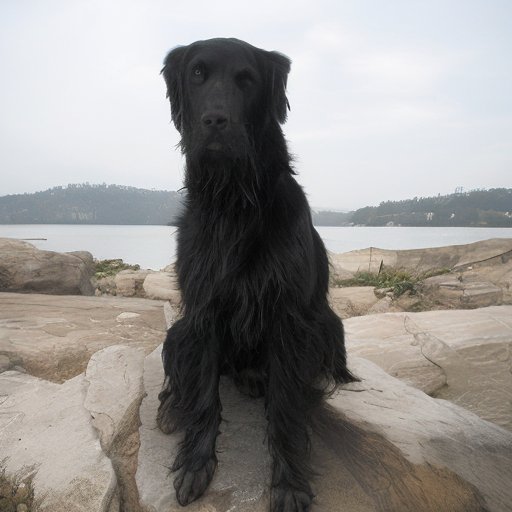}} &
        \adjustbox{valign=c}{\includegraphics[width=\cmpimgw]{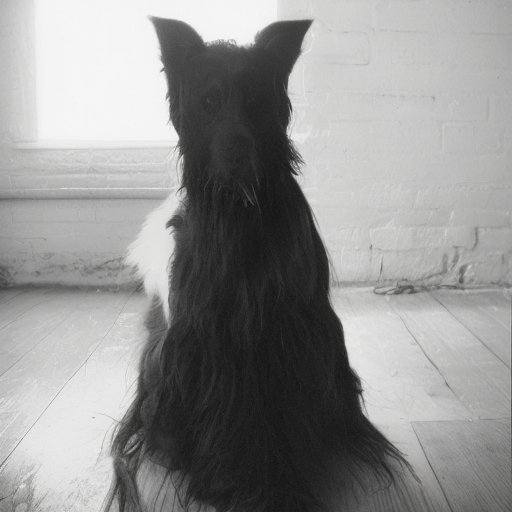}} &
        \adjustbox{valign=c}{\includegraphics[width=\cmpimgw]{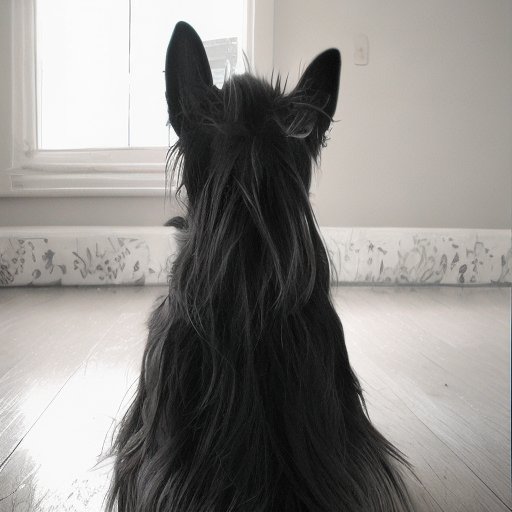}} &
        \adjustbox{valign=c}{\includegraphics[width=\cmpimgw]{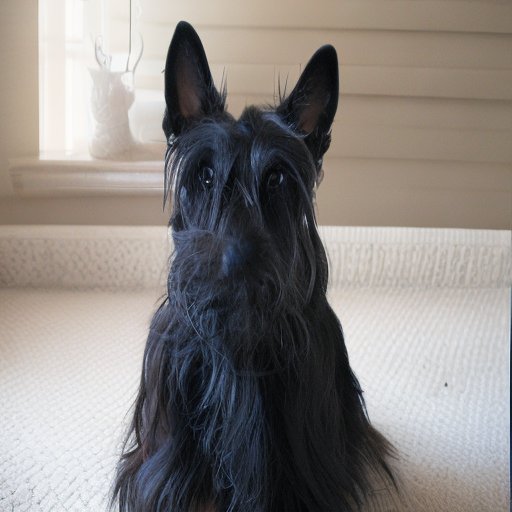}} &
        \adjustbox{valign=c}{\includegraphics[width=\cmpimgw]{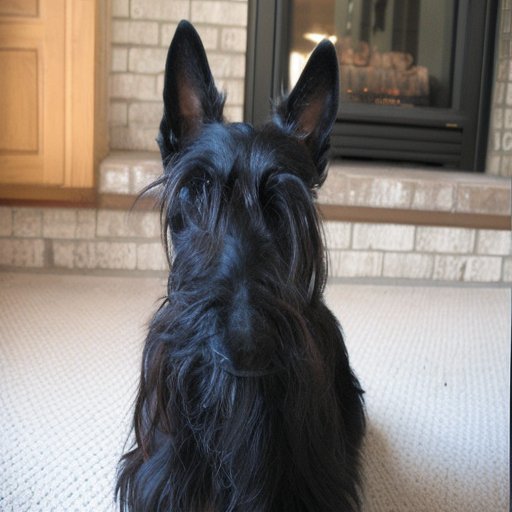}} &
        \adjustbox{valign=c}{\includegraphics[width=\cmpimgw]{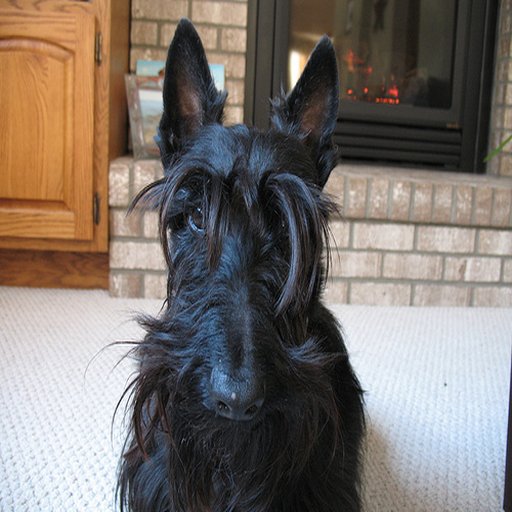}}
        \\[\cmprowsep]

        \adjustbox{valign=c}{\makebox[\cmplabelw][r]{\raisebox{.25\height}{DiffMorpher}}} &
        \adjustbox{valign=c}{\includegraphics[width=\cmpimgw]{figs/morphs_jpeg_only_q85/slerp/\otherMethodsFigPairAppendix/frame_000.jpg}} &
        \adjustbox{valign=c}{\includegraphics[width=\cmpimgw]{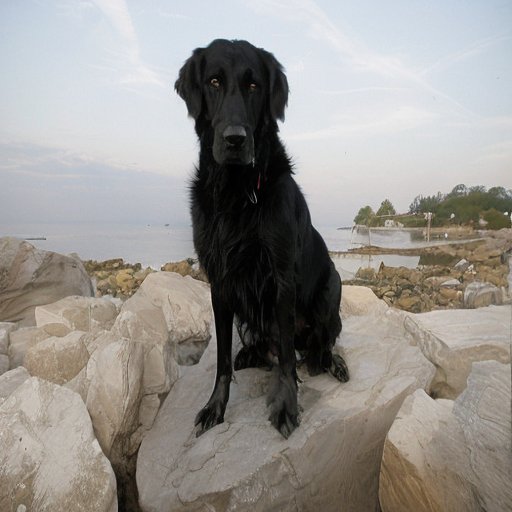}} &
        \adjustbox{valign=c}{\includegraphics[width=\cmpimgw]{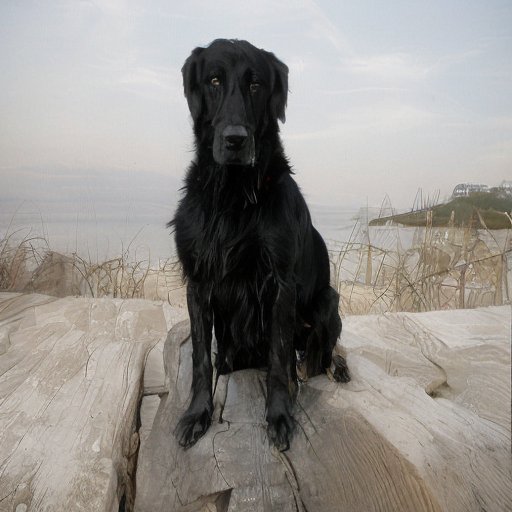}} &
        \adjustbox{valign=c}{\includegraphics[width=\cmpimgw]{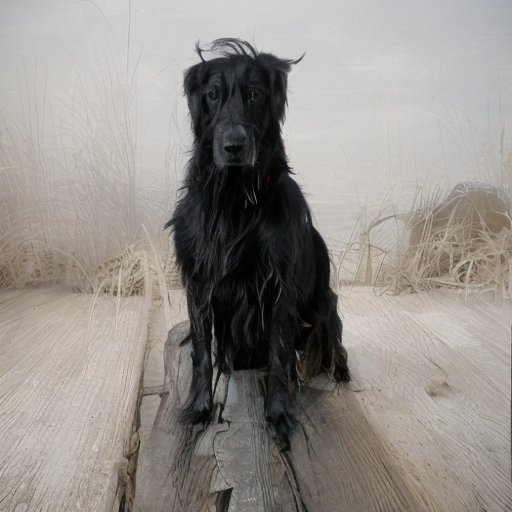}} &
        \adjustbox{valign=c}{\includegraphics[width=\cmpimgw]{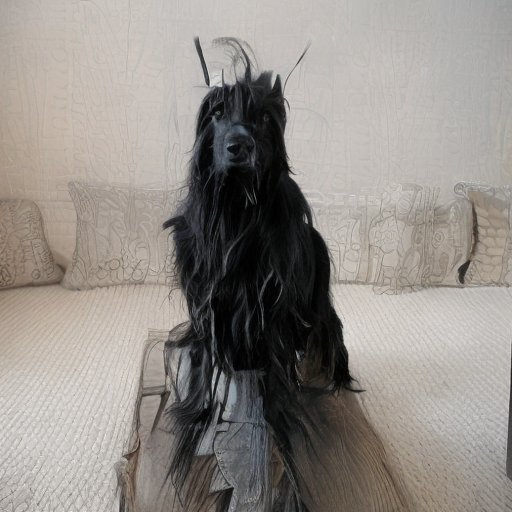}} &
        \adjustbox{valign=c}{\includegraphics[width=\cmpimgw]{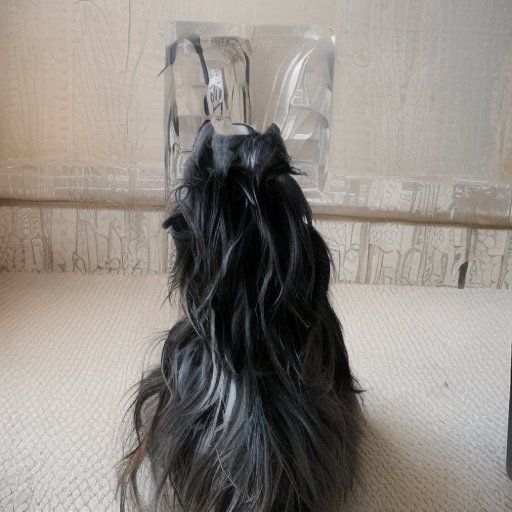}} &
        \adjustbox{valign=c}{\includegraphics[width=\cmpimgw]{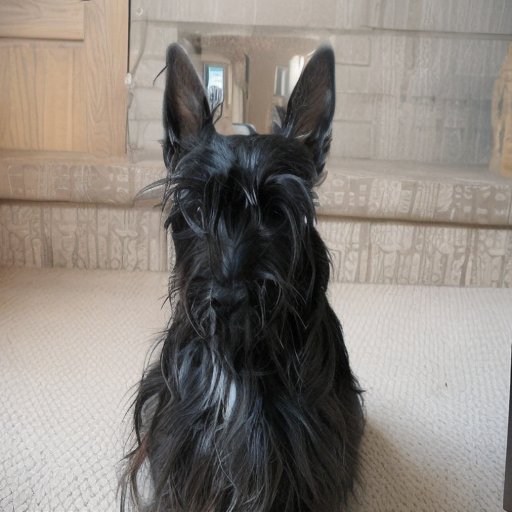}} &
        \adjustbox{valign=c}{\includegraphics[width=\cmpimgw]{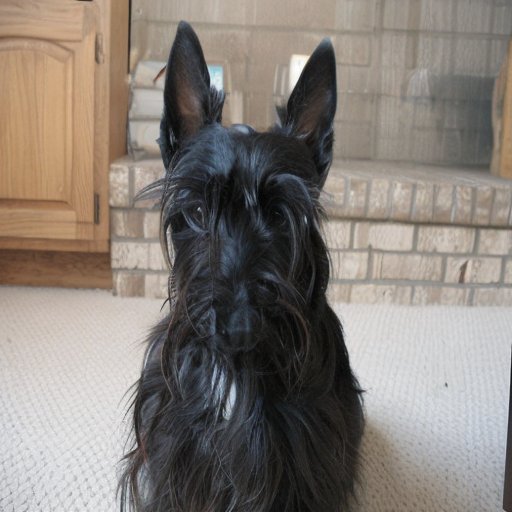}} &
        \adjustbox{valign=c}{\includegraphics[width=\cmpimgw]{figs/morphs_jpeg_only_q85/slerp/\otherMethodsFigPairAppendix/frame_016.jpg}}
        \\[\cmprowsep]

        \adjustbox{valign=c}{\makebox[\cmplabelw][r]{\raisebox{.25\height}{GeoMorph}}} &
        \adjustbox{valign=c}{\includegraphics[width=\cmpimgw]{figs/morphs_jpeg_only_q85/slerp/\otherMethodsFigPairAppendix/frame_000.jpg}} &
        \adjustbox{valign=c}{\includegraphics[width=\cmpimgw]{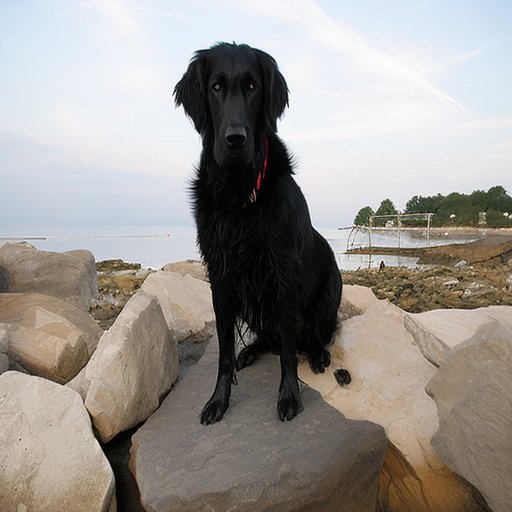}} &
        \adjustbox{valign=c}{\includegraphics[width=\cmpimgw]{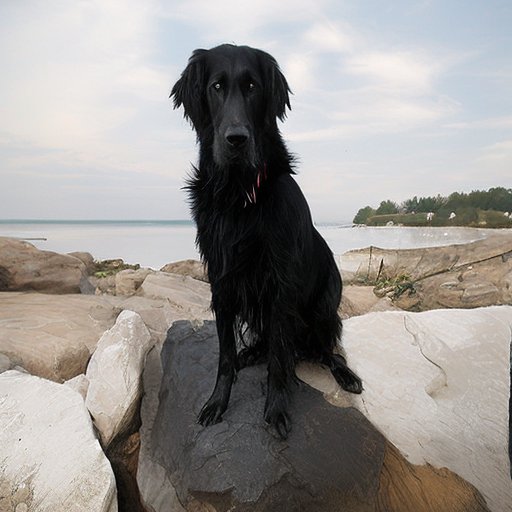}} &
        \adjustbox{valign=c}{\includegraphics[width=\cmpimgw]{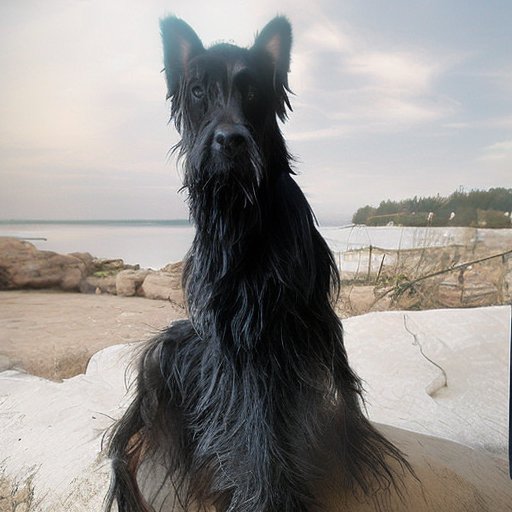}} &
        \adjustbox{valign=c}{\includegraphics[width=\cmpimgw]{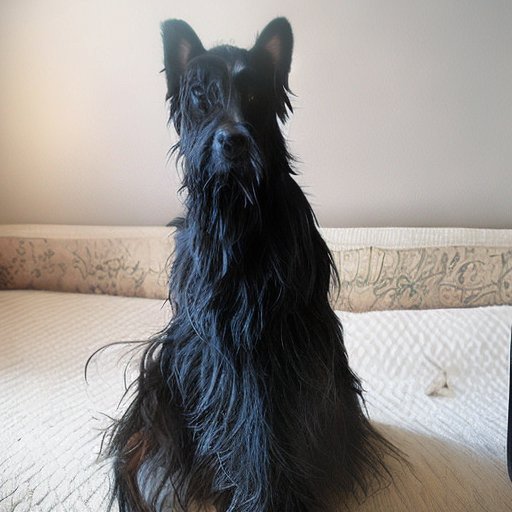}} &
        \adjustbox{valign=c}{\includegraphics[width=\cmpimgw]{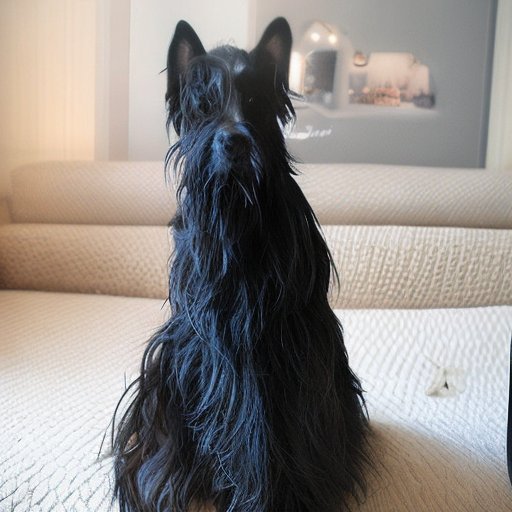}} &
        \adjustbox{valign=c}{\includegraphics[width=\cmpimgw]{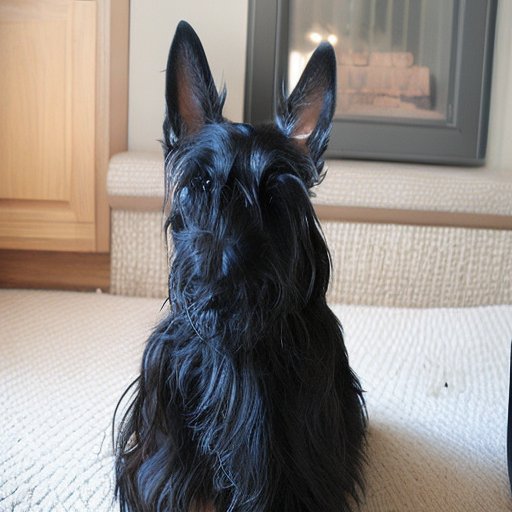}} &
        \adjustbox{valign=c}{\includegraphics[width=\cmpimgw]{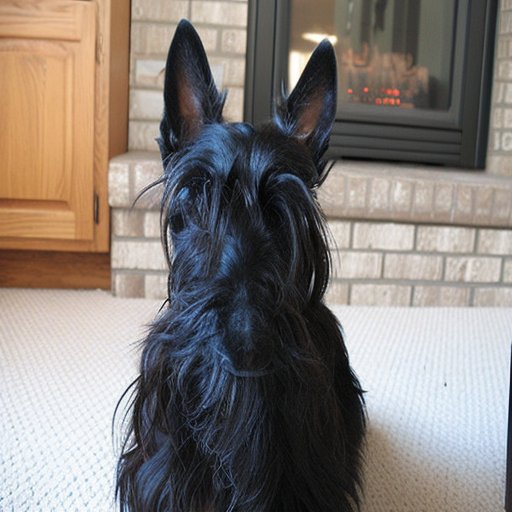}} &
        \adjustbox{valign=c}{\includegraphics[width=\cmpimgw]{figs/morphs_jpeg_only_q85/slerp/\otherMethodsFigPairAppendix/frame_016.jpg}}
        \\[\cmprowsep]

        \adjustbox{valign=c}{\makebox[\cmplabelw][r]{\raisebox{.25\height}{IMPUS}}} &
        \adjustbox{valign=c}{\includegraphics[width=\cmpimgw]{figs/morphs_jpeg_only_q85/slerp/\otherMethodsFigPairAppendix/frame_000.jpg}} &
        \adjustbox{valign=c}{\includegraphics[width=\cmpimgw]{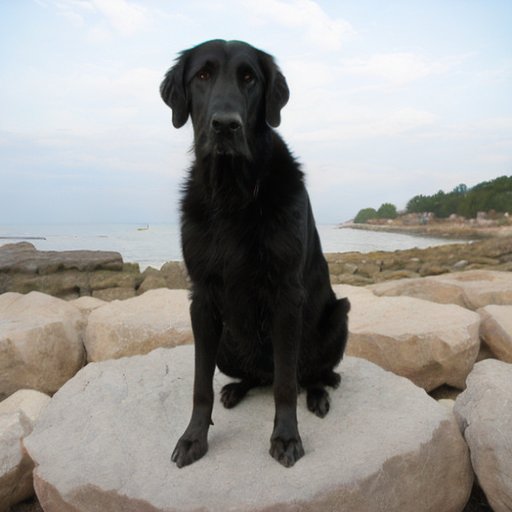}} &
        \adjustbox{valign=c}{\includegraphics[width=\cmpimgw]{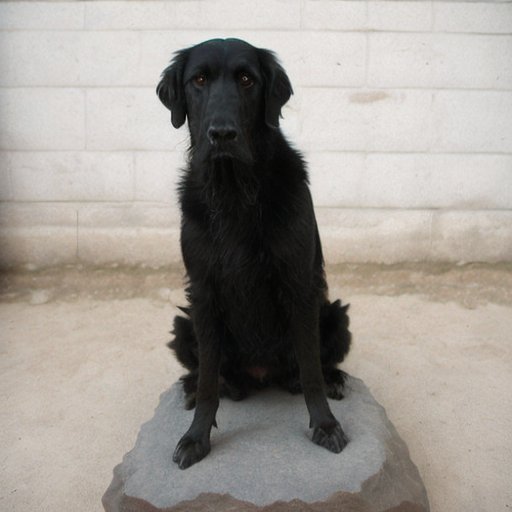}} &
        \adjustbox{valign=c}{\includegraphics[width=\cmpimgw]{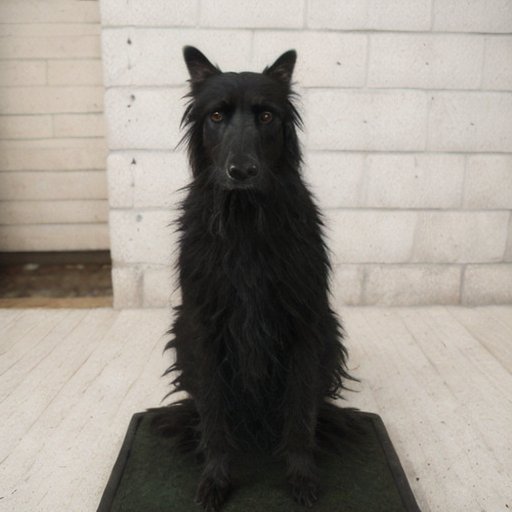}} &
        \adjustbox{valign=c}{\includegraphics[width=\cmpimgw]{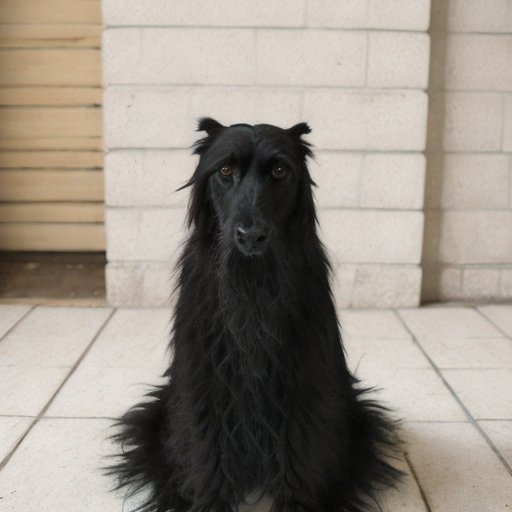}} &
        \adjustbox{valign=c}{\includegraphics[width=\cmpimgw]{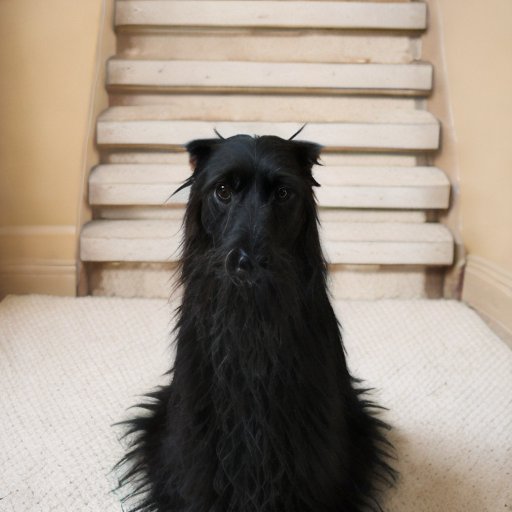}} &
        \adjustbox{valign=c}{\includegraphics[width=\cmpimgw]{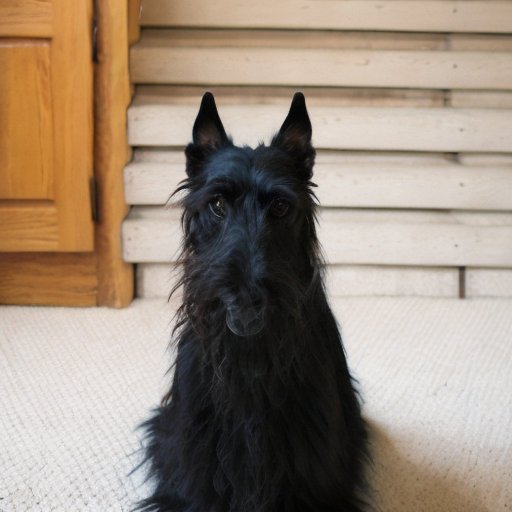}} &
        \adjustbox{valign=c}{\includegraphics[width=\cmpimgw]{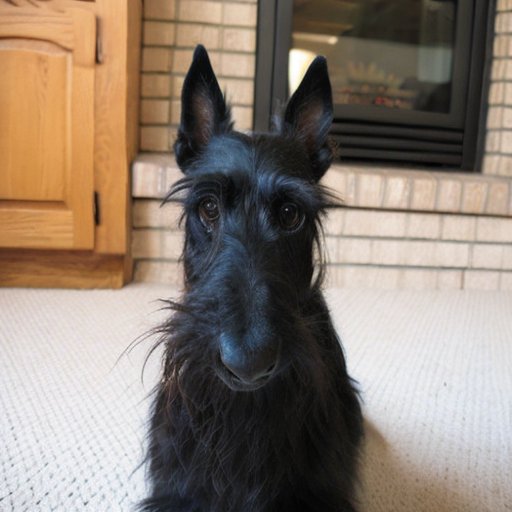}} &
        \adjustbox{valign=c}{\includegraphics[width=\cmpimgw]{figs/morphs_jpeg_only_q85/slerp/\otherMethodsFigPairAppendix/frame_016.jpg}}
        \\[\cmprowsep]

        \adjustbox{valign=c}{\makebox[\cmplabelw][r]{\raisebox{.25\height}{FreeMorph}}} &
        \adjustbox{valign=c}{\includegraphics[width=\cmpimgw]{figs/morphs_jpeg_only_q85/slerp/\otherMethodsFigPairAppendix/frame_000.jpg}} &
        \adjustbox{valign=c}{\includegraphics[width=\cmpimgw]{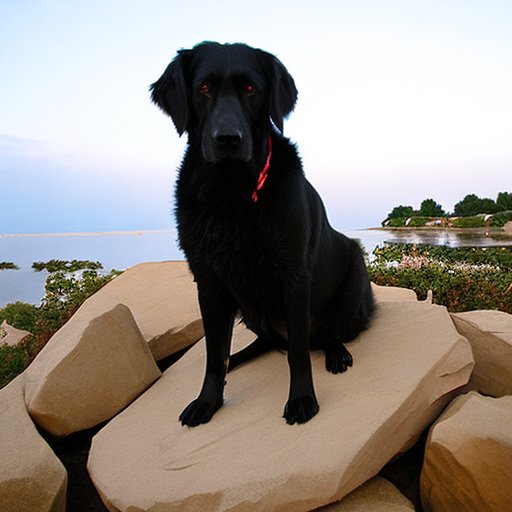}} &
        \adjustbox{valign=c}{\includegraphics[width=\cmpimgw]{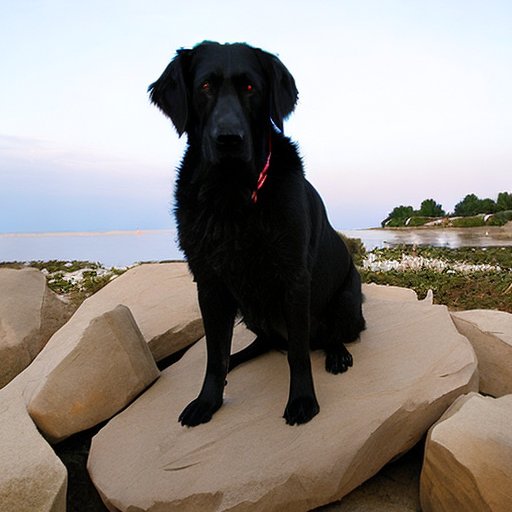}} &
        \adjustbox{valign=c}{\includegraphics[width=\cmpimgw]{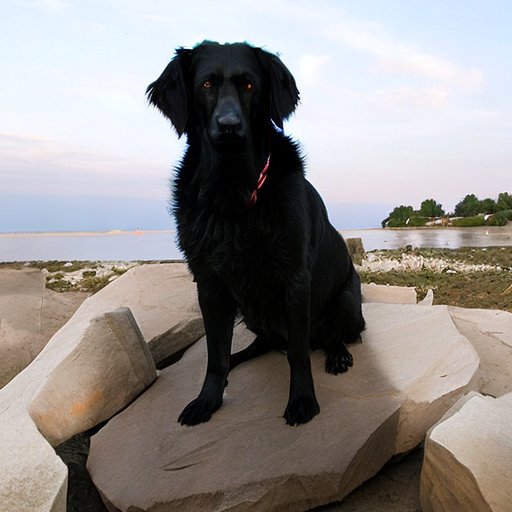}} &
        \adjustbox{valign=c}{\includegraphics[width=\cmpimgw]{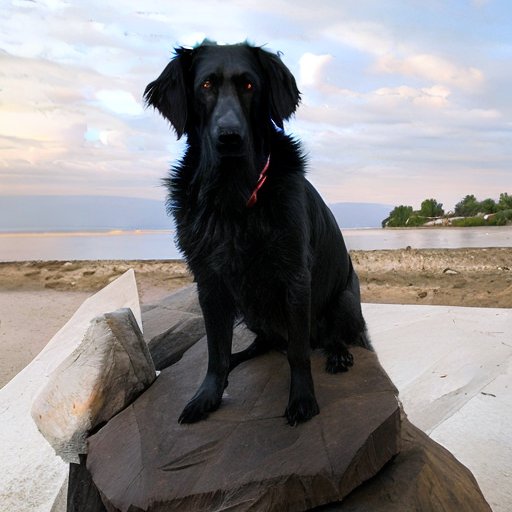}} &
        \adjustbox{valign=c}{\includegraphics[width=\cmpimgw]{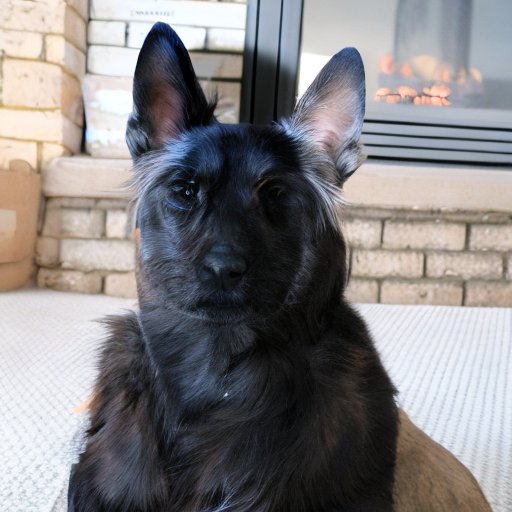}} &
        \adjustbox{valign=c}{\includegraphics[width=\cmpimgw]{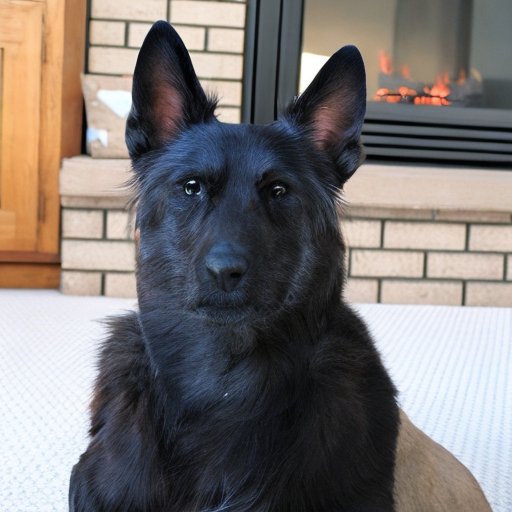}} &
        \adjustbox{valign=c}{\includegraphics[width=\cmpimgw]{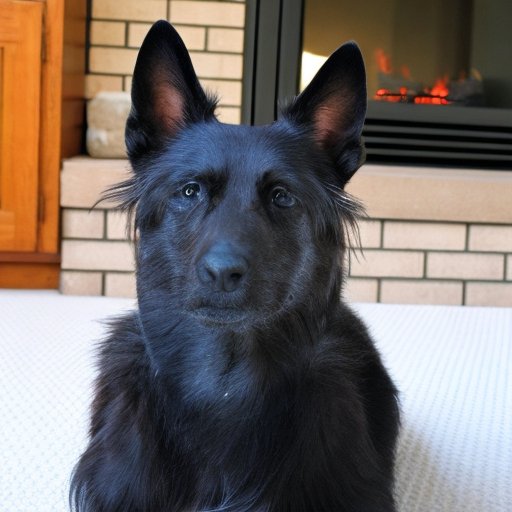}} &
        \adjustbox{valign=c}{\includegraphics[width=\cmpimgw]{figs/morphs_jpeg_only_q85/slerp/\otherMethodsFigPairAppendix/frame_016.jpg}}
        \\[\cmprowsep]

        \adjustbox{valign=c}{\makebox[\cmplabelw][r]{\raisebox{.25\height}{Ours}}} &
        \adjustbox{valign=c}{\includegraphics[width=\cmpimgw]{figs/morphs_jpeg_only_q85/slerp/\otherMethodsFigPairAppendix/frame_000.jpg}} &
        \adjustbox{valign=c}{\includegraphics[width=\cmpimgw]{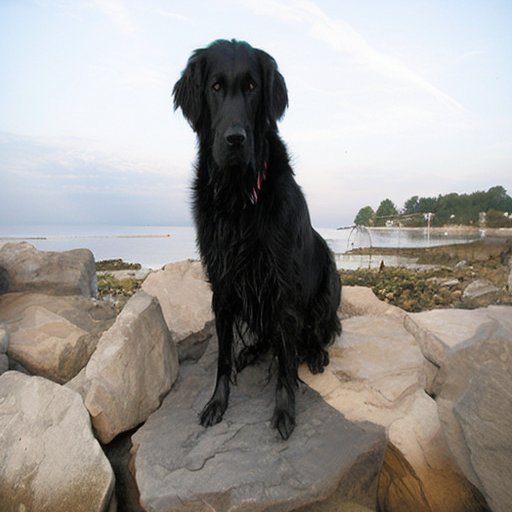}} &
        \adjustbox{valign=c}{\includegraphics[width=\cmpimgw]{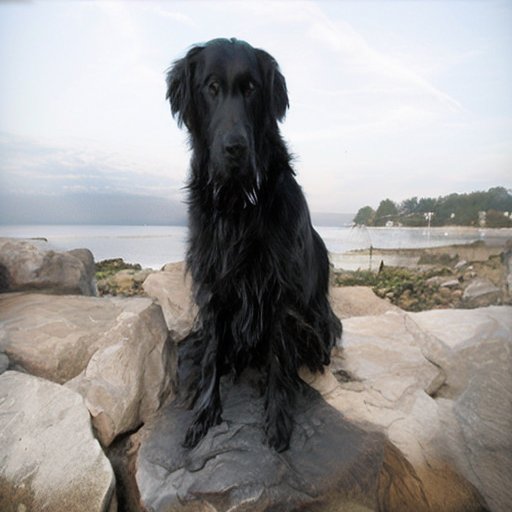}} &
        \adjustbox{valign=c}{\includegraphics[width=\cmpimgw]{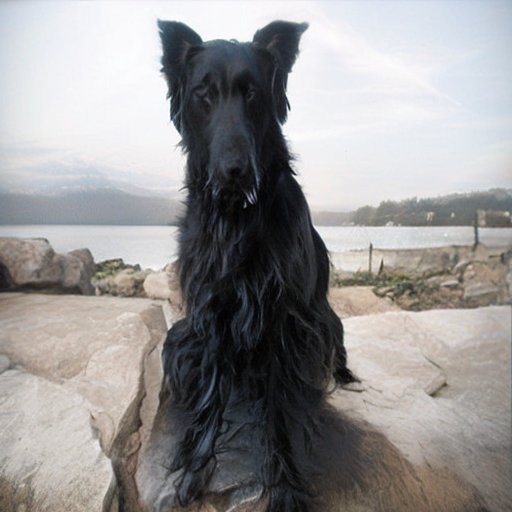}} &
        \adjustbox{valign=c}{\includegraphics[width=\cmpimgw]{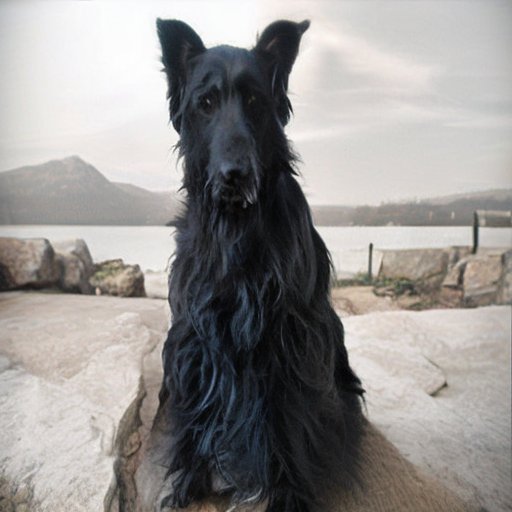}} &
        \adjustbox{valign=c}{\includegraphics[width=\cmpimgw]{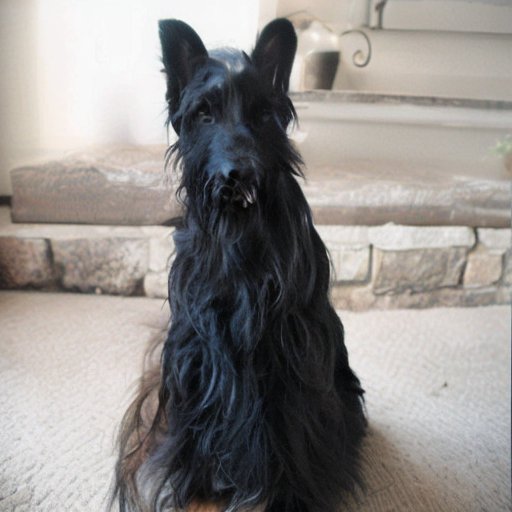}} &
        \adjustbox{valign=c}{\includegraphics[width=\cmpimgw]{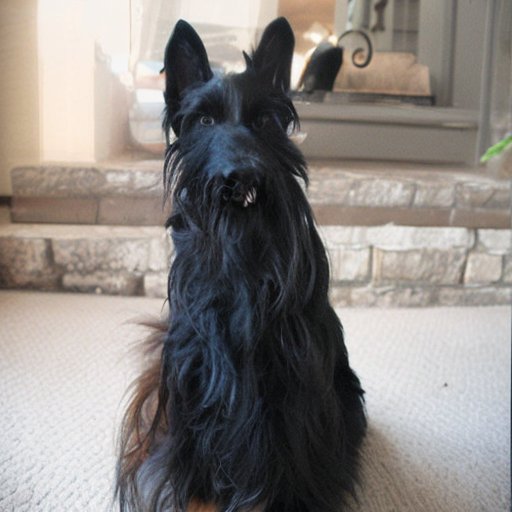}} &
        \adjustbox{valign=c}{\includegraphics[width=\cmpimgw]{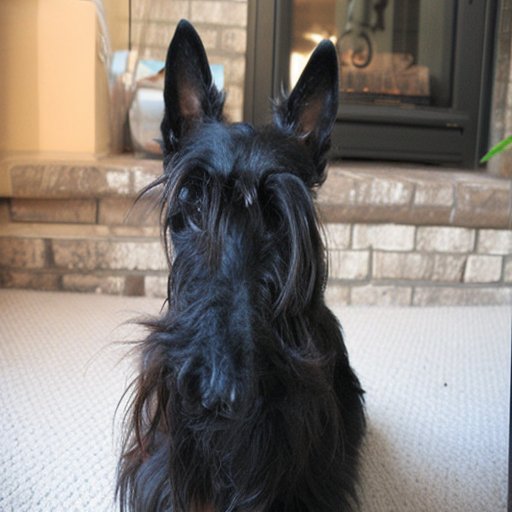}} &
        \adjustbox{valign=c}{\includegraphics[width=\cmpimgw]{figs/morphs_jpeg_only_q85/slerp/\otherMethodsFigPairAppendix/frame_016.jpg}}
        \\[\cmprowsep]

    \end{tabular}%
    }
    \caption{\textbf{Additional qualitative comparison on another representative pair.} The same comparison as in Fig.~\ref{fig:qual_comp}, shown here for a different representative pair. Our approach yields smoother transitions while maintaining intermediate frames that remain more consistent with the endpoints. We show 7 intermediate frames.}
    \label{fig:qual_comp_appendix}
\end{figure*}


\begin{figure*}[t]
    \centering
    \resizebox{\textwidth}{!}{%
    \begin{tabular}{
        @{}c@{\hspace{\cmplabelsep}}
        c@{\hspace{\cmpendptsep}}
        c@{}c@{}c@{}c@{}c@{}c@{}c@{\hspace{\cmpendptsep}}
        c@{}@{}
    }

        \adjustbox{valign=c}{\makebox[\cmplabelw][r]{\raisebox{.25\height}{SLERP}}} &
        \adjustbox{valign=c}{\includegraphics[width=\cmpimgw]{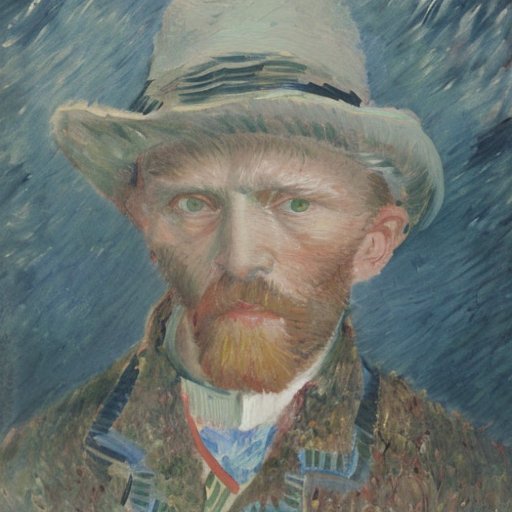}} &
        \adjustbox{valign=c}{\includegraphics[width=\cmpimgw]{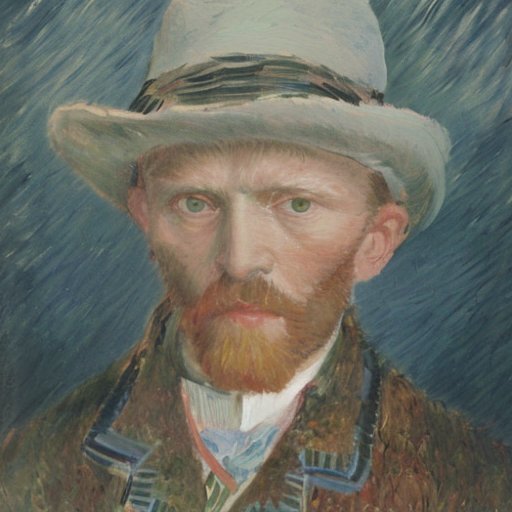}} &
        \adjustbox{valign=c}{\includegraphics[width=\cmpimgw]{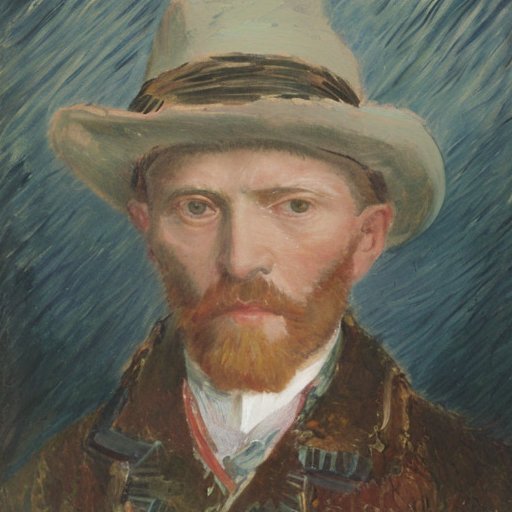}} &
        \adjustbox{valign=c}{\includegraphics[width=\cmpimgw]{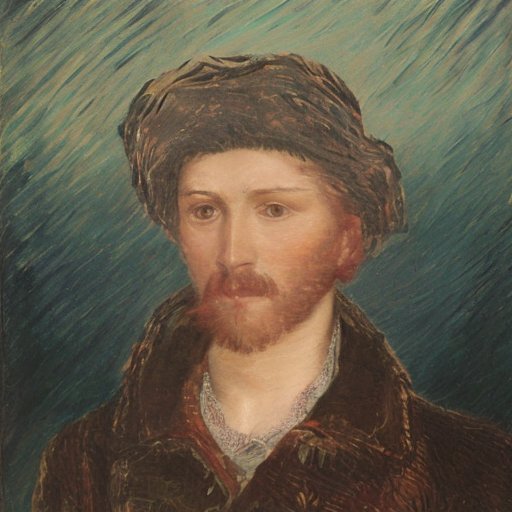}} &
        \adjustbox{valign=c}{\includegraphics[width=\cmpimgw]{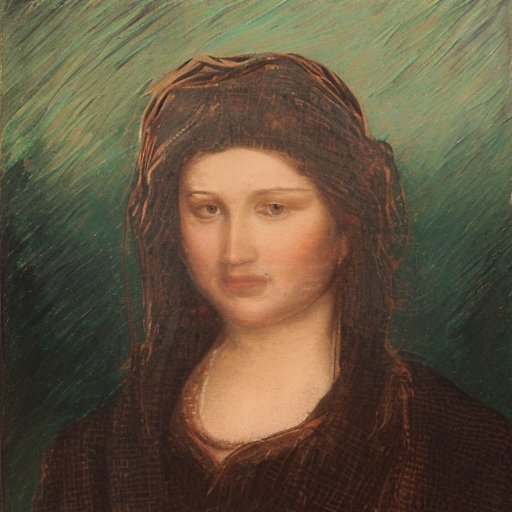}} &
        \adjustbox{valign=c}{\includegraphics[width=\cmpimgw]{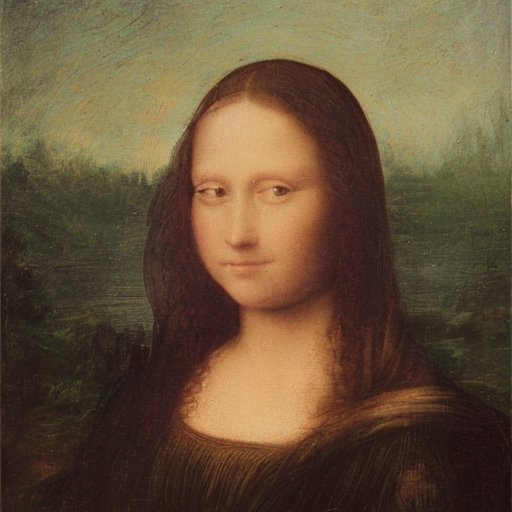}} &
        \adjustbox{valign=c}{\includegraphics[width=\cmpimgw]{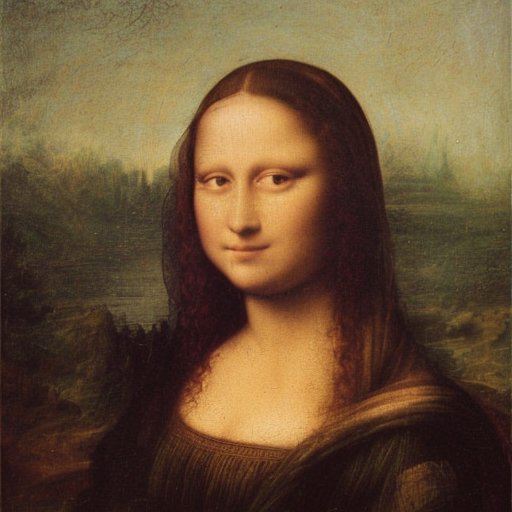}} &
        \adjustbox{valign=c}{\includegraphics[width=\cmpimgw]{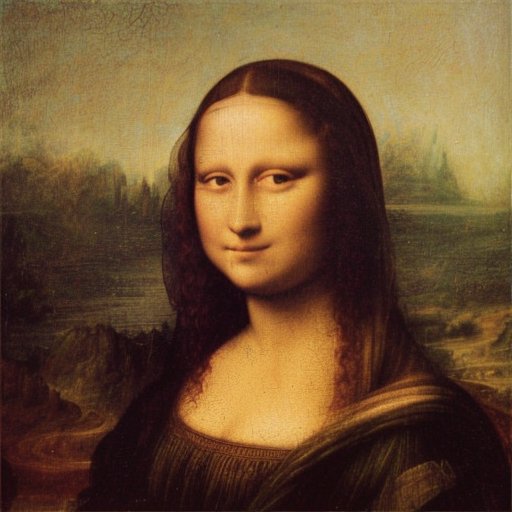}} &
        \adjustbox{valign=c}{\includegraphics[width=\cmpimgw]{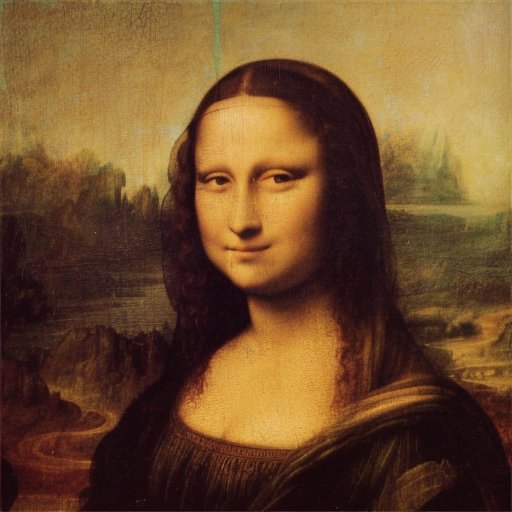}}
        \\[\cmprowsep]

        \adjustbox{valign=c}{\makebox[\cmplabelw][r]{\raisebox{.25\height}{DiffMorpher}}} &
        \adjustbox{valign=c}{\includegraphics[width=\cmpimgw]{figs/morphs_jpeg_only_q85/slerp/\otherMethodsFigPairAppendixA/frame_000.jpg}} &
        \adjustbox{valign=c}{\includegraphics[width=\cmpimgw]{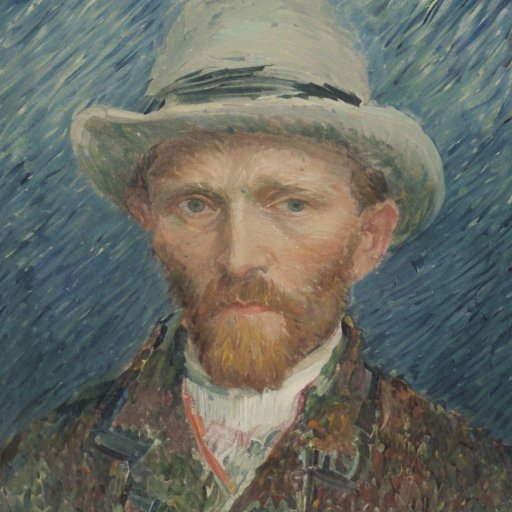}} &
        \adjustbox{valign=c}{\includegraphics[width=\cmpimgw]{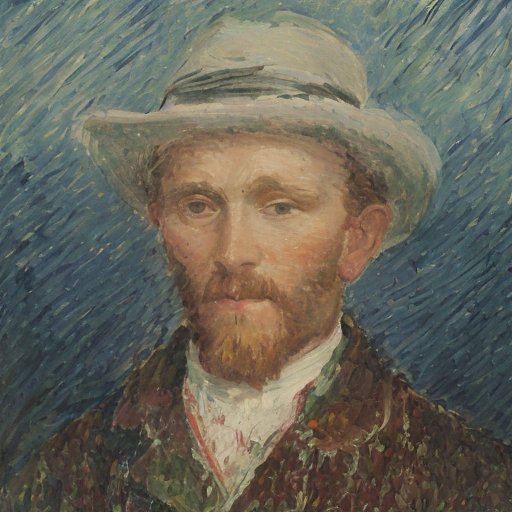}} &
        \adjustbox{valign=c}{\includegraphics[width=\cmpimgw]{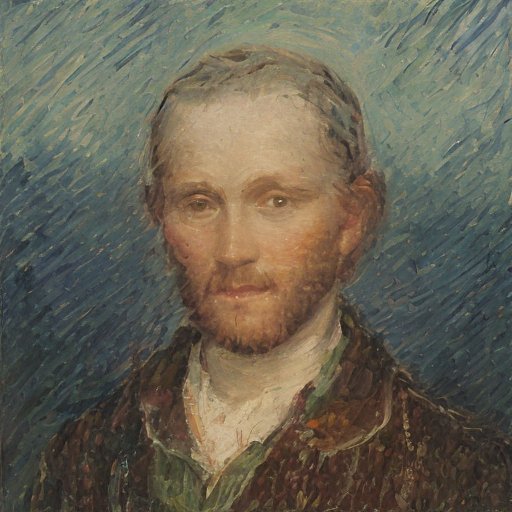}} &
        \adjustbox{valign=c}{\includegraphics[width=\cmpimgw]{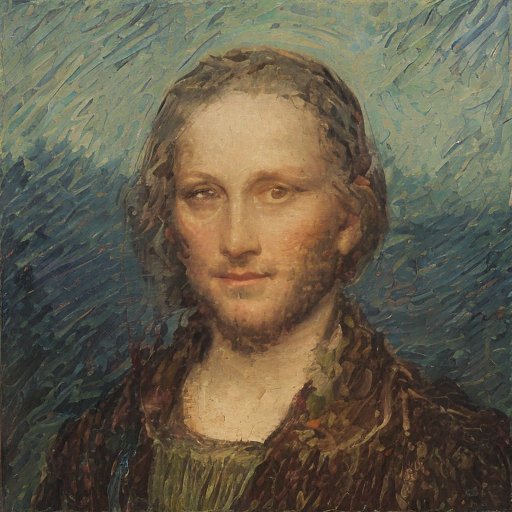}} &
        \adjustbox{valign=c}{\includegraphics[width=\cmpimgw]{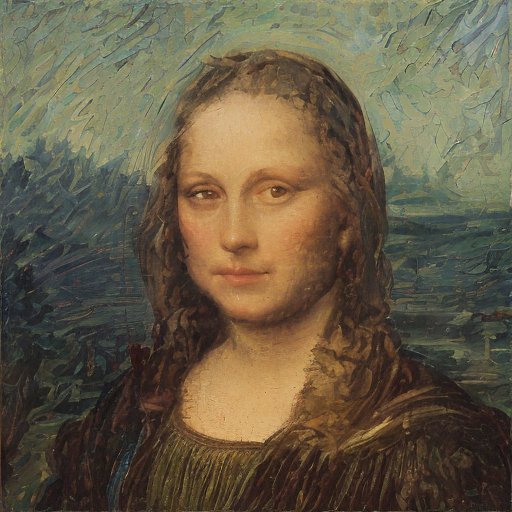}} &
        \adjustbox{valign=c}{\includegraphics[width=\cmpimgw]{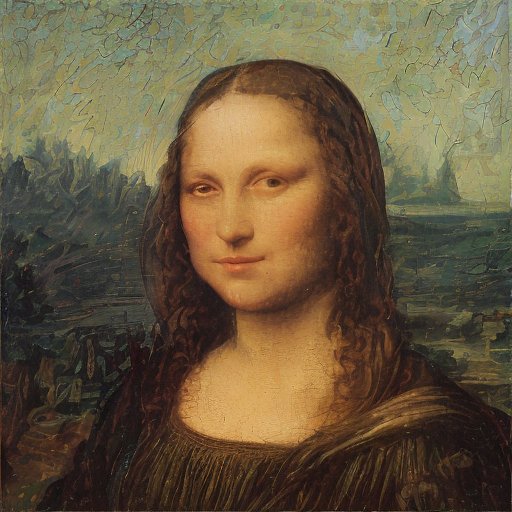}} &
        \adjustbox{valign=c}{\includegraphics[width=\cmpimgw]{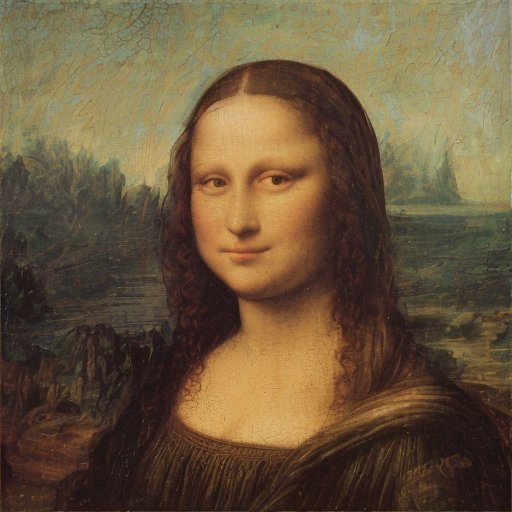}} &
        \adjustbox{valign=c}{\includegraphics[width=\cmpimgw]{figs/morphs_jpeg_only_q85/slerp/\otherMethodsFigPairAppendixA/frame_016.jpg}}
        \\[\cmprowsep]

        \adjustbox{valign=c}{\makebox[\cmplabelw][r]{\raisebox{.25\height}{GeoMorph}}} &
        \adjustbox{valign=c}{\includegraphics[width=\cmpimgw]{figs/morphs_jpeg_only_q85/slerp/\otherMethodsFigPairAppendixA/frame_000.jpg}} &
        \adjustbox{valign=c}{\includegraphics[width=\cmpimgw]{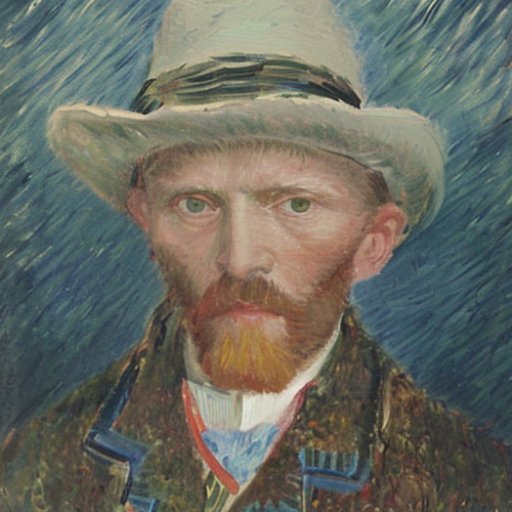}} &
        \adjustbox{valign=c}{\includegraphics[width=\cmpimgw]{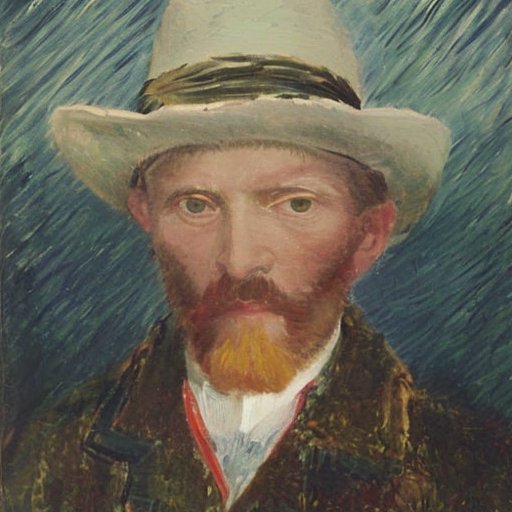}} &
        \adjustbox{valign=c}{\includegraphics[width=\cmpimgw]{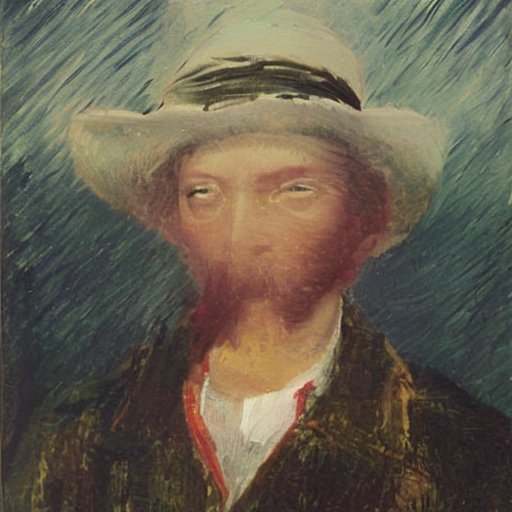}} &
        \adjustbox{valign=c}{\includegraphics[width=\cmpimgw]{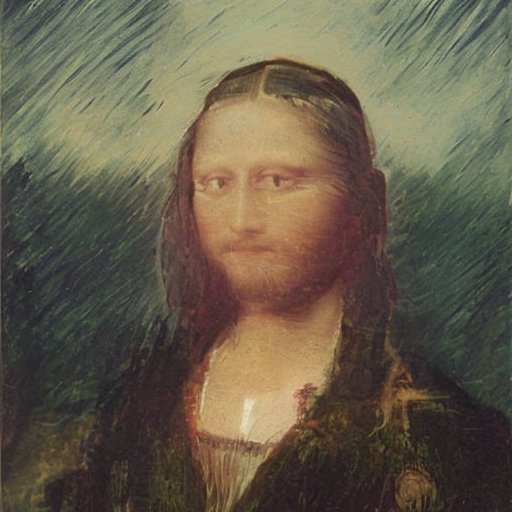}} &
        \adjustbox{valign=c}{\includegraphics[width=\cmpimgw]{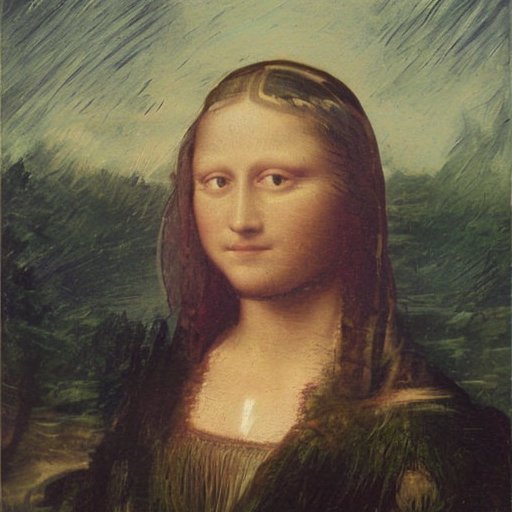}} &
        \adjustbox{valign=c}{\includegraphics[width=\cmpimgw]{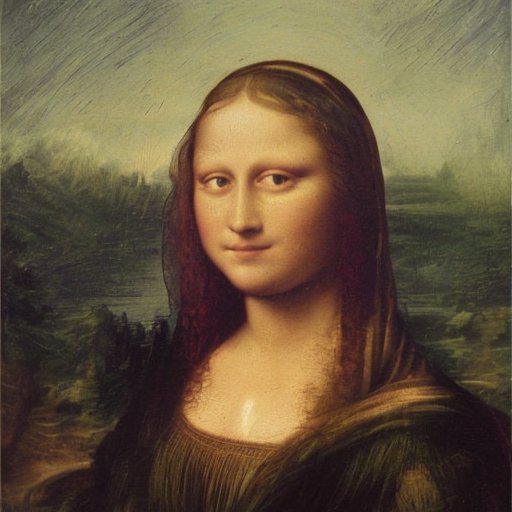}} &
        \adjustbox{valign=c}{\includegraphics[width=\cmpimgw]{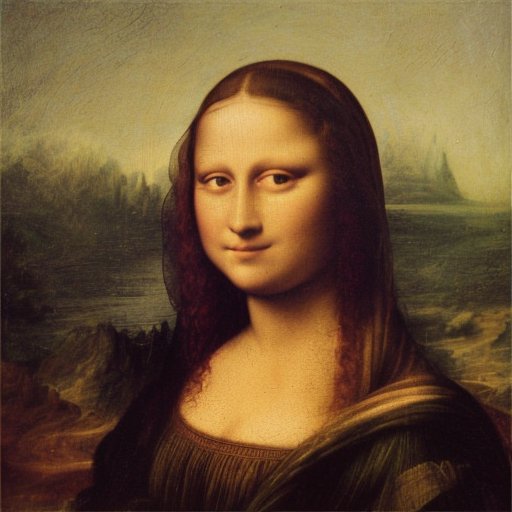}} &
        \adjustbox{valign=c}{\includegraphics[width=\cmpimgw]{figs/morphs_jpeg_only_q85/slerp/\otherMethodsFigPairAppendixA/frame_016.jpg}}
        \\[\cmprowsep]

        \adjustbox{valign=c}{\makebox[\cmplabelw][r]{\raisebox{.25\height}{IMPUS}}} &
        \adjustbox{valign=c}{\includegraphics[width=\cmpimgw]{figs/morphs_jpeg_only_q85/slerp/\otherMethodsFigPairAppendixA/frame_000.jpg}} &
        \adjustbox{valign=c}{\includegraphics[width=\cmpimgw]{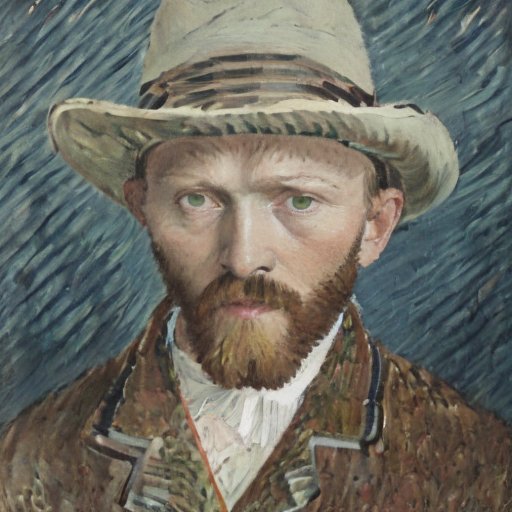}} &
        \adjustbox{valign=c}{\includegraphics[width=\cmpimgw]{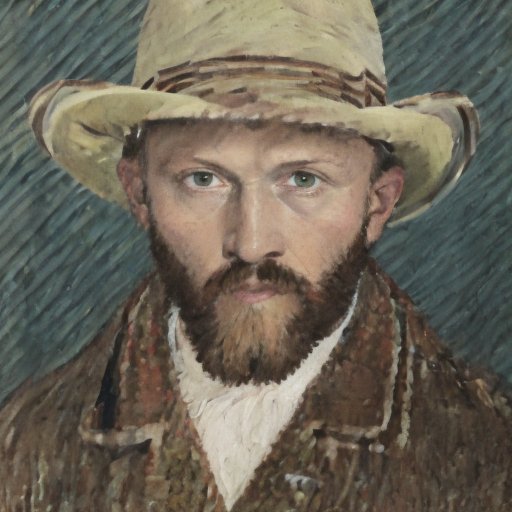}} &
        \adjustbox{valign=c}{\includegraphics[width=\cmpimgw]{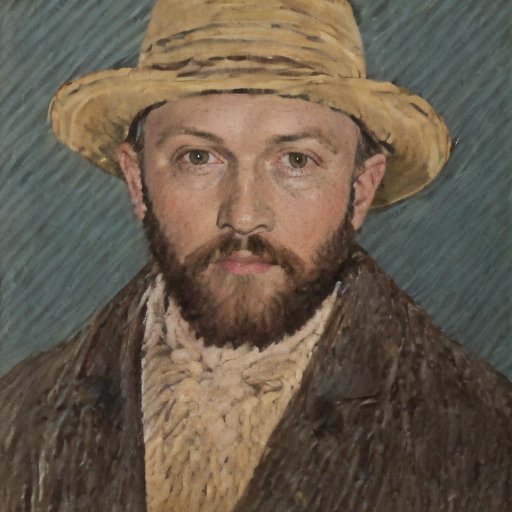}} &
        \adjustbox{valign=c}{\includegraphics[width=\cmpimgw]{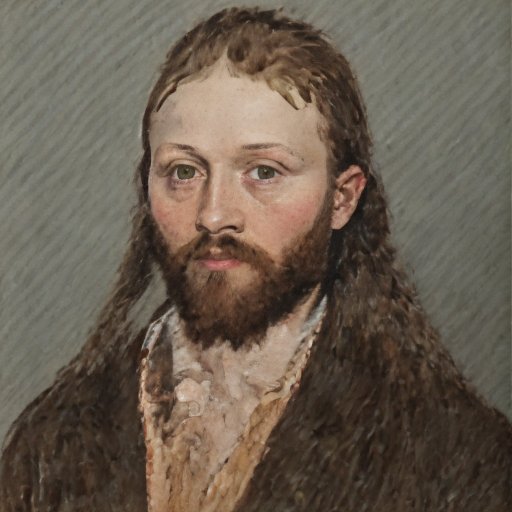}} &
        \adjustbox{valign=c}{\includegraphics[width=\cmpimgw]{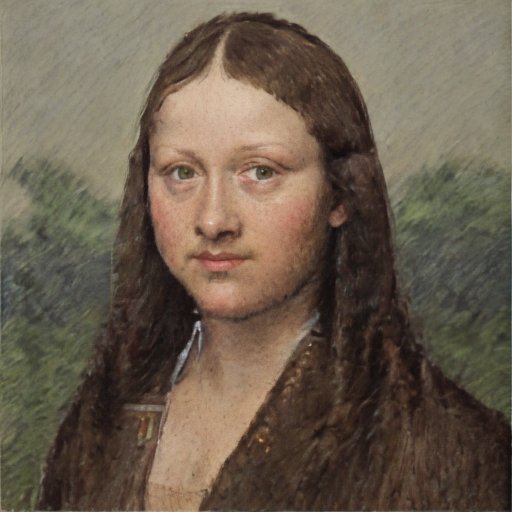}} &
        \adjustbox{valign=c}{\includegraphics[width=\cmpimgw]{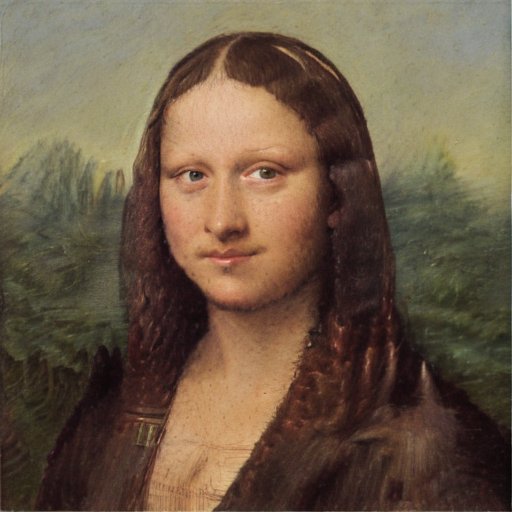}} &
        \adjustbox{valign=c}{\includegraphics[width=\cmpimgw]{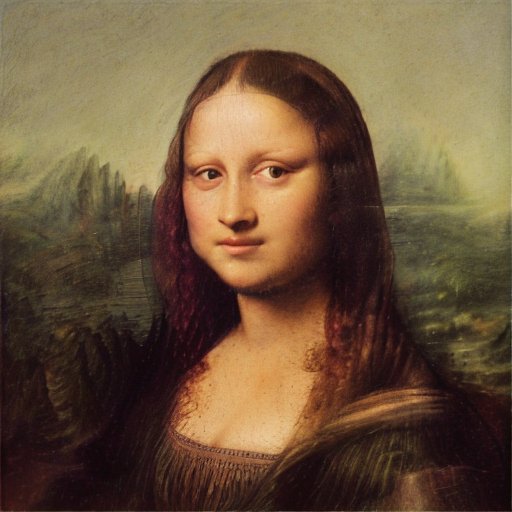}} &
        \adjustbox{valign=c}{\includegraphics[width=\cmpimgw]{figs/morphs_jpeg_only_q85/slerp/\otherMethodsFigPairAppendixA/frame_016.jpg}}
        \\[\cmprowsep]

        \adjustbox{valign=c}{\makebox[\cmplabelw][r]{\raisebox{.25\height}{FreeMorph}}} &
        \adjustbox{valign=c}{\includegraphics[width=\cmpimgw]{figs/morphs_jpeg_only_q85/slerp/\otherMethodsFigPairAppendixA/frame_000.jpg}} &
        \adjustbox{valign=c}{\includegraphics[width=\cmpimgw]{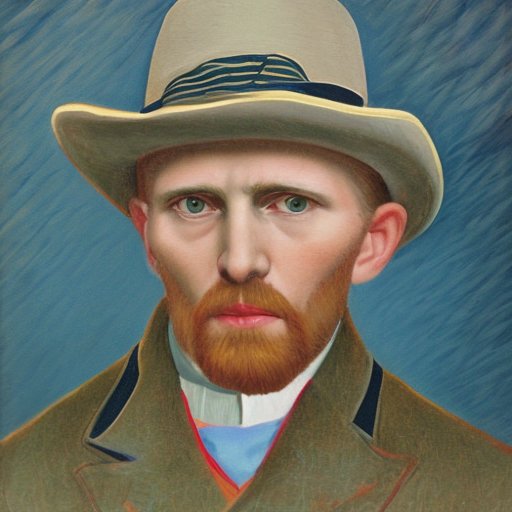}} &
        \adjustbox{valign=c}{\includegraphics[width=\cmpimgw]{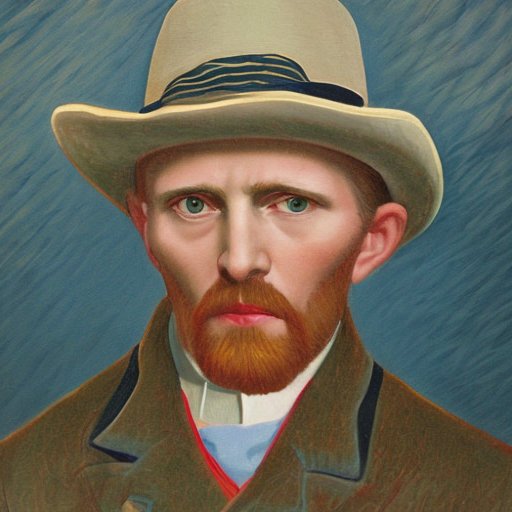}} &
        \adjustbox{valign=c}{\includegraphics[width=\cmpimgw]{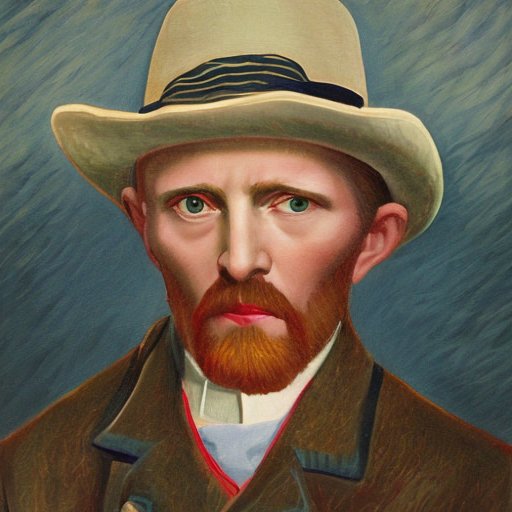}} &
        \adjustbox{valign=c}{\includegraphics[width=\cmpimgw]{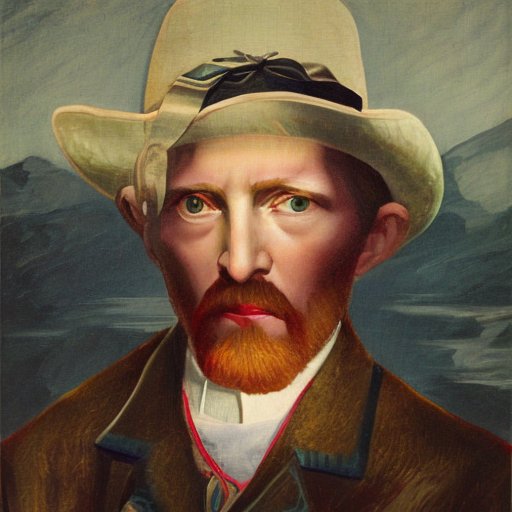}} &
        \adjustbox{valign=c}{\includegraphics[width=\cmpimgw]{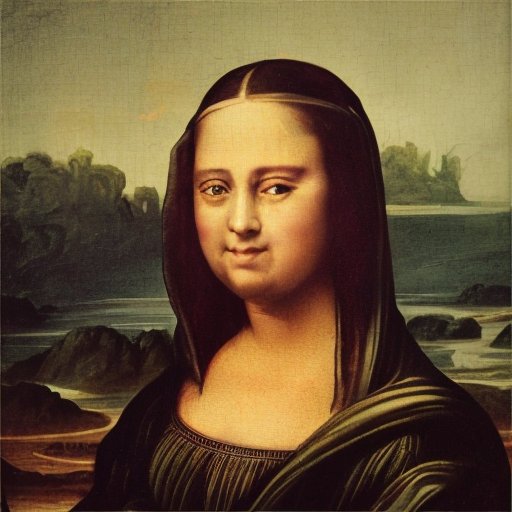}} &
        \adjustbox{valign=c}{\includegraphics[width=\cmpimgw]{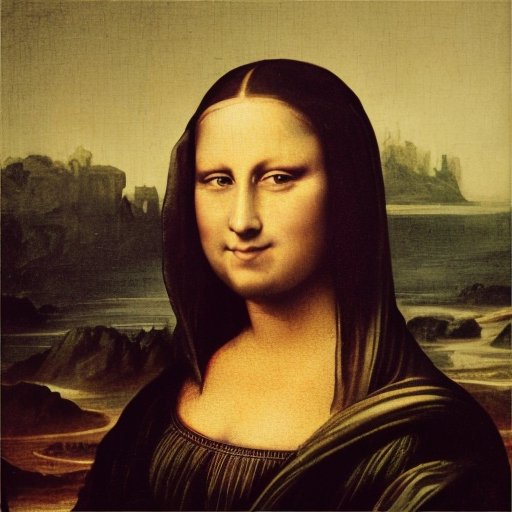}} &
        \adjustbox{valign=c}{\includegraphics[width=\cmpimgw]{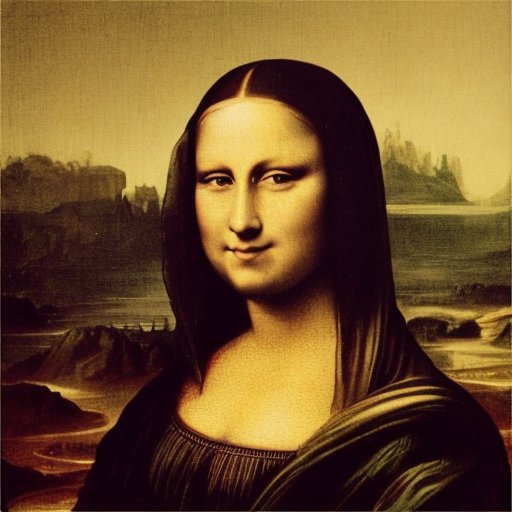}} &
        \adjustbox{valign=c}{\includegraphics[width=\cmpimgw]{figs/morphs_jpeg_only_q85/slerp/\otherMethodsFigPairAppendixA/frame_016.jpg}}
        \\[\cmprowsep]

        \adjustbox{valign=c}{\makebox[\cmplabelw][r]{\raisebox{.25\height}{Ours}}} &
        \adjustbox{valign=c}{\includegraphics[width=\cmpimgw]{figs/morphs_jpeg_only_q85/slerp/\otherMethodsFigPairAppendixA/frame_000.jpg}} &
        \adjustbox{valign=c}{\includegraphics[width=\cmpimgw]{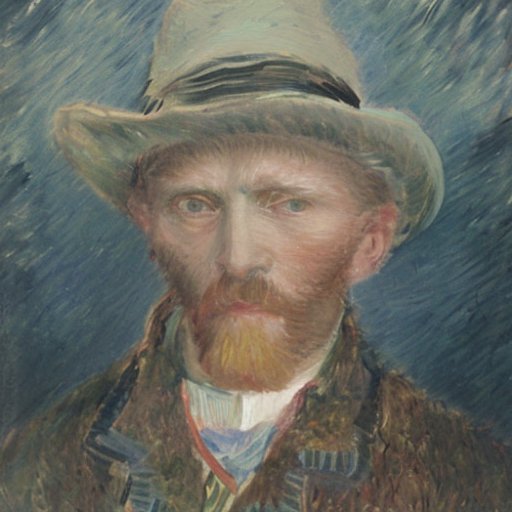}} &
        \adjustbox{valign=c}{\includegraphics[width=\cmpimgw]{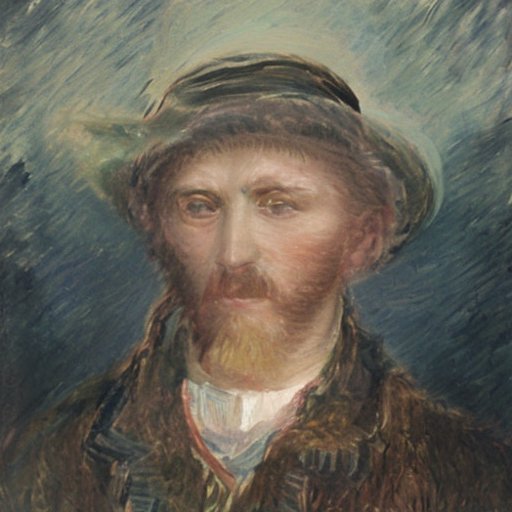}} &
        \adjustbox{valign=c}{\includegraphics[width=\cmpimgw]{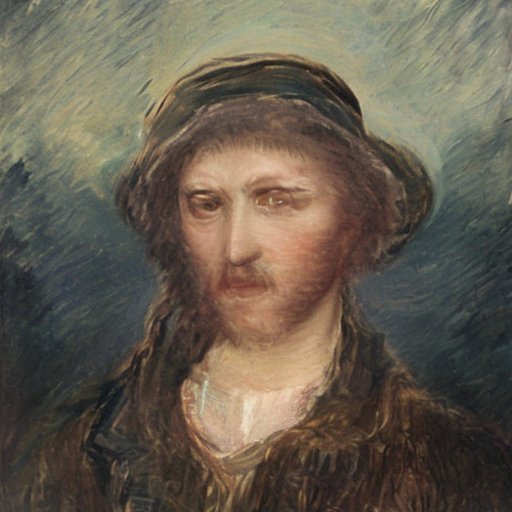}} &
        \adjustbox{valign=c}{\includegraphics[width=\cmpimgw]{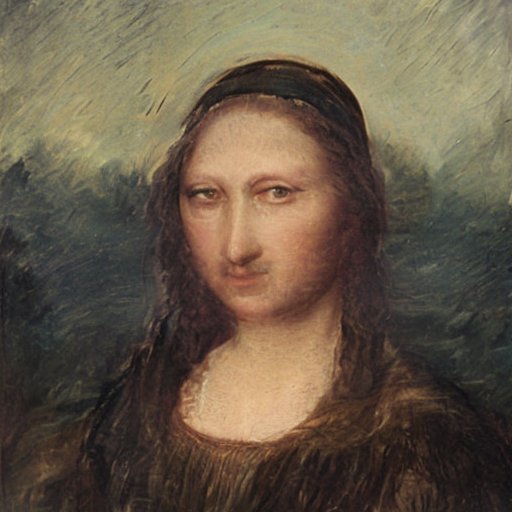}} &
        \adjustbox{valign=c}{\includegraphics[width=\cmpimgw]{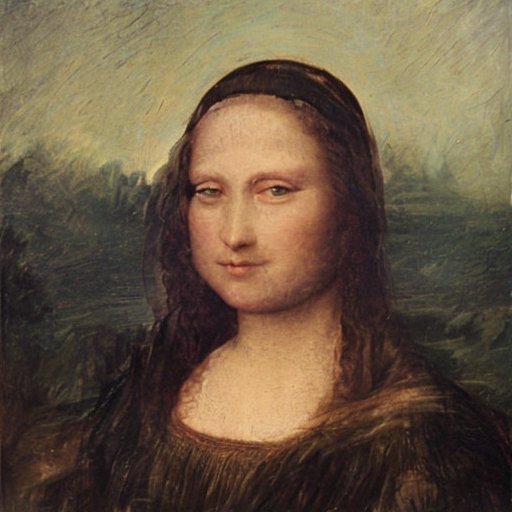}} &
        \adjustbox{valign=c}{\includegraphics[width=\cmpimgw]{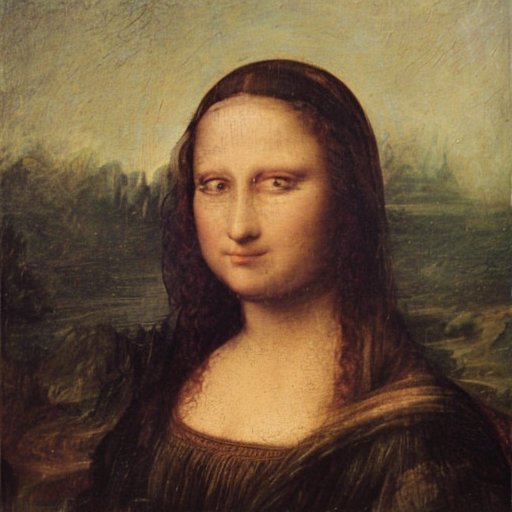}} &
        \adjustbox{valign=c}{\includegraphics[width=\cmpimgw]{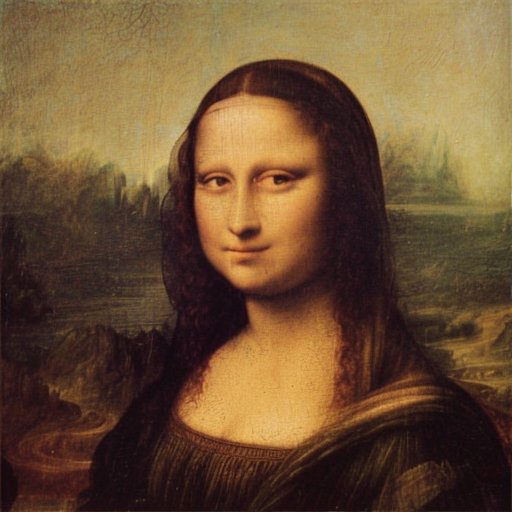}} &
        \adjustbox{valign=c}{\includegraphics[width=\cmpimgw]{figs/morphs_jpeg_only_q85/slerp/\otherMethodsFigPairAppendixA/frame_016.jpg}}
        \\[\cmprowsep]

    \end{tabular}%
    }
    \caption{\textbf{Additional qualitative comparison on another representative pair.} The same comparison as in Fig.~\ref{fig:qual_comp}, shown here for a different representative pair. Our approach yields smoother transitions while maintaining intermediate frames that remain more consistent with the endpoints. We show 7 intermediate frames.}
    \label{fig:qual_comp_appendix2}
\end{figure*}

\begin{figure*}[t]
    \centering
    \resizebox{\textwidth}{!}{%
    \begin{tabular}{
        @{}c@{\hspace{\cmplabelsep}}
        c@{\hspace{\cmpendptsep}}
        c@{}c@{}c@{}c@{}c@{}c@{}c@{\hspace{\cmpendptsep}}
        c@{}@{}
    }

        \adjustbox{valign=c}{\makebox[\cmplabelw][r]{\raisebox{.25\height}{SLERP}}} &
        \adjustbox{valign=c}{\includegraphics[width=\cmpimgw]{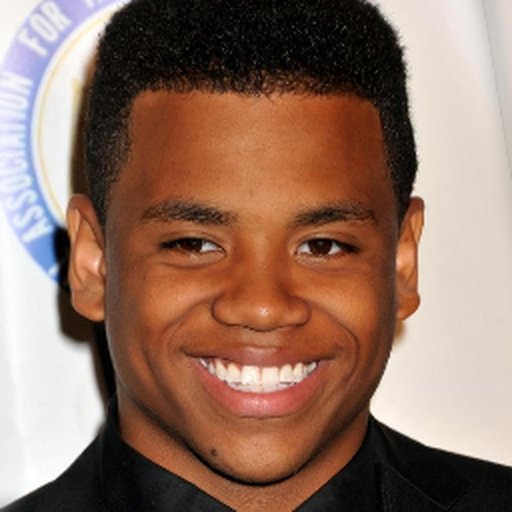}} &
        \adjustbox{valign=c}{\includegraphics[width=\cmpimgw]{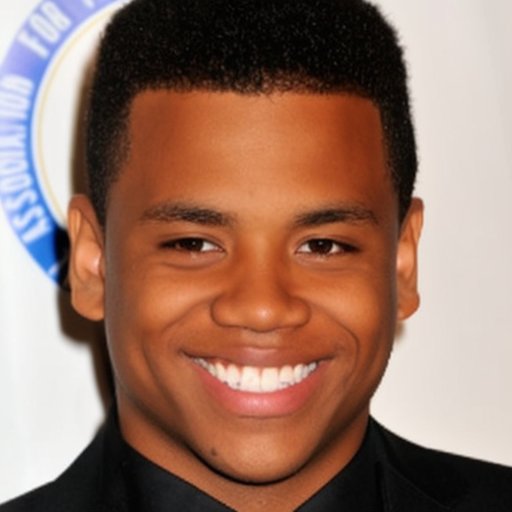}} &
        \adjustbox{valign=c}{\includegraphics[width=\cmpimgw]{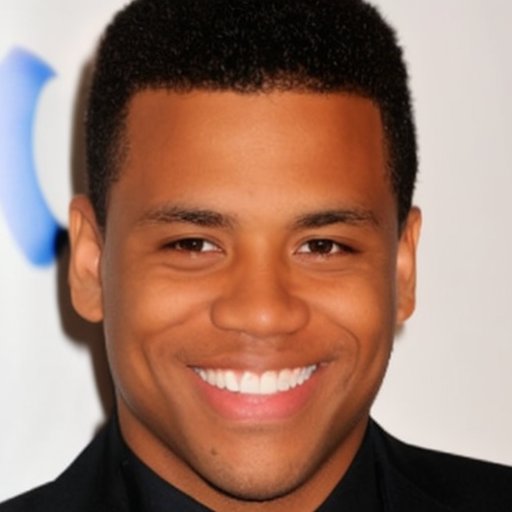}} &
        \adjustbox{valign=c}{\includegraphics[width=\cmpimgw]{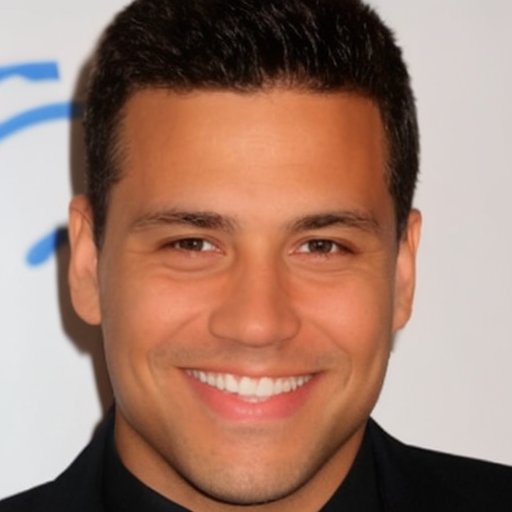}} &
        \adjustbox{valign=c}{\includegraphics[width=\cmpimgw]{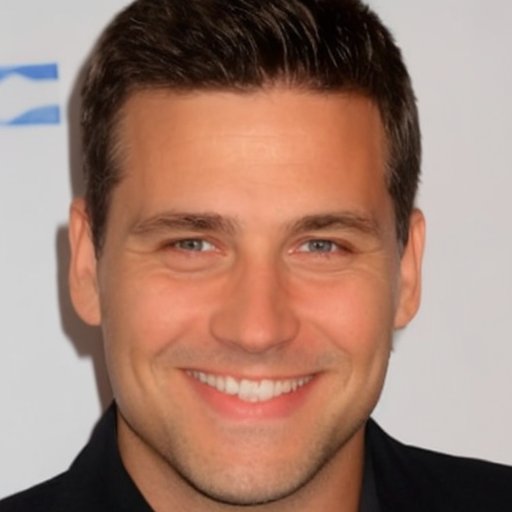}} &
        \adjustbox{valign=c}{\includegraphics[width=\cmpimgw]{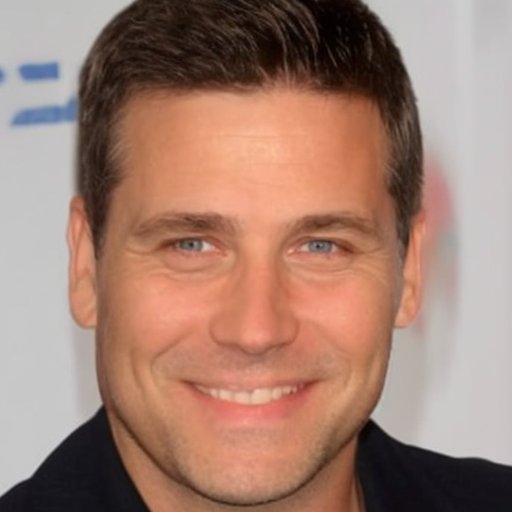}} &
        \adjustbox{valign=c}{\includegraphics[width=\cmpimgw]{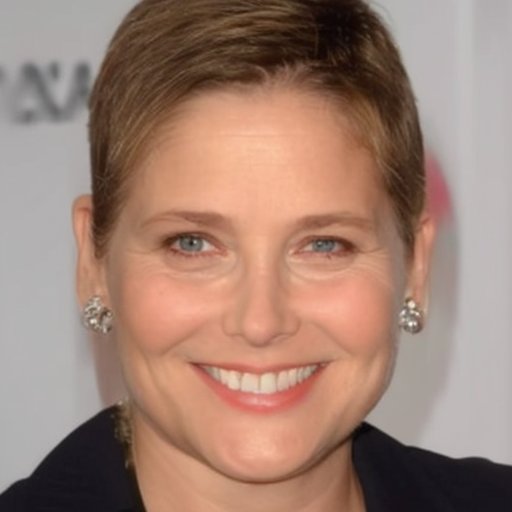}} &
        \adjustbox{valign=c}{\includegraphics[width=\cmpimgw]{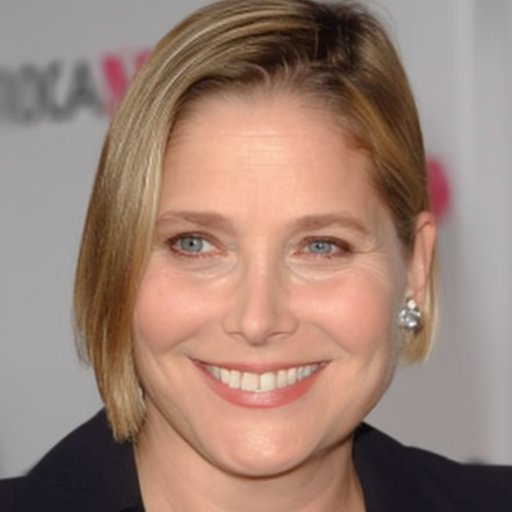}} &
        \adjustbox{valign=c}{\includegraphics[width=\cmpimgw]{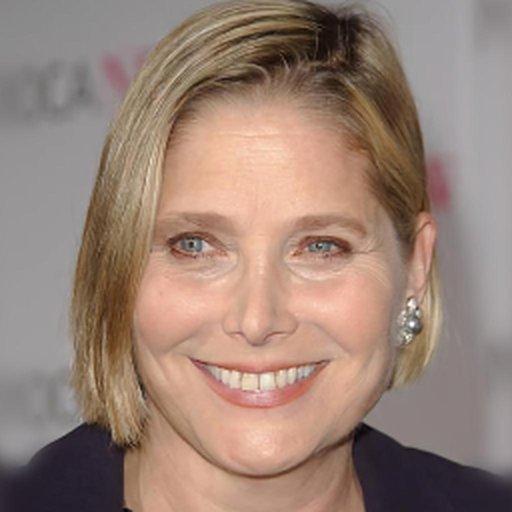}}
        \\[\cmprowsep]

        \adjustbox{valign=c}{\makebox[\cmplabelw][r]{\raisebox{.25\height}{DiffMorpher}}} &
        \adjustbox{valign=c}{\includegraphics[width=\cmpimgw]{figs/morphs_jpeg_only_q85/slerp/\otherMethodsFigPairAppendixB/frame_000.jpg}} &
        \adjustbox{valign=c}{\includegraphics[width=\cmpimgw]{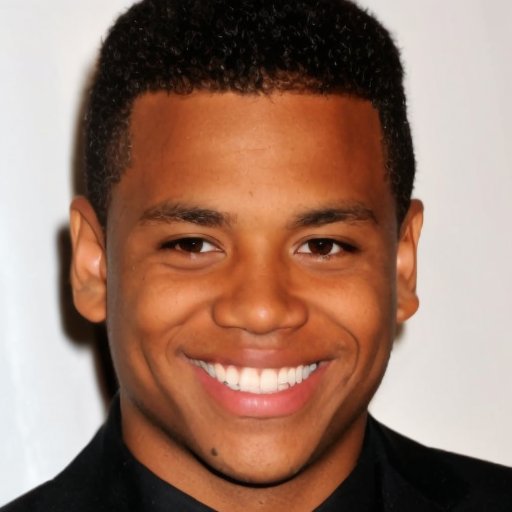}} &
        \adjustbox{valign=c}{\includegraphics[width=\cmpimgw]{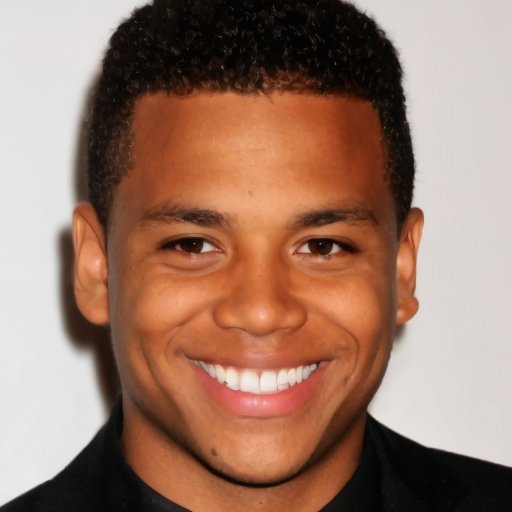}} &
        \adjustbox{valign=c}{\includegraphics[width=\cmpimgw]{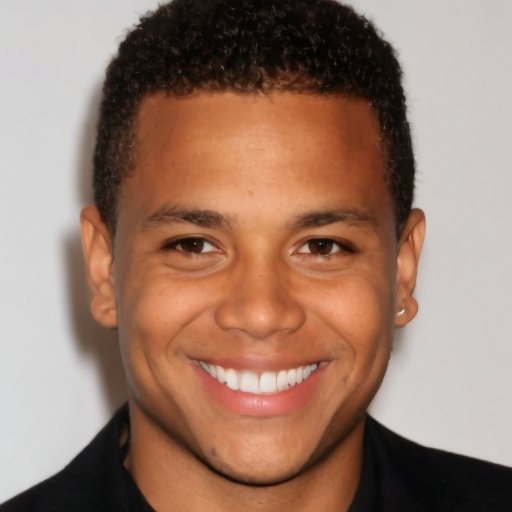}} &
        \adjustbox{valign=c}{\includegraphics[width=\cmpimgw]{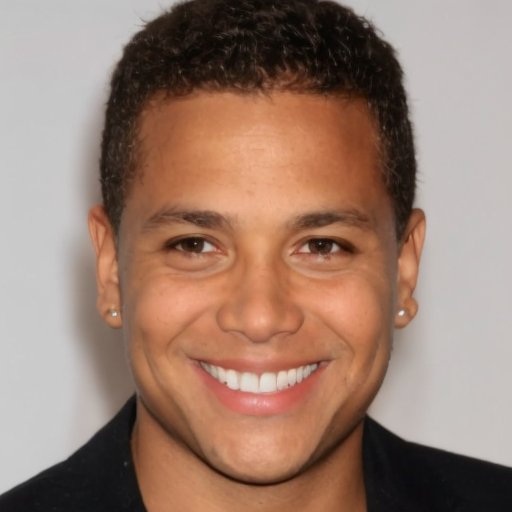}} &
        \adjustbox{valign=c}{\includegraphics[width=\cmpimgw]{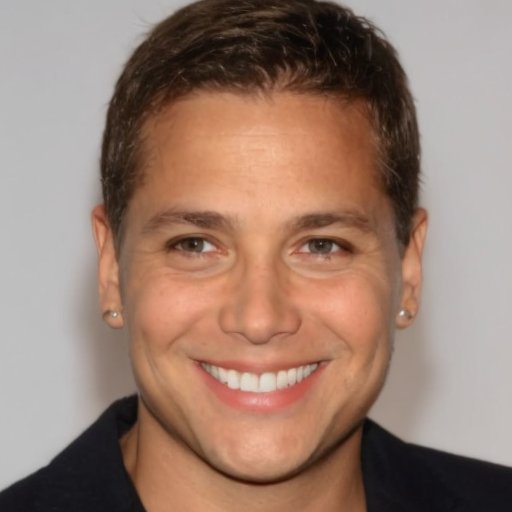}} &
        \adjustbox{valign=c}{\includegraphics[width=\cmpimgw]{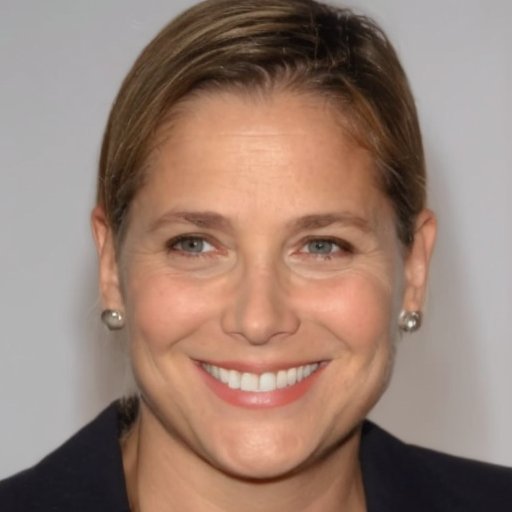}} &
        \adjustbox{valign=c}{\includegraphics[width=\cmpimgw]{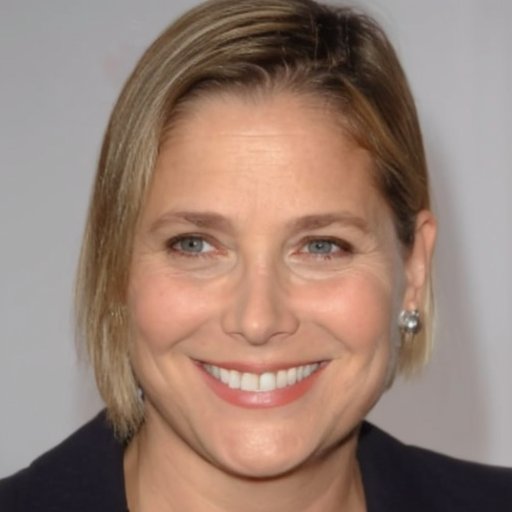}} &
        \adjustbox{valign=c}{\includegraphics[width=\cmpimgw]{figs/morphs_jpeg_only_q85/slerp/\otherMethodsFigPairAppendixB/frame_016.jpg}}
        \\[\cmprowsep]

        \adjustbox{valign=c}{\makebox[\cmplabelw][r]{\raisebox{.25\height}{GeoMorph}}} &
        \adjustbox{valign=c}{\includegraphics[width=\cmpimgw]{figs/morphs_jpeg_only_q85/slerp/\otherMethodsFigPairAppendixB/frame_000.jpg}} &
        \adjustbox{valign=c}{\includegraphics[width=\cmpimgw]{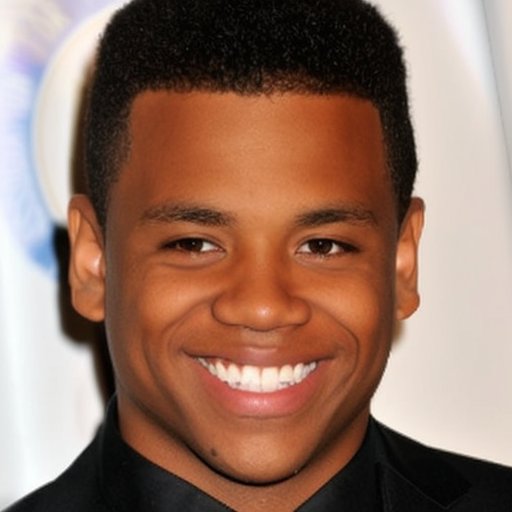}} &
        \adjustbox{valign=c}{\includegraphics[width=\cmpimgw]{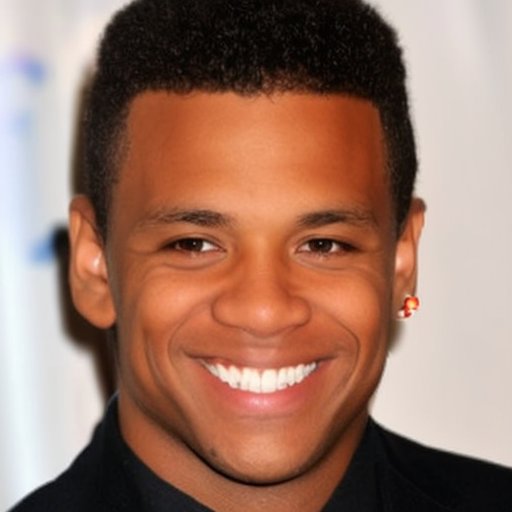}} &
        \adjustbox{valign=c}{\includegraphics[width=\cmpimgw]{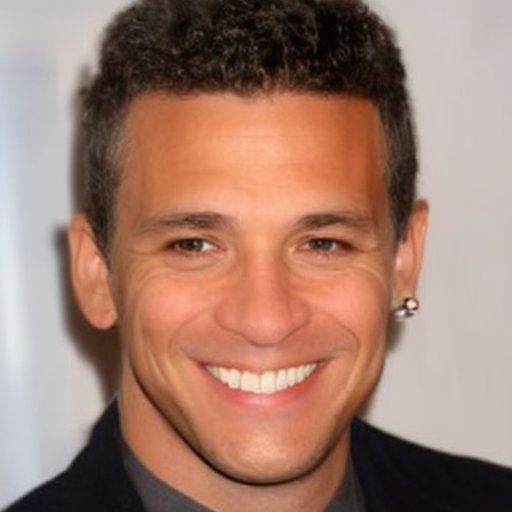}} &
        \adjustbox{valign=c}{\includegraphics[width=\cmpimgw]{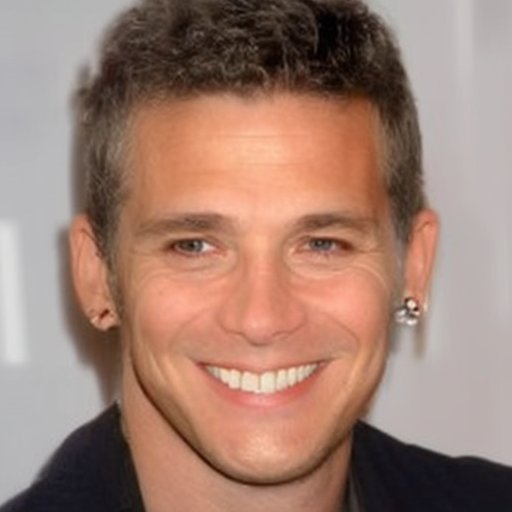}} &
        \adjustbox{valign=c}{\includegraphics[width=\cmpimgw]{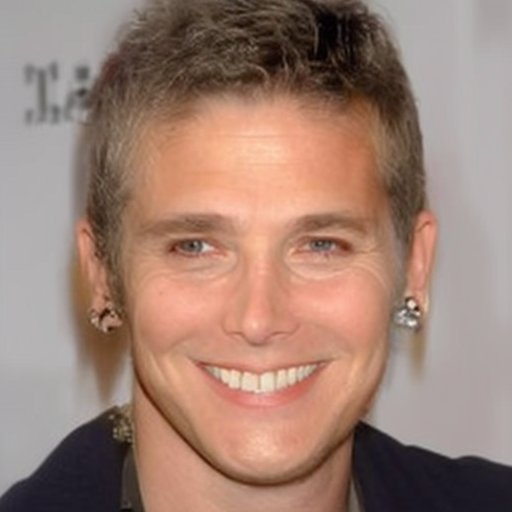}} &
        \adjustbox{valign=c}{\includegraphics[width=\cmpimgw]{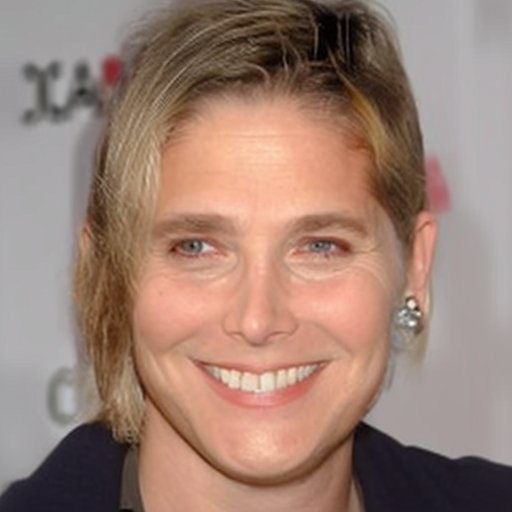}} &
        \adjustbox{valign=c}{\includegraphics[width=\cmpimgw]{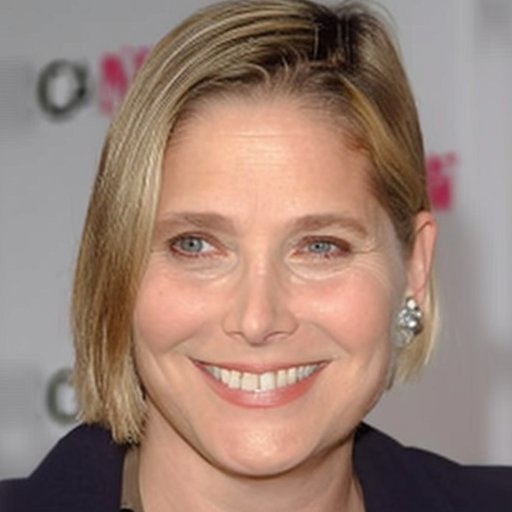}} &
        \adjustbox{valign=c}{\includegraphics[width=\cmpimgw]{figs/morphs_jpeg_only_q85/slerp/\otherMethodsFigPairAppendixB/frame_016.jpg}}
        \\[\cmprowsep]

        \adjustbox{valign=c}{\makebox[\cmplabelw][r]{\raisebox{.25\height}{IMPUS}}} &
        \adjustbox{valign=c}{\includegraphics[width=\cmpimgw]{figs/morphs_jpeg_only_q85/slerp/\otherMethodsFigPairAppendixB/frame_000.jpg}} &
        \adjustbox{valign=c}{\includegraphics[width=\cmpimgw]{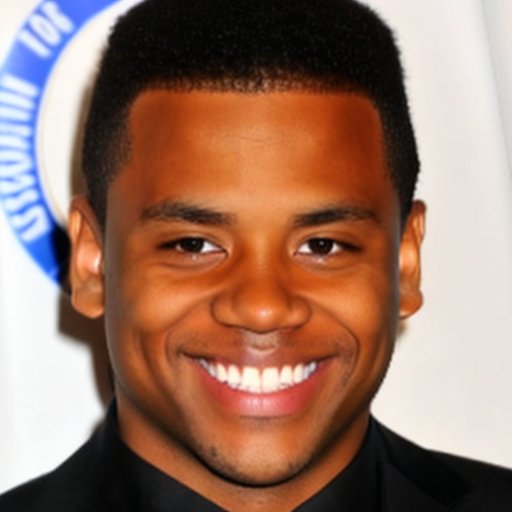}} &
        \adjustbox{valign=c}{\includegraphics[width=\cmpimgw]{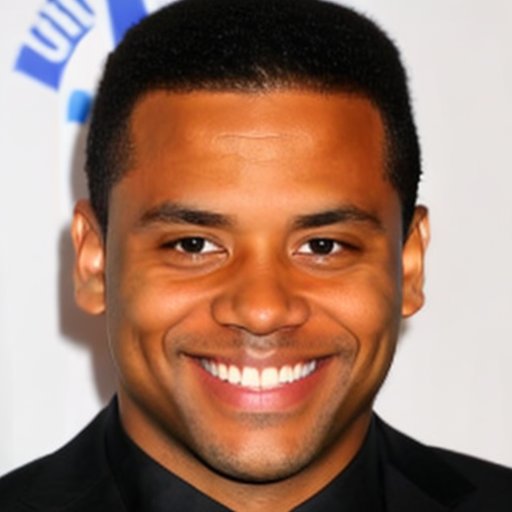}} &
        \adjustbox{valign=c}{\includegraphics[width=\cmpimgw]{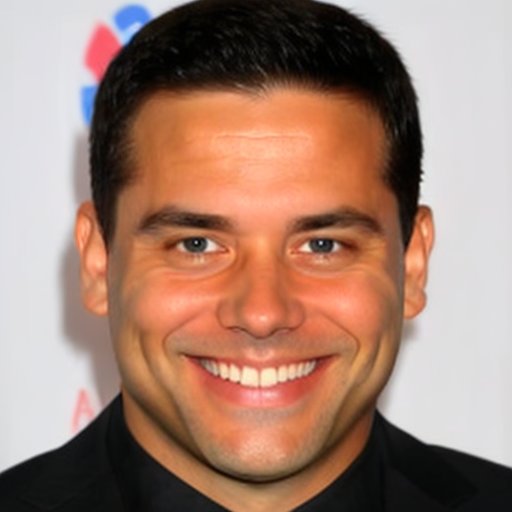}} &
        \adjustbox{valign=c}{\includegraphics[width=\cmpimgw]{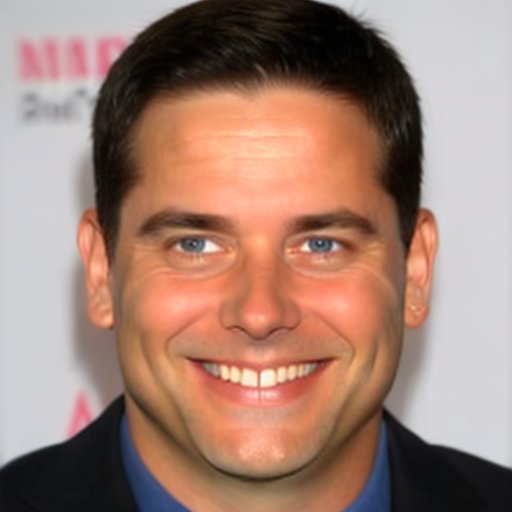}} &
        \adjustbox{valign=c}{\includegraphics[width=\cmpimgw]{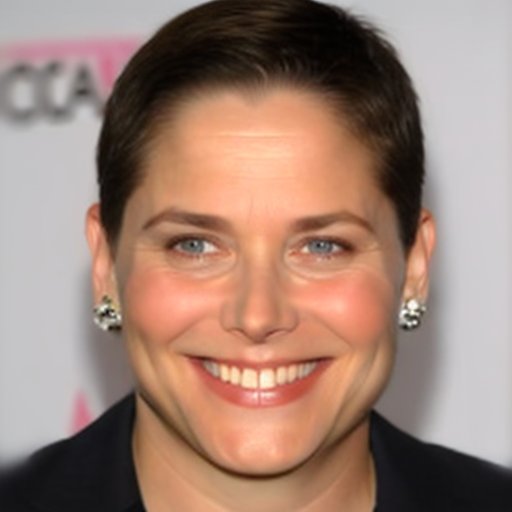}} &
        \adjustbox{valign=c}{\includegraphics[width=\cmpimgw]{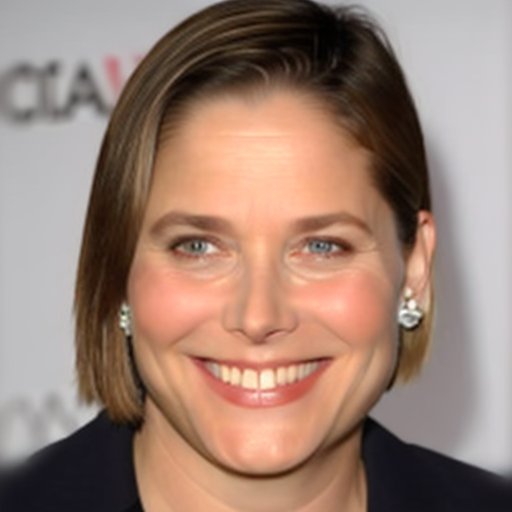}} &
        \adjustbox{valign=c}{\includegraphics[width=\cmpimgw]{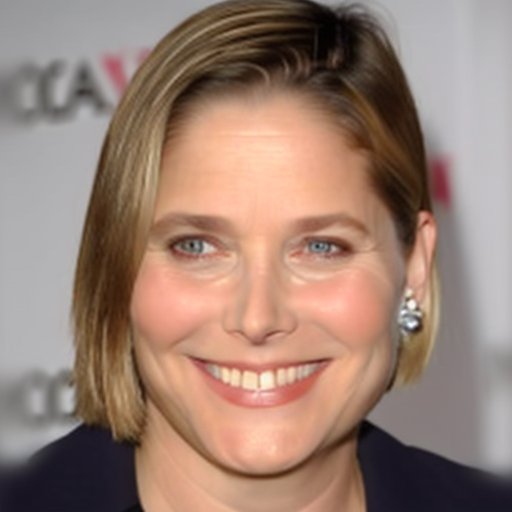}} &
        \adjustbox{valign=c}{\includegraphics[width=\cmpimgw]{figs/morphs_jpeg_only_q85/slerp/\otherMethodsFigPairAppendixB/frame_016.jpg}}
        \\[\cmprowsep]

        \adjustbox{valign=c}{\makebox[\cmplabelw][r]{\raisebox{.25\height}{FreeMorph}}} &
        \adjustbox{valign=c}{\includegraphics[width=\cmpimgw]{figs/morphs_jpeg_only_q85/slerp/\otherMethodsFigPairAppendixB/frame_000.jpg}} &
        \adjustbox{valign=c}{\includegraphics[width=\cmpimgw]{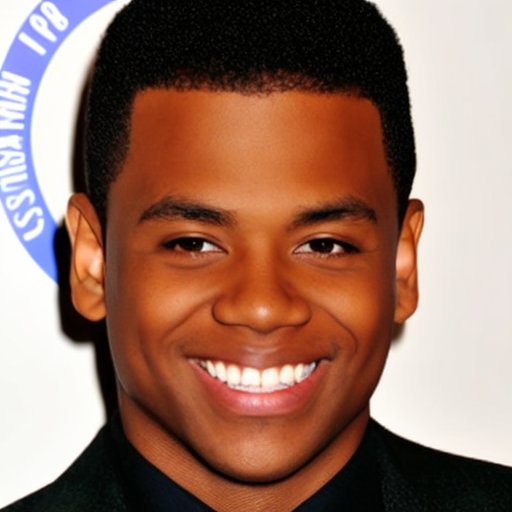}} &
        \adjustbox{valign=c}{\includegraphics[width=\cmpimgw]{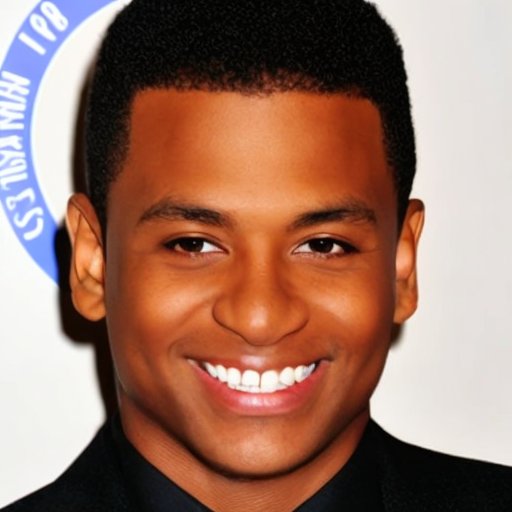}} &
        \adjustbox{valign=c}{\includegraphics[width=\cmpimgw]{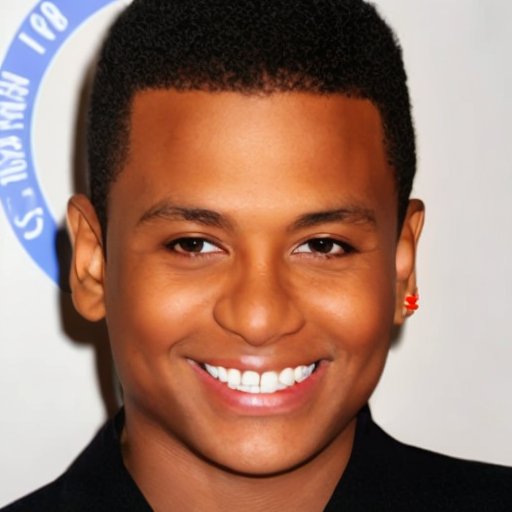}} &
        \adjustbox{valign=c}{\includegraphics[width=\cmpimgw]{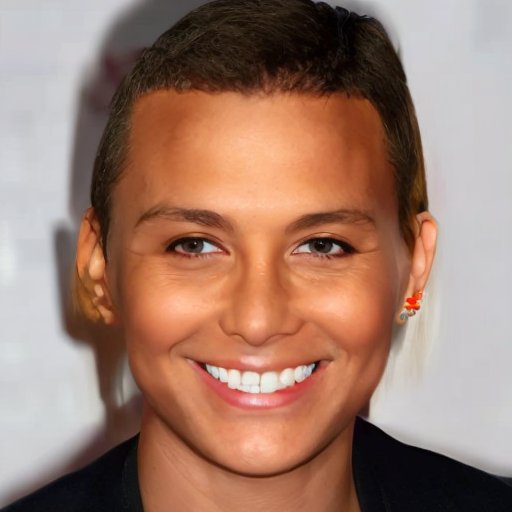}} &
        \adjustbox{valign=c}{\includegraphics[width=\cmpimgw]{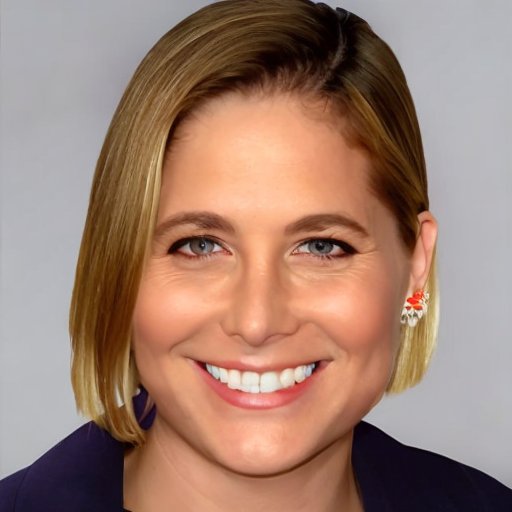}} &
        \adjustbox{valign=c}{\includegraphics[width=\cmpimgw]{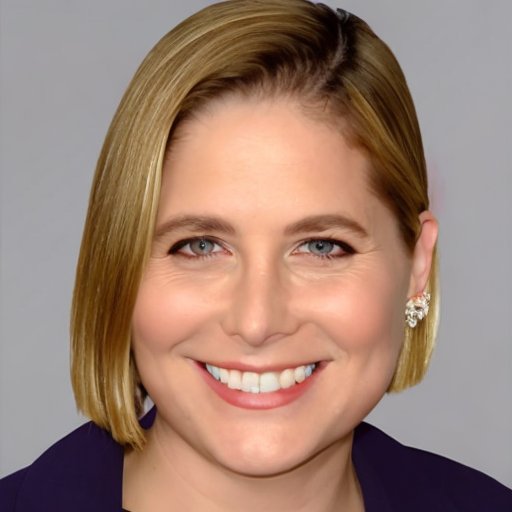}} &
        \adjustbox{valign=c}{\includegraphics[width=\cmpimgw]{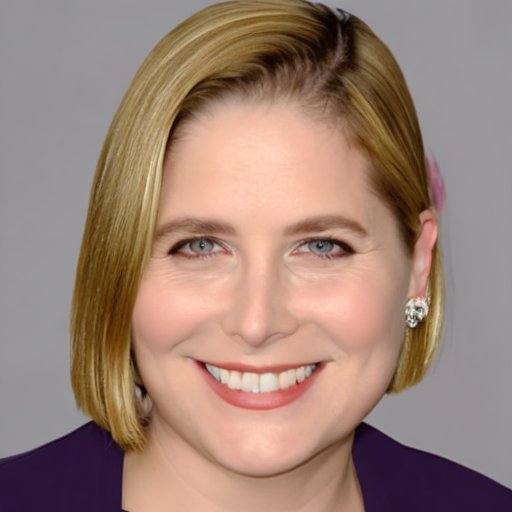}} &
        \adjustbox{valign=c}{\includegraphics[width=\cmpimgw]{figs/morphs_jpeg_only_q85/slerp/\otherMethodsFigPairAppendixB/frame_016.jpg}}
        \\[\cmprowsep]

        \adjustbox{valign=c}{\makebox[\cmplabelw][r]{\raisebox{.25\height}{Ours}}} &
        \adjustbox{valign=c}{\includegraphics[width=\cmpimgw]{figs/morphs_jpeg_only_q85/slerp/\otherMethodsFigPairAppendixB/frame_000.jpg}} &
        \adjustbox{valign=c}{\includegraphics[width=\cmpimgw]{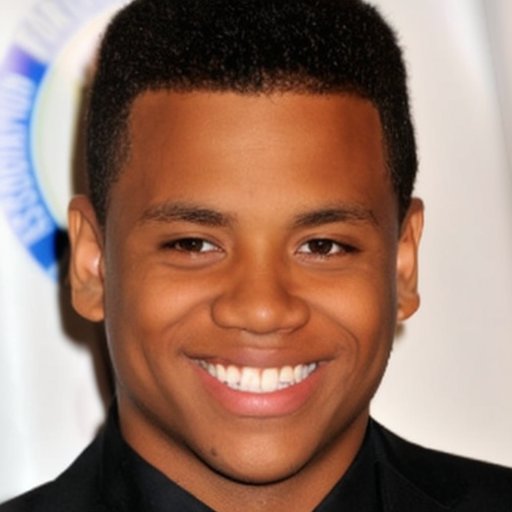}} &
        \adjustbox{valign=c}{\includegraphics[width=\cmpimgw]{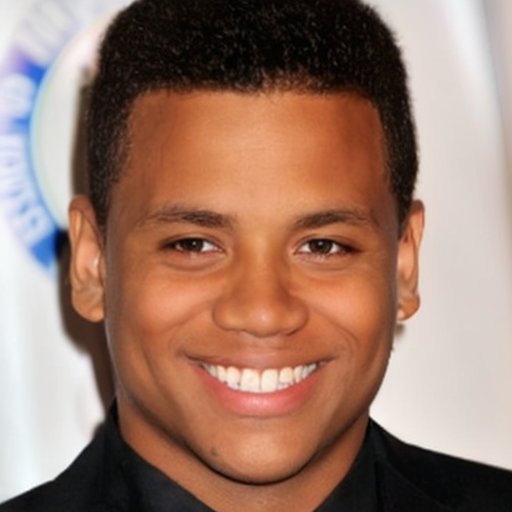}} &
        \adjustbox{valign=c}{\includegraphics[width=\cmpimgw]{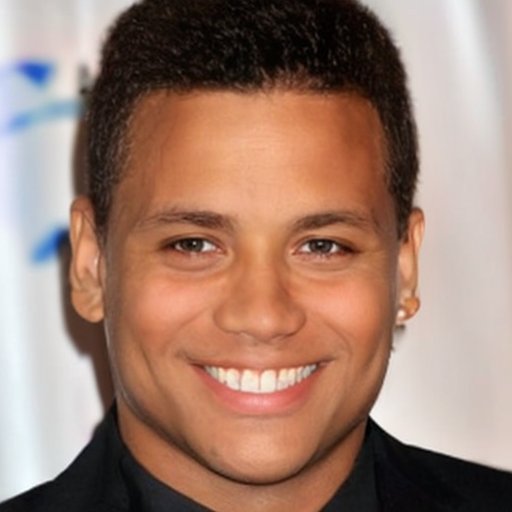}} &
        \adjustbox{valign=c}{\includegraphics[width=\cmpimgw]{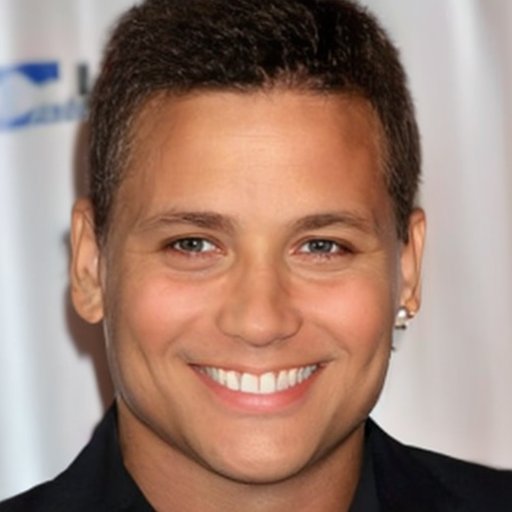}} &
        \adjustbox{valign=c}{\includegraphics[width=\cmpimgw]{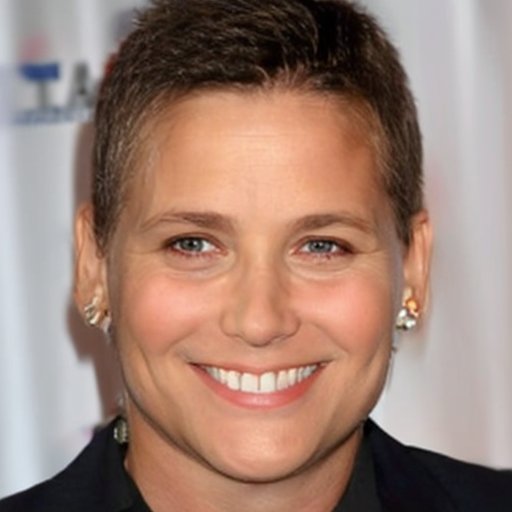}} &
        \adjustbox{valign=c}{\includegraphics[width=\cmpimgw]{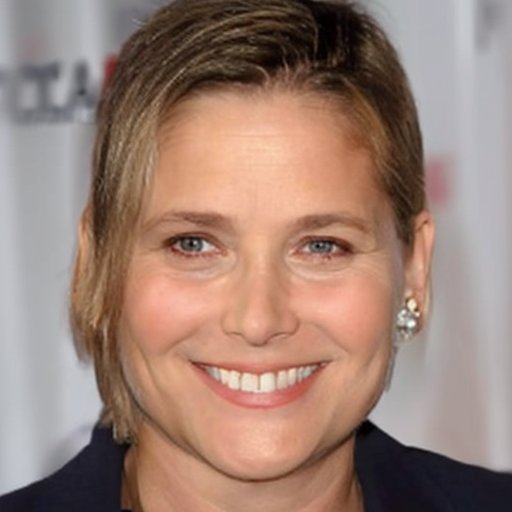}} &
        \adjustbox{valign=c}{\includegraphics[width=\cmpimgw]{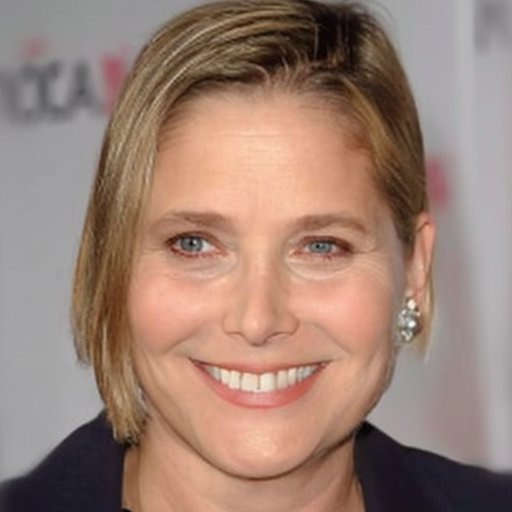}} &
        \adjustbox{valign=c}{\includegraphics[width=\cmpimgw]{figs/morphs_jpeg_only_q85/slerp/\otherMethodsFigPairAppendixB/frame_016.jpg}}
        \\[\cmprowsep]

    \end{tabular}%
    }
    \caption{\textbf{Additional qualitative comparison on another representative pair.} The same comparison as in Fig.~\ref{fig:qual_comp}, shown here for a different representative pair. Our approach yields smoother transitions while maintaining intermediate frames that remain more consistent with the endpoints. We show 7 intermediate frames.}
    \label{fig:qual_comp_appendix3}
\end{figure*}

Figure~\ref{fig:qual_ours_multi_extended} shows the same six pairs as Fig.~\ref{fig:qual_ours_multi}, but with seven intermediate frames instead of three, together with five additional examples.
\newcommand{\FigPairG}{chair23}
\newcommand{\FigPairH}{scream}
\newcommand{\FigPairI}{CAHQ_pair004}
\newcommand{\FigPairJ}{class_a_king}
\newcommand{\FigPairK}{snow_mountain}

\setlength{\oursqualimgw}{1.2cm}
\setlength{\oursqualpairsep}{6pt}
\setlength{\oursqualheaderspace}{2pt}

\newcommand{\oursqualheadersext}{%
    \multicolumn{1}{c}{\textbf{Input A}} &
    \multicolumn{7}{c}{} &
    \multicolumn{1}{c}{\textbf{Input B}}%
}

\newcommand{\oursqualblockext}[1]{%
    \adjustbox{valign=c}{\includegraphics[width=\oursqualimgw]{figs/morphs_jpeg_only_q85/Ours/#1/frame_000.jpg}} &
    \adjustbox{valign=c}{\includegraphics[width=\oursqualimgw]{figs/morphs_jpeg_only_q85/Ours/#1/frame_002.jpg}} &
    \adjustbox{valign=c}{\includegraphics[width=\oursqualimgw]{figs/morphs_jpeg_only_q85/Ours/#1/frame_004.jpg}} &
    \adjustbox{valign=c}{\includegraphics[width=\oursqualimgw]{figs/morphs_jpeg_only_q85/Ours/#1/frame_006.jpg}} &
    \adjustbox{valign=c}{\includegraphics[width=\oursqualimgw]{figs/morphs_jpeg_only_q85/Ours/#1/frame_008.jpg}} &
    \adjustbox{valign=c}{\includegraphics[width=\oursqualimgw]{figs/morphs_jpeg_only_q85/Ours/#1/frame_010.jpg}} &
    \adjustbox{valign=c}{\includegraphics[width=\oursqualimgw]{figs/morphs_jpeg_only_q85/Ours/#1/frame_012.jpg}} &
    \adjustbox{valign=c}{\includegraphics[width=\oursqualimgw]{figs/morphs_jpeg_only_q85/Ours/#1/frame_014.jpg}} &
    \adjustbox{valign=c}{\includegraphics[width=\oursqualimgw]{figs/morphs_jpeg_only_q85/Ours/#1/frame_016.jpg}}%
}

\begin{figure*}[t]
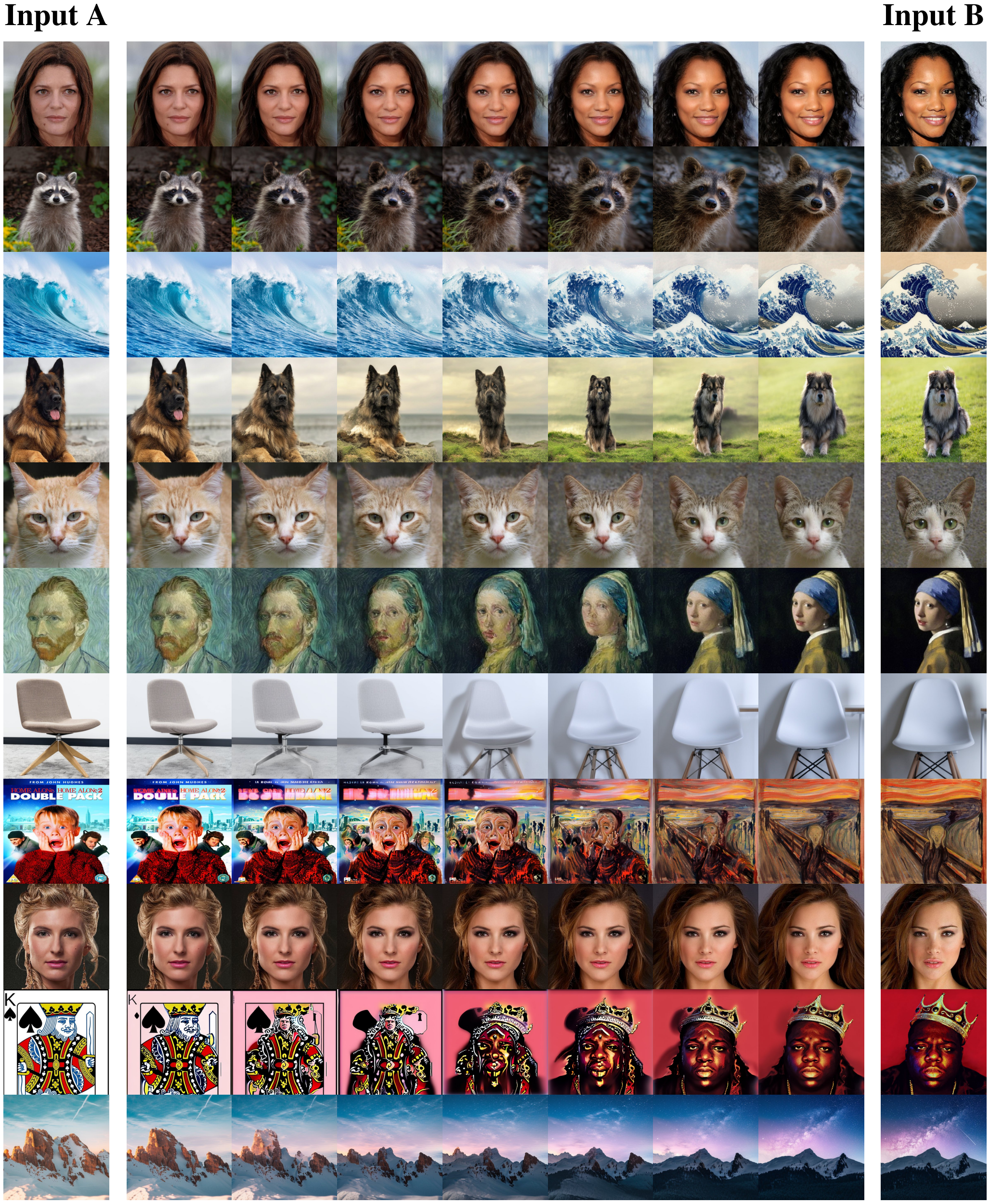

    \centering
    \resizebox{\textwidth}{!}{%
    \begin{tabular}{@{}c@{}c@{}c@{}c@{}c@{}c@{}c@{}c@{}c@{}@{}}

        \oursqualheadersext \\[\oursqualheaderspace]

        \oursqualblockext{\FigPairA} \\[\oursqualpairsep]
        \oursqualblockext{\FigPairB} \\[\oursqualpairsep]
        \oursqualblockext{\FigPairC} \\[\oursqualpairsep]
        \oursqualblockext{\FigPairD} \\[\oursqualpairsep]
        \oursqualblockext{\FigPairE} \\[\oursqualpairsep]
        \oursqualblockext{\FigPairF} \\[\oursqualpairsep]
        \oursqualblockext{\FigPairG} \\[\oursqualpairsep]
        \oursqualblockext{\FigPairH} \\[\oursqualpairsep]
        \oursqualblockext{\FigPairI} \\[\oursqualpairsep]
        \oursqualblockext{\FigPairJ} \\[\oursqualpairsep]
        \oursqualblockext{\FigPairK}

    \end{tabular}%
    }
    \caption{\textbf{Extended qualitative examples produced by \oursshort{}.} We show the same six pairs as in Fig.~\ref{fig:qual_ours_multi}, but with seven intermediate frames instead of three, together with five additional representative morphs.}
    \label{fig:qual_ours_multi_extended}
\end{figure*}

\FloatBarrier

\section{Applicability to other backbones: SDXL}
\label{app:sdxl}
\oursshort{} only requires a deterministic mapping from noise to clean latents, and therefore applies to other diffusion models without modification. To demonstrate this, we apply \oursfifty{} to SDXL~\citep{podell2024sdxl} and compare it with its SLERP initialization on CAHQ and AFHQ. As Tab.~\ref{tab:sdxl} shows, \oursshort{} improves all five metrics on both datasets, including FID and the held-out DreamSim-PPL. Flow models can be handled in the same way, as their deterministic ODE sampler defines the map $F$.
Representative SDXL morph sequences are shown in Fig.~\ref{fig:qual_sdxl_multi}.

\begin{table}[htbp]
    \centering
    \caption{\textbf{Results with the SDXL backbone.} \oursfifty{} compared with its SDXL SLERP initialization. Lower is better for all metrics.}
    \label{tab:sdxl}
    \small
    \begin{tabular}{llccccc}
        \toprule
        Dataset & Method & FID$\downarrow$ & LPIPS-PPL$\downarrow$ & PDV$\downarrow$ & DINO-PPL$\downarrow$ & DreamSim-PPL$\downarrow$ \\
        \midrule
        CA & SLERP & 60.3 & 1.32 & 0.05 & 1.30 & 0.42 \\
         & \oursfifty{} & \textbf{53.8} & \textbf{1.04} & \textbf{0.03} & \textbf{0.93} & \textbf{0.26} \\
        \midrule
        AF & SLERP & 47.6 & 1.84 & 0.07 & 1.61 & 0.50 \\
         & \oursfifty{} & \textbf{41.8} & \textbf{1.41} & \textbf{0.04} & \textbf{0.97} & \textbf{0.23} \\
        \bottomrule
    \end{tabular}
\end{table}


\newcommand{\SDXLQualRoot}{figs/morphs/SDXL/Ours}

\newcommand{\SDXLFigPairA}{pair17}
\newcommand{\SDXLFigPairB}{pair21}
\newcommand{\SDXLFigPairC}{pair28}

\newcommand{\sdxlqualblock}[1]{%
    \adjustbox{valign=c}{\includegraphics[width=\oursqualimgw]{\SDXLQualRoot/#1/frame_000.jpg}} &
    \adjustbox{valign=c}{\includegraphics[width=\oursqualimgw]{\SDXLQualRoot/#1/frame_004.jpg}} &
    \adjustbox{valign=c}{\includegraphics[width=\oursqualimgw]{\SDXLQualRoot/#1/frame_008.jpg}} &
    \adjustbox{valign=c}{\includegraphics[width=\oursqualimgw]{\SDXLQualRoot/#1/frame_012.jpg}} &
    \adjustbox{valign=c}{\includegraphics[width=\oursqualimgw]{\SDXLQualRoot/#1/frame_016.jpg}}%
}

\begin{figure*}[htbp]
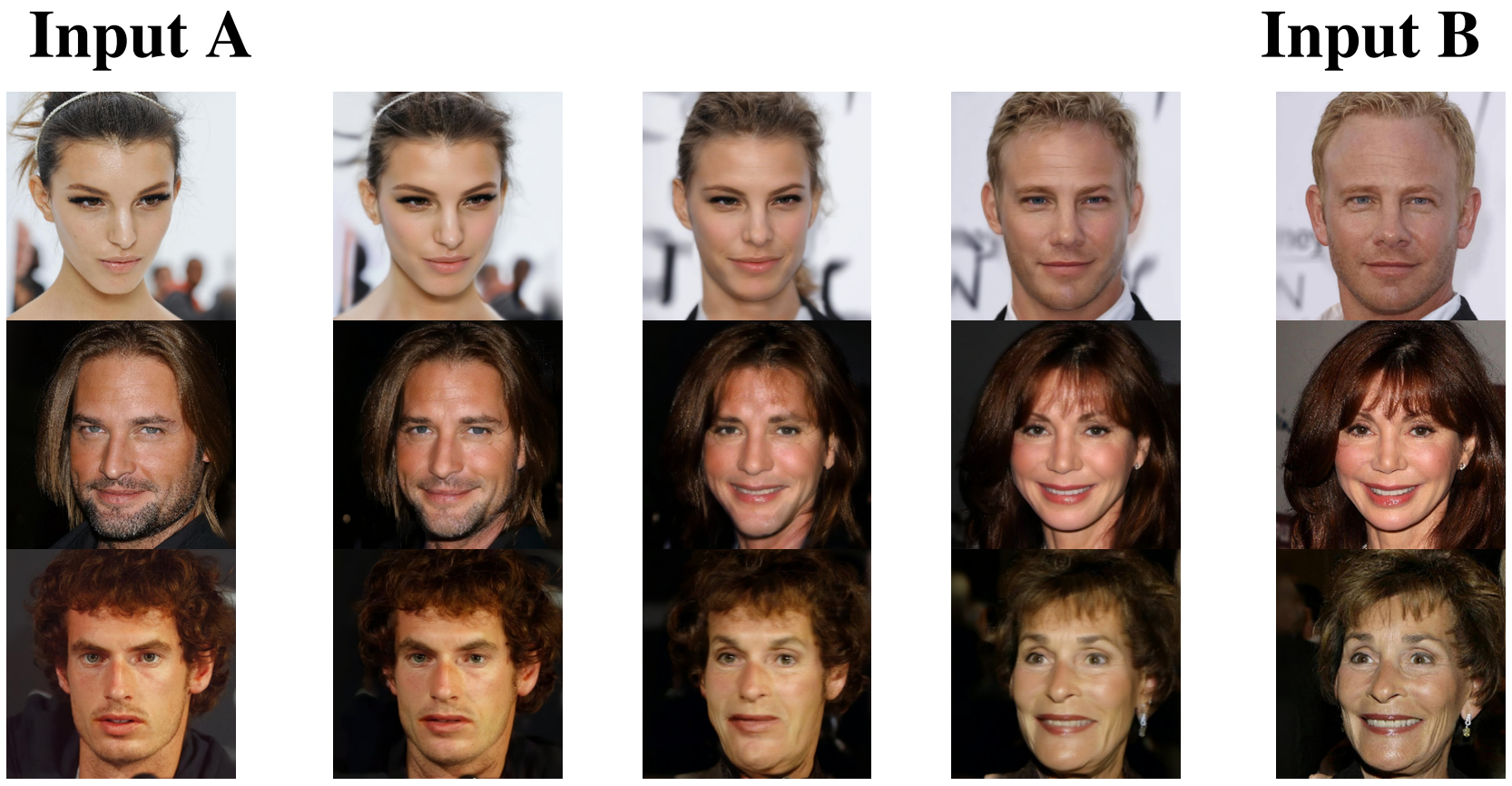

    \centering
    \resizebox{0.8\textwidth}{!}{%
    \begin{tabular}{@{}ccccc@{}}

        \multicolumn{1}{c}{\textbf{Input A}} &
        \multicolumn{3}{c}{} &
        \multicolumn{1}{c}{\textbf{Input B}}
        \\[\oursqualheaderspace]

        \sdxlqualblock{\SDXLFigPairA}
        \\[\oursqualpairsep]

        \sdxlqualblock{\SDXLFigPairB}
        \\[\oursqualpairsep]

        \sdxlqualblock{\SDXLFigPairC}

    \end{tabular}%
    }
    \caption{\textbf{Qualitative SDXL results.}
    Three representative morph sequences from CAHQ produced by
    \oursfifty{} using the SDXL backbone.
    Each sequence shows the two endpoints and three intermediate frames.}
    \label{fig:qual_sdxl_multi}
    \vspace{-.5em}
\end{figure*}

\FloatBarrier

\section{Algorithm}
\label{ap:alg}

\begin{algorithm}[htbp]
\caption{Coarse-to-fine noise-path optimization.}
\label{alg:coarse_to_fine}
\begin{algorithmic}[1]
\State \textbf{Input:} fixed endpoint latents $\boldsymbol z_0,\boldsymbol z_{N-1}$; stage sets $\mathcal G_1,\mathcal G_2$ and pair sets $\mathcal P_1,\mathcal P_2$; steps $K_{\mathrm{sparse}},K_{\mathrm{dense}}$
\State \textbf{Output:} decoded morph sequence $\{\boldsymbol y_i\}_{i=0}^{N-1}$
\State Initialize the sparse frames $\{\boldsymbol z_i\}_{i\in\mathcal G_1}$ by SLERP between $\boldsymbol z_0$ and $\boldsymbol z_{N-1}$.
\State \textbf{Sparse stage:} optimize $\{\boldsymbol z_i\}_{i\in\mathcal G_1}$ for $K_{\mathrm{sparse}}$ steps, with the path objective evaluated on $\mathcal P_1$.
\State Initialize the remaining non-endpoint frames $\{\boldsymbol z_i\}_{i\in\mathcal G_2\setminus\mathcal G_1}$ by local SLERP within the optimized coarse segments.
\State \textbf{Dense stage:} optimize $\{\boldsymbol z_i\}_{i\in\mathcal G_2}$ for $K_{\mathrm{dense}}$ steps, with the path objective evaluated on $\mathcal P_2$.
\State Decode the optimized path and return $\{\boldsymbol y_i\}_{i=0}^{N-1}$.
\end{algorithmic}
\end{algorithm}

\FloatBarrier

\section{Runtime and compute--quality tradeoff}
\label{app:runtime}

\begin{figure*}[t]
    \centering
    \includegraphics[width=\textwidth]{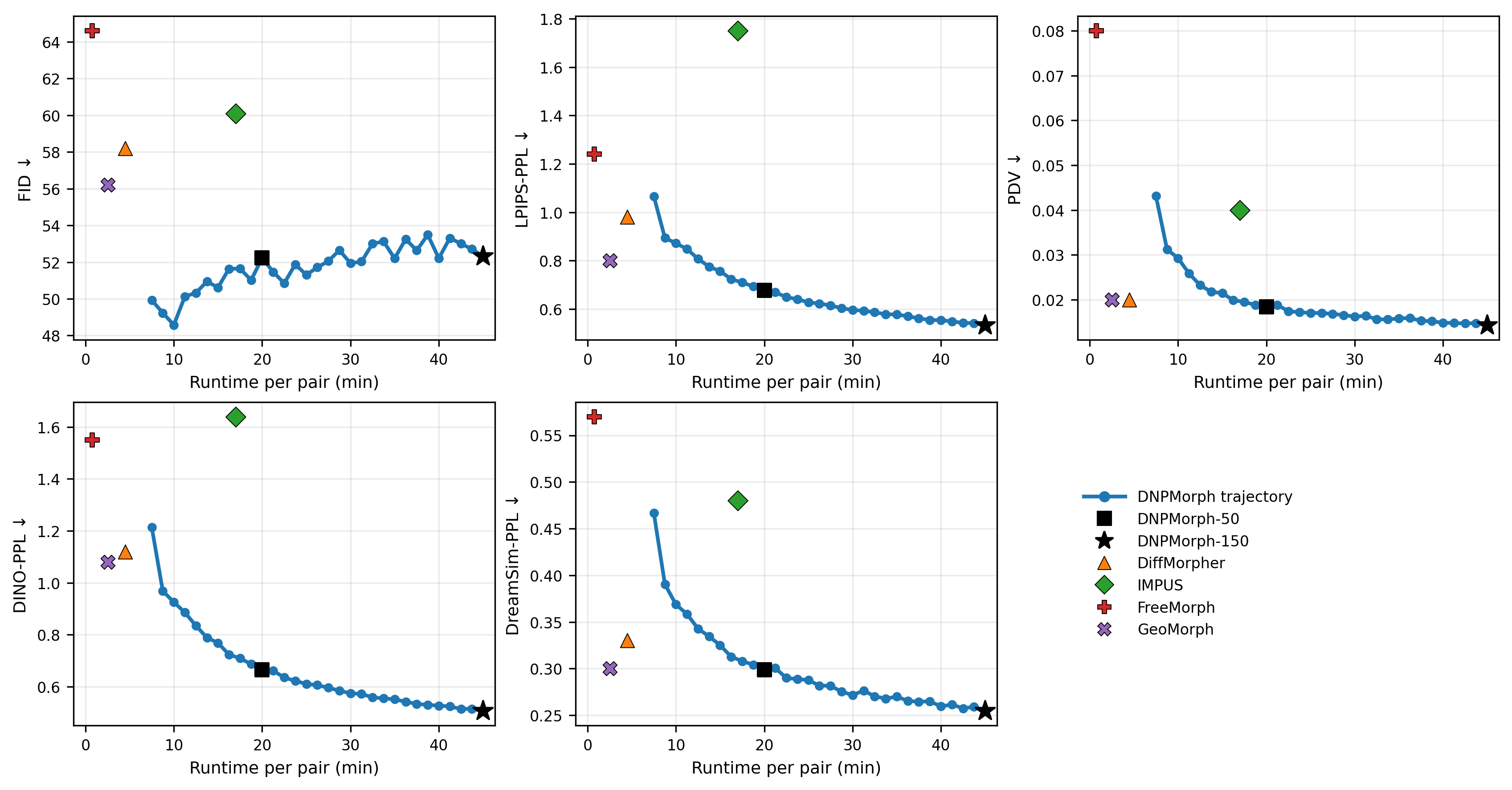}
    \caption{\textbf{Compute--quality tradeoff along the dense stage on MorphBench.}
    The sparse-stage output is kept fixed, and we evaluate the generated paths every $5$ iterations during the dense stage. The horizontal axis shows total runtime per pair, including the fixed sparse-stage runtime. The blue curve shows the \oursshort{} trajectory as additional dense-stage optimization iterations are used. The black square marks \oursfifty{}, and the black star marks \oursonefifty{}. The remaining markers show the non-SLERP competing methods, each plotted at its measured runtime from Tab.~\ref{tab:runtime} and its MorphBench metric value from Tab.~\ref{tab:main_results}. This visualizes the runtime--quality landscape: competing methods are faster, while \oursshort{} trades additional test-time optimization for stronger smoothness.}
    \label{fig:runtime_tradeoff_morphbench}
\end{figure*}

We measure wall-clock runtime for all methods under the same SD~2.1 backbone and 17-frame protocol used in the main experiments. All measurements are performed on a single NVIDIA A100 GPU, excluding one-time model loading and including all method-specific per-pair optimization, adaptation, path construction, and generation steps.

\begin{table}[htbp]
\centering
\caption{\textbf{Runtime comparison.}
All methods are evaluated for one 17-frame morph under the SD~2.1 backbone on a single NVIDIA A100 GPU. Runtime excludes one-time model loading and includes all method-specific per-pair optimization, adaptation, path construction, and generation steps. Peak memory is the peak GPU memory required for each method.}
\label{tab:runtime}
\small
\begin{tabular}{lcc}
\toprule
Method & Time / pair (min) & Peak memory (GB) \\
\midrule
FreeMorph & 0.75 & 5.3 \\
GeoMorph  & 2.5 & 8.3 \\
DiffMorpher & 4.5 & 8.9 \\
IMPUS & 17 & 35.5 \\
\oursfifty{} & 20.0 & 35.9 \\
\oursonefifty{} & 45.0 & 35.9 \\
\bottomrule
\end{tabular}
\end{table}

The higher runtime of \oursshort{} follows from its optimization target: rather than constructing a path once and then generating it, \oursshort{} repeatedly evaluates the decoded sequence during test-time optimization. In our implementation, each sparse-stage iteration takes approximately $4.5$ seconds, and each dense-stage iteration takes approximately $15$ seconds when optimizing all frames jointly. With $100$ sparse-stage iterations, \oursfifty{} uses $50$ dense-stage iterations and takes about $20$ minutes per pair, while \oursonefifty{} uses $150$ dense-stage iterations and takes about $45$ minutes per pair.

Figure~\ref{fig:runtime_tradeoff_morphbench} makes this quality--compute tradeoff explicit on MorphBench. Starting from the sparse-stage output, dense-stage optimization rapidly improves the smoothness metrics. The competing-method markers show the runtime--quality operating points of DiffMorpher, IMPUS, FreeMorph, and GeoMorph under the same SD~2.1 backbone and 17-frame protocol. Among these baselines, GeoMorph is the closest competitor on most MorphBench metrics and ties DiffMorpher on PDV. Moving from \oursfifty{} to \oursonefifty{} further improves LPIPS-PPL, PDV, DINO-PPL, and DreamSim-PPL, showing that runtime can be traded for stronger smoothness. In contrast, FID is best early in the dense stage and then mildly worsens as optimization increasingly prioritizes path smoothness. This suggests a tradeoff between adjacent-frame smoothness and distributional fidelity, rather than a monotonic improvement in all aspects of morph quality.

\myparagraph{Reducing the cost.}
Each iteration requires only forward passes through the $T$-step sampler and no backward pass through the denoiser, so its cost scales linearly with $T$. Few-step generators~\citep{song2023consistency,luo2023latent,sauer2024adversarial} reduce the number of steps to just a few, and can be used directly, since our method only requires a deterministic mapping from noise to clean latents. Two further savings are possible. Since the optimization locally refines its initial path, starting from an already smooth path, \eg the output of a faster morphing method, should require fewer iterations. And since most of the improvement occurs early in the dense stage (Fig.~\ref{fig:runtime_tradeoff_morphbench}), early stopping is a simple further saving.

\FloatBarrier

\section{Limitations and failure cases}
\label{app:limitations}

While \oursshort{} substantially improves smoothness metrics and the \oursshort{} variants improve FID on three of four datasets, several limitations remain. First, difficult endpoint pairs with large semantic, structural, or viewpoint gaps can still produce abrupt changes, hybridized intermediate states, or unstable correspondences. More generally, our objective enforces adjacent-frame perceptual smoothness, but does not explicitly enforce temporally natural motion or long-range object correspondence. Thus, low adjacent-frame distances indicate local perceptual smoothness, not necessarily physically plausible motion or globally correct correspondence. Large viewpoint changes are a typical example: since the optimization refines the SLERP path locally, it converges to a smooth, cross-fade-like transition near that path, whereas a physically plausible rotation typically lies far from it. Adding a structural term to $\mathcal S$, \eg a flow-based warp-consistency term~\citep{teed2020raft}, is a natural way to address this.

Representative failure cases are shown in Fig.~\ref{fig:failure_cases}. In the dog-jump example, the frames are locally smooth, but the jump itself remains temporally unnatural: the dog gradually becomes taller, the main jump occurs abruptly, and only the later leg motion is smooth. In the bird example, the method does not recover a natural wing-opening motion; instead, the wings gradually appear and fade. In the chair example, the endpoint gap is likely too large, producing plausible intermediate frames that still undergo large transitions and are not always well aligned with either endpoint. In the flower-to-monkey example, the large semantic gap yields locally smooth transitions through intermediate objects that are plausible but not clearly identifiable as either endpoint.

Second, like other diffusion-based morphing methods, our approach inherits biases and weaknesses of the underlying diffusion backbone. In particular, transitions involving humans, articulated limbs, thin structures, or fine geometric details can be less stable and may contain local artifacts.

Third, as shown in Tab.~\ref{tab:runtime}, directly optimizing the latent path requires more test-time computation than single-pass interpolation or inference-control methods. Thus, \oursshort{} is most suitable for offline high-quality morph generation.

Finally, \oursshort{} is initialization-dependent. Our method starts from the noise SLERP path, which is a natural and principled initialization: it lies in the Gaussian prior geometry of the diffusion model, provides a simple reference trajectory, and in our analysis and experiments the optimization behaves largely as a controlled correction of this prior path rather than a free drift. Nevertheless, the subsequent optimization is still local. Different path initializations may therefore lead to different optimized trajectories, and our current analysis does not guarantee convergence to a global optimum. Thus, while SLERP is a strong default initialization, better initial paths could further improve the final optimized morph. Designing such initializations and developing stronger global guarantees remain interesting directions for future work.

\newcommand{\FigFailA}{dog_jump}
\newcommand{\FigFailB}{masa_bird}
\newcommand{\FigFailC}{chair12}
\newcommand{\FigFailD}{morph4data_class_c_pair4}

\newlength{\failimgw}
\newlength{\failpairsep}
\newlength{\failheaderspace}
\setlength{\failimgw}{1.2cm}
\setlength{\failpairsep}{6pt}
\setlength{\failheaderspace}{2pt}

\newcommand{\failheaders}{%
    \multicolumn{1}{c}{\textbf{Input A}} &
    \multicolumn{7}{c}{} &
    \multicolumn{1}{c}{\textbf{Input B}}%
}

\newcommand{\failblock}[1]{%
    \adjustbox{valign=c}{\includegraphics[width=\failimgw]{figs/morphs_jpeg_only_q85/Ours/#1/frame_000.jpg}} &
    \adjustbox{valign=c}{\includegraphics[width=\failimgw]{figs/morphs_jpeg_only_q85/Ours/#1/frame_002.jpg}} &
    \adjustbox{valign=c}{\includegraphics[width=\failimgw]{figs/morphs_jpeg_only_q85/Ours/#1/frame_004.jpg}} &
    \adjustbox{valign=c}{\includegraphics[width=\failimgw]{figs/morphs_jpeg_only_q85/Ours/#1/frame_006.jpg}} &
    \adjustbox{valign=c}{\includegraphics[width=\failimgw]{figs/morphs_jpeg_only_q85/Ours/#1/frame_008.jpg}} &
    \adjustbox{valign=c}{\includegraphics[width=\failimgw]{figs/morphs_jpeg_only_q85/Ours/#1/frame_010.jpg}} &
    \adjustbox{valign=c}{\includegraphics[width=\failimgw]{figs/morphs_jpeg_only_q85/Ours/#1/frame_012.jpg}} &
    \adjustbox{valign=c}{\includegraphics[width=\failimgw]{figs/morphs_jpeg_only_q85/Ours/#1/frame_014.jpg}} &
    \adjustbox{valign=c}{\includegraphics[width=\failimgw]{figs/morphs_jpeg_only_q85/Ours/#1/frame_016.jpg}}%
}

\begin{figure*}[t]
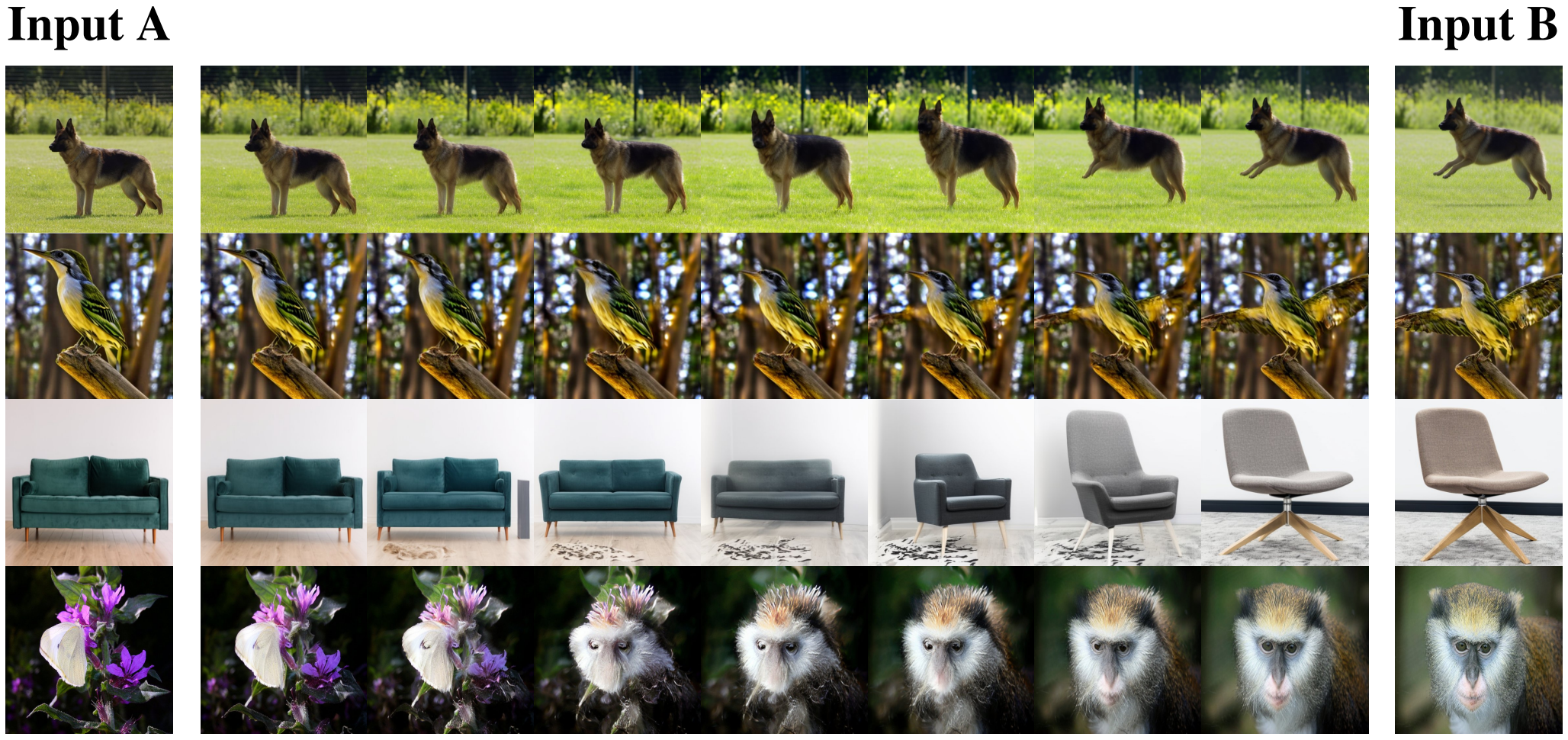

    \centering
    \resizebox{\textwidth}{!}{%
    \begin{tabular}{@{}c@{}c@{}c@{}c@{}c@{}c@{}c@{}c@{}c@{}@{}}

        \failheaders \\[\failheaderspace]

        \failblock{\FigFailA} \\[\failpairsep]
        \failblock{\FigFailB} \\[\failpairsep]
        \failblock{\FigFailC} \\[\failpairsep]
        \failblock{\FigFailD}

    \end{tabular}%
    }
    \caption{\textbf{Representative failure cases of \oursshort{}.} Even with direct noise-path optimization, difficult endpoint pairs can still exhibit temporally unnatural motion, abrupt semantic changes, unstable correspondences, or intermediate frames that are locally plausible but not well aligned with either endpoint.}
    \label{fig:failure_cases}
\end{figure*}

\end{document}

%% file: math_commands.tex
\usepackage{amsmath,amsfonts,bm}

\def\eqref#1{Eq.~(\ref{#1})}

\def\1{\bm{1}}

\DeclareMathAlphabet{\mathsfit}{\encodingdefault}{\sfdefault}{m}{sl}
\SetMathAlphabet{\mathsfit}{bold}{\encodingdefault}{\sfdefault}{bx}{n}

